\documentclass[letterpaper]{article} 

\newif\ifextended
\extendedtrue
\ifextended\PassOptionsToPackage{preprint}{aaai2027}\fi

\usepackage{aaai2027}  
\usepackage[hyphens]{url}  
\usepackage{graphicx} 
\usepackage{natbib}  
\usepackage{caption} 
\usepackage{microtype}
\usepackage{subcaption}
\usepackage[table]{xcolor}
\usepackage{booktabs}
\usepackage{amsmath,amsfonts,mathtools,bm,stmaryrd,tcolorbox,enumitem}
\usepackage{amssymb}
\usepackage{amsthm}
\usepackage{multirow} 
\usepackage{algorithm}
\usepackage{algpseudocode}
\theoremstyle{plain}
\newtheorem{theorem}{Theorem}[section]
\newtheorem{proposition}[theorem]{Proposition}
\newtheorem{lemma}[theorem]{Lemma}

\theoremstyle{definition}
\newtheorem{definition}[theorem]{Definition}
\newtheorem{assumption}[theorem]{Assumption}
\theoremstyle{remark}
\newtheorem{remark}[theorem]{Remark}

\newcommand{\Let}{\triangleq}
\newcommand{\R}{\mathbb{R}}            
\newcommand{\PSD}{\mathbb{S}_{+}}      
\newcommand{\E}{\mathbb{E}}            
\newcommand{\tr}{\operatorname{tr}}

\newcommand{\appref}[1]{\ifextended Appendix~\ref{#1}\else the appendix\fi}
\newcommand{\Appref}[1]{\ifextended Appendix~\ref{#1}\else The appendix\fi}
\newcommand{\apprefFirst}[1]{\ifextended Appendix~\ref{#1}\else the appendix (in the extended version)\fi}

\title{QUILL: Query-Induced Readout Leverage for Long-Context Cache Eviction}
\author{
    Bao Nguyen\textsuperscript{\rm 1,2},
    Hieu Trung Nguyen\textsuperscript{\rm 1,2},
    Dimitris Tsaras\textsuperscript{\rm 2,3},
    Ruifeng She\textsuperscript{\rm 4},
    Wenao Ma\textsuperscript{\rm 2},
    Xiaojin Fu\textsuperscript{\rm 2}
}
\affiliations{
    \textsuperscript{\rm 1}The Chinese University of Hong Kong\\
    \textsuperscript{\rm 2}Huawei Leibniz Research Center\\
    \textsuperscript{\rm 3}Hong Kong University of Science and Technology\\
    \textsuperscript{\rm 4}University of Illinois Urbana-Champaign\\
    nbnguyen@se.cuhk.edu.hk, thnguyen@se.cuhk.edu.hk, dimitris.tsaras@gmail.com,\\
    rshe2@illinois.edu, ma.wenao@huawei.com, fuxiaojin32@hotmail.com
}

\begin{document}
\maketitle

\begin{abstract}

Key--Value (KV) cache eviction is a powerful technique for long-context inference in large language models, bounding the memory and latency of decoding by keeping only a fixed budget of cached pairs. Existing training-free methods keep the pairs that are atypical in a single channel, either the key or the value. We find, however, that the channel in which atypicality signals importance is not fixed: it varies across models, some key-dominant and others value-dominant. What a pair contributes is neither channel in isolation but the readout it offers to the queries that attend to it, which couples the two. We therefore introduce QUILL (QUery-Induced readout Leverage for Long-context eviction), a training-free score that measures the atypicality of each pair on this readout. Under a mild assumption, the atypicality admits a closed form as a ridge leverage score that couples the values with the keys through the query covariance. A random-feature approximation further reduces the cost of the score from cubic to linear in the cache size for a fixed feature dimension, with a worst-case guarantee on the selected pairs. Extensive experiments demonstrate that QUILL surpasses state-of-the-art eviction baselines on both prefill-heavy and decoding-heavy tasks under tight cache budgets, and is the only method robust across models.
\end{abstract}

\begin{links}
    \link{Code}{https://github.com/nguyenngocbaocmt02/QUILL}
    \ifextended\else\link{Extended version}{https://arxiv.org/abs/TODO}\fi
\end{links}

\section{Introduction}
\label{sec:intro}

Large language models now read and reason over contexts of hundreds of thousands of tokens, from long codebases and multi-document prompts to extended chains of reasoning~\citep{liu2024lost}. To generate each token without recomputing the past, a Transformer keeps in memory the key and value of every token it has already processed~\citep{vaswani2017attention}. This memory, the Key--Value (KV) cache, grows in proportion to the context, and at long context it, rather than the model's parameters, becomes the dominant cost of inference in both memory and latency. If long-context inference is to remain practical, the cache cannot be allowed to grow~without~bound.

One natural remedy is to keep only the pairs that matter and discard the rest, holding the cache to a fixed budget~\citep{zhang2023h2o,xiao2024efficient,li2024snapkv}. This turns inference into a question of importance: which cached pairs can be dropped with the least loss of information? Among existing importance scores, \emph{atypicality} has proved an effective indicator: the pairs worth keeping are those carrying something the rest of the cache cannot supply. The intuition is that rarity carries information: in information theory, an event of probability $p$ carries $-\log p$ bits, so the rarer it is, the more it tells. Retrieval uses the same principle through inverse document frequency, where a term appearing in every document carries no discriminative power, while a rare one is highly informative.

Existing scores check atypicality on a single channel: a pair is declared atypical when its key stands apart from the other keys, or when its value cannot be assembled from the other values. We observe that the channel in which atypicality signals informativeness is a property of the model, not of the scoring rule. Our motivating experiment in Section~\ref{sec:mot_channel} shows that atypicality in either channel signals informativeness, but which channel carries more of it varies across models. A score reading one channel therefore misses what the other holds, and this shows up directly in the uneven performance of existing methods across models. The fault lies in the object being scored, not in the principle. What a pair contributes is neither channel alone but its readout induced by later queries. We therefore introduce QUILL, short for \mbox{QU}ery-\mbox{I}nduced readout \mbox{L}everage for \mbox{L}ong-context eviction, which keeps the principle and changes the object: a pair is atypical when the remaining pairs cannot reconstruct its readout.

We summarize our contributions as follows:
\begin{itemize}[leftmargin=5mm,itemsep=1pt,topsep=2pt]
\item We measure the atypicality of a pair in the space of readout functions it offers to queries, rather than in the key space or the value space alone.
\item We realize the score with a random feature, reducing its cost from cubic to linear in the cache size for a fixed feature dimension, with a worst-case guarantee that the selected pairs are preserved.
\item We show that QUILL surpasses state-of-the-art eviction baselines on prefill-heavy and decoding-heavy benchmarks and is the only method that avoids a collapse on any backbone we test. Notably, it matches the full cache on RULER at $64$K with half the cache under adaptive head allocation, and still retains $96.4\%$ of full-cache accuracy on average at a quarter.
\end{itemize}

\section{Related Work}
\label{sec:related}

\textbf{Attention-based and learned eviction scores.} A first line scores pairs from observed attention: H2O~\citep{zhang2023h2o} accumulates attention over past queries, Scissorhands~\citep{liu2023scissorhands} assumes importance persists across steps, SnapKV~\citep{li2024snapkv} reads a recent observation window, TOVA~\citep{oren2024transformers} keeps the pairs most attended by the latest query, Keyformer~\citep{adnan2024keyformer} regularizes the score with a Gumbel relaxation, and FastGen~\citep{ge2024model} selects a policy per head from profiled attention. StreamingLLM~\citep{xiao2024efficient} instead fixes the pattern, retaining attention sinks and a sliding window. These scores need the attention weights that fused kernels such as FlashAttention never materialize, and the observed queries are an unreliable proxy for the future ones under chunked prefill~\citep{park2026keydiff}. A second line replaces attention statistics with other importance signals: KVzip~\citep{kim2026kvzip} ranks pairs by how the model attends to them while reconstructing the context from the cache, and TrimKV~\citep{bui2025cache} trains lightweight retention gates that predict future utility at token-creation time.

\textbf{Training-free geometric scores.} Geometry-based methods avoid attention computation entirely and score pairs from the cached vectors alone. On the key side, KNorm~\citep{devoto2024simple} uses the key magnitude, while KeyDiff~\citep{park2026keydiff} and ManifoldKV~\citep{datta2026manifoldkv} measure how far a key lies from the centroid of the other keys. On the value side, CapKV~\citep{yang2026rethinking} scores a pair by a query-dependent weight times a leverage term. Expected-Attention~\citep{devoto2025expected} instead models the future queries as Gaussian, and computes the expected attention score of each key in closed form. Our method belongs to this family, requiring no attention statistics and no learned components, but measures atypicality on the readout of the pair, which binds the key, the value, and the query distribution in a single object.

\textbf{Budget allocation.} A parallel line reallocates the budget rather than changing the score, across layers~\citep{cai2024pyramidkv,yang2024pyramidinfer} or across heads~\citep{feng2026ada}. These schemes are orthogonal to the scoring function and compose with ours.

\section{Preliminaries: KV-Cache Eviction}
\label{sec:setup}

\subsection{Attention Readout and the KV Cache}
\label{sec:bg_attention}

Consider a single attention head with head dimension $d$. At decoding step $t$, the head holds in its KV cache the keys $\{k_i\}_{i \le t}$ and the values $\{v_i\}_{i \le t}$ of the past tokens, with $k_i, v_i \in \R^d$. Upon receiving the query $q_t \in \R^d$, the head aggregates the cache through the softmax readout
\begin{equation} \label{eq:softmax_attention}
y_t = \frac{\sum_{i \le t} \exp\!\bigl( \tfrac{q_t^\top k_i}{\sqrt d} \bigr)\, v_i}{\sum_{i \le t} \exp\!\bigl( \tfrac{q_t^\top k_i}{\sqrt d} \bigr)} .
\end{equation}
The cache stores one key--value pair per past token, so its size grows linearly in $t$.

\subsection{Eviction as Score-and-Select}
\label{sec:score_select}

KV eviction bounds the cache by a budget $B$. At step $t$, the cache keeps only a subset $\mathcal{S}_t \subset \{1, 2, \ldots, t\}$ of the past pairs with $|\mathcal{S}_t| \le B$, and the head aggregates the retained pairs through the restricted readout
\begin{equation} \label{eq:restricted_readout}
y_t = \frac{\sum_{i \in \mathcal{S}_t} \exp\!\bigl( \tfrac{q_t^\top k_i}{\sqrt d} \bigr)\, v_i}{\sum_{i \in \mathcal{S}_t} \exp\!\bigl( \tfrac{q_t^\top k_i}{\sqrt d} \bigr)}.
\end{equation}
When the new pair $(k_t, v_t)$ arrives, it joins the candidate pool $\mathcal{S}_{t-1} \cup \{t\}$. If the pool exceeds the budget, an eviction step fires, and every method of Section~\ref{sec:related} fires it through the same score-and-select operator: each pair $i$ in the pool receives a scalar score $s_i$, and the $B$ pairs of highest score form the next cache $\mathcal{S}_t$. The methods differ only in how the score $s_i$ is computed.

\subsection{Chunk-Wise Processing}
\label{sec:chunkwise}

Chunk-wise processing is standard in long-context inference for budgeted KV eviction~\citep{huang2024locret,bui2025cache,park2026keydiff}. At the prefill stage, processing the whole prompt in one attention pass makes every token attend to all of its predecessors, so the attention cost grows quadratically in the prompt length, defeating the purpose of eviction. Evicting after every token instead forces a sequential pass over the prompt and forfeits the parallelism of attention. Chunk-wise eviction sits between the two extremes: attention runs in parallel within each chunk, and eviction fires at the chunk boundary. At the decoding stage, firing an eviction step at every generated token is inefficient, and most KV eviction works fire once per chunk instead. We adopt chunk-wise eviction for both stages: one eviction step fires per chunk of $C$ tokens, giving a single unified eviction procedure throughout inference.

Consider a chunk occupying the positions $t+1, \ldots, t+C$, and let $\mathcal{S}_{\text{old}} \subset \{1, 2, \ldots, t\}$ denote the cache carried into the chunk, with $|\mathcal{S}_{\text{old}}| \le B$ and held fixed across the chunk. Within the chunk, the token at position $t+c$ attends to the retained pairs, to its predecessors in the chunk, and to itself, so its readout is \eqref{eq:restricted_readout} evaluated with the query $q_{t+c}$ over the support
\begin{equation} \label{eq:chunk_support}
\mathcal{S}_{t+c} = \mathcal{S}_{\text{old}} \cup \{t+1, \ldots, t+c\} , \qquad c = 1, \ldots, C .
\end{equation}
Attention over this support is fully compatible with fused kernels such as FlashAttention~\citep{dao2022flashattention} without any modifications. After the chunk is processed, the retained pairs and the $C$ new pairs merge into a candidate pool $\mathcal{P} \Let \mathcal{S}_{\text{old}} \cup \{t+1, \ldots, t+C\}$ of size $N \le B + C$, and the eviction step scores the pool and keeps the $B$ pairs of highest score as the next cache. The budget $B$ therefore bounds the persistent cache, while up to $C$ pairs of the current chunk are held transiently before each eviction step, identically for every method. The remainder of the paper describes a single eviction step on a candidate pool of size $N$.

\subsection{Atypicality for KV eviction}
Geometry-based scores measure the \emph{atypicality} of a pair in a chosen representation space. KeyDiff~\citep{park2026keydiff} measures atypicality in the key space by the angle to the key centroid $\mu_K \Let \frac{1}{N} \sum_{j \in \mathcal{P}} k_j$, assigning $s_i = 1 - \cos(k_i, \mu_K)$, and ManifoldKV~\citep{datta2026manifoldkv} replaces the angle by the Euclidean distance, $s_i = \|k_i - \mu_K\|_2$. CapKV~\citep{yang2026rethinking} scores each pair by the weighted regularized leverage
\[
s_i = w_i\, v_i^\top \Bigl( I_d + \sum_{j \in \mathcal{P}} w_j\, v_j v_j^\top \Bigr)^{-1} v_i ,
\]
where $w_i \Let \exp\!\bigl( \tau\, k_i^\top \mu_q \bigr)$, $\mu_q$ is the mean of the observed queries, and $\tau \ge 0$ is a temperature. The next proposition reveals the atypicality term of CapKV.
\begin{proposition}[Value nature of the CapKV score] \label{prop:capkv}
The CapKV score is a strictly increasing function of the leave-one-out ridge residual $\delta_i$ of the collection $\sqrt{w_i}\, v_i$ in $\R^d$. Without the ridge term, this residual factorizes as
\begin{equation} \label{eq:capkv_factor}
\delta_i^{\,0} = w_i \cdot \underbrace{\min_{\gamma \in \R^{N-1}} \Bigl\| v_i - \sum_{j \ne i} \gamma_j\, v_j \Bigr\|_2^2}_{\text{value atypicality}} ,
\end{equation}
which vanishes for generic values once $N - 1 \ge d$.
\end{proposition}
The proof is given in \apprefFirst{app:capkv}. Intuitively, a KV pair is considered atypical if its value cannot be linearly reconstructed from the others.

\section{Where Does the Atypicality Signify the Informativeness?}
\label{sec:mot_channel}

A score tied to one channel assumes a pair's informativeness surfaces in that channel: KeyDiff~\citep{park2026keydiff} and ManifoldKV~\citep{datta2026manifoldkv} score by key atypicality, CapKV~\citep{yang2026rethinking} by value atypicality. Nothing in training pins the signal to a fixed channel, so a single-channel score becomes less effective whenever the signal resides more in the channel it ignores.

\textbf{A surrogate for informativeness.} No ground truth marks which pairs are important, so we construct a surrogate. Eviction is compression, keeping few pairs that preserve the information, so we mirror it at the token level: the model summarizes a passage, and a key-value pair in a head is \emph{informative} when the summary attends to it through that head. Total attention mass is a poor label, as filler tokens draw a little mass from many summary queries; an informative pair is instead read strongly by a concentrated group of queries. We therefore weight the mass by an inverse-document-frequency factor that rewards this concentration, detailed in \appref{app:channel_probe}.

\textbf{Two single-channel atypicality probes.} Against this label we test the two channels in isolation, each the atypicality score of an existing method stripped to one channel. The key probe is the KeyDiff score, $s_i^K = 1 - \cos(k_i, \mu_K)$ against the key centroid $\mu_K$; the value probe is the value atypicality of CapKV in equation~\eqref{eq:capkv_factor}. Each ranks the pool from one channel alone, and we measure how well its ranking recovers the informative pairs.

\begin{figure}[t]
\centering
\includegraphics[width=\linewidth]{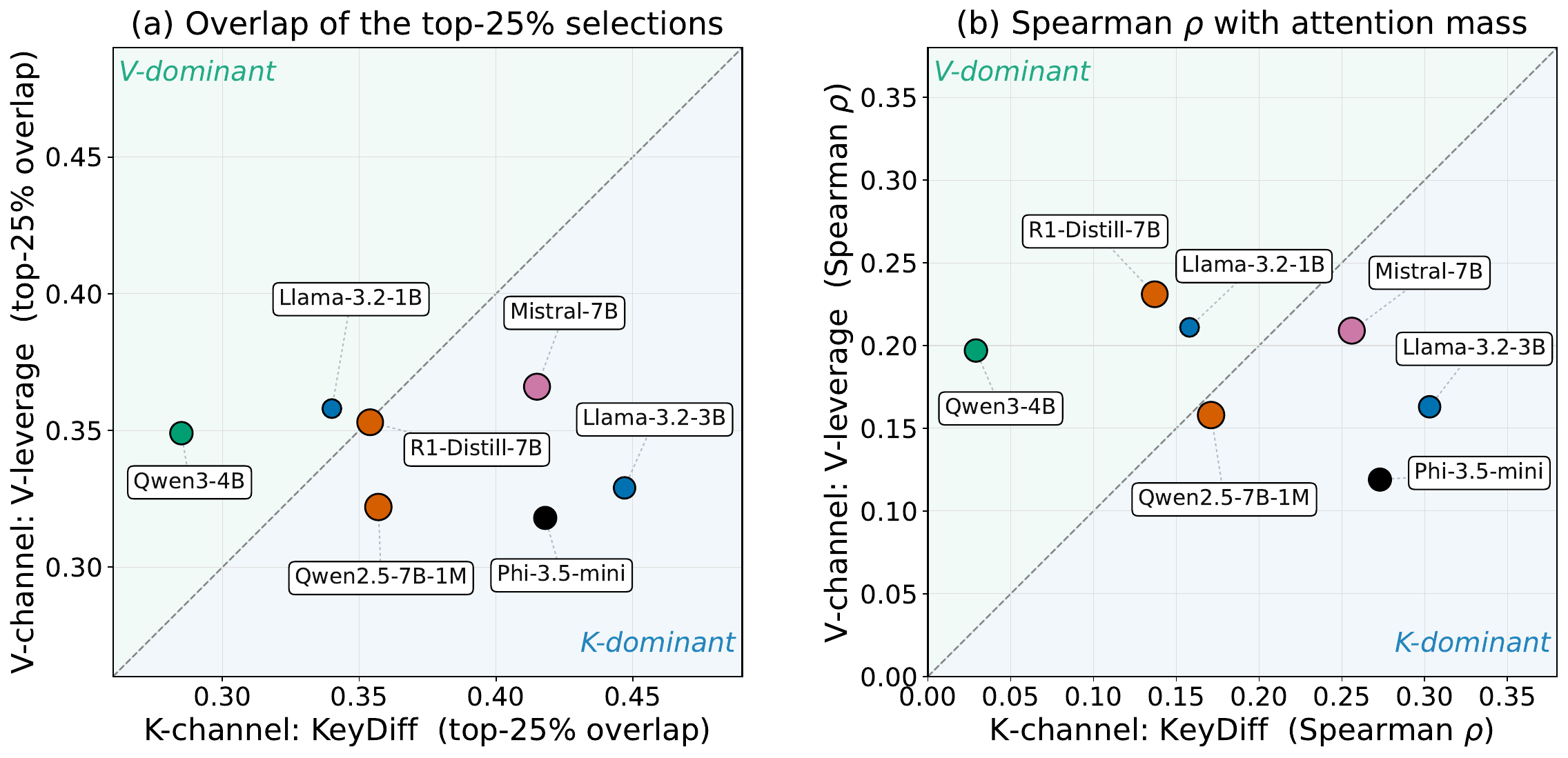}
\caption{\textbf{The informative signal migrates between channels across models.} Each point is a model; the axes measure how well the key-only probe (horizontal) and value-only probe (vertical) recover the model's informative pairs, by top-$25\%$ overlap (left) and Spearman correlation with the informativeness label (right). Points scatter off the diagonal, so no fixed channel is informative everywhere.}
\label{fig:kv_shift}
\end{figure}

\textbf{The informative channel is not fixed.} We run the probes on seven models across five families, and Figure~\ref{fig:kv_shift} plots the key channel against the value channel, one point per model, under two metrics: the overlap between a probe's top $25\%$ and the informative top $25\%$, and the Spearman correlation between the probe score and the label. Points scatter off the diagonal rather than lying on it, and no channel recovers the informative pairs everywhere. This is consistent with our experiments in Section~\ref{sec:experiments}, where the single-channel baselines are not robust across backbones.

\section{Methodology}
\label{sec:method}
 
\subsection{Atypicality on the Offered Function}
\label{sec:motivation}
 
\textbf{Readouts as functions.} At a query $q \in \R^d$, the readout~\eqref{eq:restricted_readout} decomposes over the retained pairs: pair $i$ delivers the vector
\begin{equation} \label{eq:future_readout}
\begin{split}
    G_i^Z(q) &\Let \frac{w_i(q)}{Z(q)}\, v_i , \\
    w_i(q) &\Let \exp\!\Bigl( \frac{q^\top k_i}{\sqrt d} \Bigr) , \quad Z(q) \Let \sum_{j \in \mathcal{S}} w_j(q) ,
\end{split}
\end{equation}
where $\mathcal{S}$ denotes the cache at readout time, and the readout is the sum of these vectors over $\mathcal{S}$. Unlike the key and the value, which are vectors in $\R^d$, the readout $G_i^Z$ is a function of the query, and measuring its atypicality requires a geometry on these functions. The geometry should reflect one requirement: two readouts are similar when the two pairs offer similar outputs under the future queries. To define the geometry formally, we first assume a form for the query distribution.
\begin{assumption}[Gaussian queries] \label{ass:gaussian_query}
For a given head, the queries satisfy $q \sim P_Q = \mathcal{N}(\mu_q, \Lambda_q)$.
\end{assumption}
Assumption~\ref{ass:gaussian_query} is practical and consistent with the empirical query statistics of large language models reported in \citet{devoto2025expected,cai2025nqkv}. With $P_Q$ fixed, we compare functions in $L^2(P_Q; \R^d)$, the Hilbert space of functions $f : \R^d \to \R^d$ satisfying $\E_{q \sim P_Q}[\|f(q)\|_2^2] < \infty$, equipped with the inner product and norm
\begin{equation} \label{eq:l2_inner}
\langle f, g \rangle_{P_Q} \Let \E_{q \sim P_Q}\bigl[ f(q)^\top g(q) \bigr], \quad \|f\|_{P_Q} \Let \sqrt{\langle f, f \rangle_{P_Q}} .
\end{equation}
Because $0 < \frac{w_i(q)}{Z(q)} \le 1$ for every $q$, we have
\begin{equation} \label{eq:readout_bound}
\|G_i^Z\|_{P_Q}^2 = \E_{q \sim P_Q}\Bigl[ \Bigl( \frac{w_i(q)}{Z(q)} \Bigr)^{\!2} \|v_i\|_2^2 \Bigr] \le \|v_i\|_2^2 < \infty ,
\end{equation}
so every readout belongs to $L^2(P_Q; \R^d)$.
 
\textbf{From readouts to surrogates.} The geometry~\eqref{eq:l2_inner} on the readouts themselves remains impractical, and the obstacle is the normalizer $Z(q)$. First, $Z(q)$ is shared by every pair, so it singles out no pair by itself, although it reweights the queries and can therefore affect the ranking (\appref{app:normalizer_theory}). Second, $Z(q)$ is unpredictable at eviction time: the sum in \eqref{eq:future_readout} runs over the cache at readout time, a set shaped by future eviction steps and future incoming pairs, both unknown when the score must be computed. These two observations motivate removing $Z(q)$ from the comparison.
 
Removing $Z(q)$ naively, however, distorts the magnitude. The unnormalized function $q \mapsto w_i(q)\, v_i$ has norm $\|w_i\|_{P_Q}\, \|v_i\|_2$, where the \emph{mass} $\|w_i\|_{P_Q} \Let \sqrt{\E_{q \sim P_Q}[w_i(q)^2]}$ is exponential in the key under Assumption~\ref{ass:gaussian_query} and varies by orders of magnitude across the pool, in contrast with the uniform bound~\eqref{eq:readout_bound}. We therefore replace $Z(q)$ by the pair-specific constant $Z_i \Let \|w_i\|_{P_Q}$, which restores the magnitude of the true readout: the surrogate
\begin{equation} \label{eq:contrib}
G_i(q) \Let \frac{w_i(q)}{\|w_i\|_{P_Q}}\, v_i
\end{equation}
satisfies $\|G_i\|_{P_Q} = \|v_i\|_2$, attaining the bound~\eqref{eq:readout_bound} with equality. The ablation study on this replacement is presented in \appref{sec:abb_replacement_norm}.
 
\textbf{Similarity of surrogates.} We measure the alignment between two pairs by the Gram matrix of their surrogates,
\begin{equation} \label{eq:H_def}
H_{ij} \Let \langle G_i, G_j \rangle_{P_Q}
= \bigl( v_i^\top v_j \bigr) \cdot \frac{\E_{q \sim P_Q}\bigl[ w_i(q)\, w_j(q) \bigr]}{\|w_i\|_{P_Q}\, \|w_j\|_{P_Q}} ,
\end{equation}
where the second factor is the cosine of the profiles $w_i$ and $w_j$ in $L^2(P_Q)$ and decides whether the two pairs are read by the same queries. Under Assumption~\ref{ass:gaussian_query}, this factor admits a closed form, and we have the following result.
\begin{proposition}[Closed form of the similarity] \label{prop:H_form}
Under Assumption~\ref{ass:gaussian_query}, the Gram matrix~\eqref{eq:H_def} factors into a value term and a key term,
\begin{equation} \label{eq:H_form}
H_{ij} = \underbrace{v_i^\top v_j}_{\text{value}} \cdot \underbrace{\exp\!\Bigl( -\frac{1}{2d}\, (k_i - k_j)^\top \Lambda_q\, (k_i - k_j) \Bigr)}_{\text{key RBF under } \Lambda_q} .
\end{equation}
\end{proposition}
The proof of Proposition~\ref{prop:H_form} is given in \appref{app:H_form}. In our experiments, we follow \citet{devoto2025expected} to estimate $ \Lambda_q$. Details on the estimator are presented in \appref{app:lambda_q}. Both factors in \eqref{eq:H_form} are positive semidefinite kernels, and their entrywise product is positive semidefinite by the Schur product theorem~\citep[Theorem~VII]{schur}. Hence $H \succeq 0$.
 
\textbf{Scoring by atypicality.} We measure the atypicality of pair $i$ as its inability to be reconstructed from the rest of the pool,
\begin{equation} \label{eq:loo_G}
\delta_i \Let \min_{\alpha \in \R^{N-1}} \Bigl( \bigl\| G_i - \sum_{j \ne i} \alpha_j\, G_j \bigr\|_{P_Q}^{2} + \lambda \|\alpha\|_2^2 \Bigr) ,
\end{equation}
with a ridge parameter $\lambda > 0$. Computing $\delta_i$ for every pair would require $N$ separate regressions. The following identity collapses them into a single inverse of $H$.
\begin{lemma} \label{lem:loo}
For $\lambda > 0$, the residual $\delta_i$ is a strictly increasing function of $s_i \Let \bigl[ H (H + \lambda I_N)^{-1} \bigr]_{ii}$. Ranking the pairs by $\delta_i$ therefore coincides with ranking by $s_i$.
\end{lemma}
The proof is given in \appref{app:loo}. The score $s_i$ is thus computable for the whole pool from a single inverse of $H$, and we retain the $B$ pairs of highest score. Beyond the atypicality, the score carries a second meaning: $s_i$ is the ridge leverage score of $H$ in the sense of \citet{alaoui2015fast}, which casts our rule as the standard leverage heuristic for Nystr\"om landmark selection, favoring pairs whose readouts help reconstruct the whole pool, though the top-$B$ set need not be the optimal subset; we discuss this in \appref{app:nystrom}.
 
\section{A Scalable Score}
\label{sec:separable}
 
The score $s_i = [H(H + \lambda I_N)^{-1}]_{ii}$ inverts an $N \times N$ matrix at cost $O(N^3)$ by Cholesky factorization per eviction step. We reduce this cost in two steps: an atomic form that moves the inverse off the pool dimension, and a random-feature realization that makes it finite-dimensional.
 
\subsection{Atomic Form}
\label{sec:atomic}
 
To move the inverse off the pool dimension $N$, we factor the Gram matrix through per-pair atoms, as follows.
 
\begin{proposition}[Atomic form of the score] \label{prop:product_kernel}
Let $a_i \Let v_i \otimes \Psi(k_i)$ and $A \Let [a_1, \ldots, a_N]$, where $\otimes$ is the Kronecker product and $\Psi : \R^d \to \mathcal{H}$ is the feature map of the key kernel into its reproducing-kernel Hilbert space $\mathcal{H}$,
\[
\Psi(k) \Let \exp\!\Bigl( -\frac{k^\top \Lambda_q k}{2d} \Bigr) \Bigl( \frac{(\Lambda_q^{1/2} k)^{\otimes n}}{\sqrt{n!}\, d^{n/2}} \Bigr)_{n \ge 0} .
\]
Then $H = A^\top A$, and the score of Lemma~\ref{lem:loo} equals
\begin{equation} \label{eq:pushthrough}
s_i = a_i^\top \bigl( A A^\top + \lambda I \bigr)^{-1} a_i .
\end{equation}
\end{proposition}
 
The proof is given in \appref{app:product_kernel}. Proposition~\ref{prop:product_kernel} moves the inverse from the $N \times N$ Gram matrix $A^\top A$ to the atom operator $A A^\top$, whose dimension is that of a single atom rather than the pool. The atom is infinite-dimensional, but this form opens it to approximation by a random feature of dimension $D$ that reproduces the atom inner products in expectation, reducing the per-step cost from $O(N^3)$ to $O(N D^2)$, linear in the pool size.
 
\subsection{Random-Feature Realization}
\label{sec:rff}
 
Proposition~\ref{prop:product_kernel} reduces the score to inner products of the atoms $a_i = v_i \otimes \Psi(k_i)$, but each atom is infinite-dimensional. We replace it by a finite random feature $\zeta_i \in \R^D$ whose inner products reproduce those of the atoms in expectation. The atom factors into a value part $v_i$ and a key part $\Psi(k_i)$, so we realize each part by an independent random feature and multiply: with $\{(\omega_r, b_r, g_r)\}_{r=1}^{D}$ drawn i.i.d.,
\begin{equation} \label{eq:rff}
[\zeta_i]_r \Let \sqrt{\frac{2}{D}}\, \cos(\omega_r^\top k_i + b_r)\,(g_r^\top v_i) ,
\end{equation}
where, mutually independently, $\omega_r \sim \mathcal{N}(0, \tfrac{1}{d}\Lambda_q)$, $b_r \sim \mathrm{Unif}[0, 2\pi]$, and the entries of $g_r$ are i.i.d.\ $\mathrm{Unif}\{-1, +1\}$.
The cosine factor is a random Fourier feature realizing the key part $\Psi(k_i)$, and the Rademacher projection $g_r^\top v_i$ realizes the value part $v_i$. Collecting the features as $Z \Let [\zeta_1, \ldots, \zeta_N] \in \R^{D \times N}$, the realized Gram matrix $\hat{H} \Let Z^\top Z$ is unbiased for $H$.
 
\begin{proposition}[Unbiased realization] \label{prop:rff}
Over the draw of the features, $\E[\zeta_i^\top \zeta_j] = H_{ij}$ for every $i, j$, hence $\E[\hat{H}] = H$; moreover $\hat{H} \succeq 0$.
\end{proposition}
The proof is given in \appref{app:rff_unbiased}. Since $\hat{H}$ estimates $H$ without bias, we score on $\hat{H}$ in place of $H$. Substituting into the score and reducing to the $D \times D$ side as in Proposition~\ref{prop:product_kernel},
\begin{equation} \label{eq:score_rff}
\hat{s}_i \Let \bigl[ \hat{H} ( \hat{H} + \lambda I_N )^{-1} \bigr]_{ii} = \zeta_i^\top \bigl( Z Z^\top + \lambda I_D \bigr)^{-1} \zeta_i .
\end{equation}
The operator $Z Z^\top \in \R^{D \times D}$ is formed in $O(N D^2)$ and inverted once in $O(D^3)$, after which each score is a quadratic form in $O(D^2)$; the total cost is $O(N D^2 + D^3)$ per eviction step, linear in the pool size. 
 
Scoring on $\hat{H}$ in place of $H$ perturbs every score, and the next theorem bounds the probability that this perturbation alters the selected set.
 
\begin{theorem}[Top-$B$ consistency of the realized selection] \label{thm:topb}
Let $s_{(1)} \ge \cdots \ge s_{(N)}$ denote the exact scores in nonincreasing order, assume the margin $\Delta \Let s_{(B)} - s_{(B+1)}$ is positive, and let $\mathcal{S}^\star$ denote the unique set of $B$ pairs of highest exact score. Let $V \Let [v_1, \ldots, v_N] \in \R^{d \times N}$ collect the values, let $\|\cdot\|_2$ denote the spectral norm, set $d_{\mathrm{eff}}(\lambda) \Let \tr\bigl[ H (H + \lambda I_N)^{-1} \bigr]$, and fix $\rho \in (0, 1)$. If $\|H\|_2 \ge \lambda$ and
\begin{equation} \label{eq:D-topb}
D \;\ge\; \frac{256 \, d \, \|V\|_2^2}{3 \, \lambda \, \Delta^2} \, \log \frac{16 \, d_{\mathrm{eff}}(\lambda)}{\rho} ,
\end{equation}
then, with probability at least $1 - \rho$ over the draw of the features, the $B$ pairs of highest realized score $\hat{s}_i$ are exactly the pairs of $\mathcal{S}^\star$, under any tie-breaking rule.
\end{theorem}
 
The proof, given in \appref{app:topb}, reduces the failure event to a single matrix concentration bound, so no union bound over the competing pairs of the pool is incurred. The quadratic dependence on the margin $\Delta$ is intrinsic, because each realized score fluctuates at the scale $D^{-1/2}$. \Appref{app:rff_empirical} examines this bound empirically, measuring how the realized selection agrees with the exact one as $D$ grows. The bound is a worst-case certificate. Because the empirical margins are tiny, it calls for $D$ far above the deployed $D = 256$, whose success is empirical, with a $91$--$95\%$ overlap between the realized and exact top-$B$ sets.

\section{Experimental Results}
\label{sec:experiments}
 
\textbf{Setup.} Our method and baselines are implemented on KV Press~\citep{devoto2024simple}\footnote{\url{https://github.com/NVIDIA/kvpress}}, a unified framework for KV cache eviction. We customize it with a chunk-wise press that applies the eviction protocol of Section~\ref{sec:chunkwise} during prefill at a chunk size of $C = 2048$. Every method runs in this harness, differing only in the scoring function; budgets, context lengths, and metrics are stated per benchmark.
 
\textbf{QUILL configuration.} We use a random-feature dimension of $D = 256$ for every model, and set the ridge $\lambda$ to a fixed fraction $\theta = 0.05$ of the mean diagonal of $\hat{H}$, making it scale-free across heads and layers. The query covariance $\Lambda_q$ is formed from $n_{\mathrm{future}} = 512$ averaged-RoPE query positions, detailed in \appref{app:lambda_q}. All random components of the realization in Section~\ref{sec:rff} are drawn once with a fixed seed, held fixed across all experiments.
 
\textbf{Baselines.} We compare against five eviction methods: KeyDiff~\citep{park2026keydiff}, ManifoldKV~\citep{datta2026manifoldkv}, CapKV~\citep{yang2026rethinking}, EA~\citep{devoto2025expected}, and TOVA~\citep{oren2024transformers}. We also report the un-evicted full cache. Unless stated otherwise, we hold the budget uniform across heads to isolate the scoring effect, and revisit adaptive head allocation in Section~\ref{subsec:adaptive-allocation}.
 
\textbf{Benchmarks.} We evaluate on three standard benchmarks for eviction methods, two prefill-heavy and one decoding-heavy. On the prefill-heavy benchmarks we evaluate three instruction-tuned models from popular families, all supporting long contexts: Llama-3.2-3B-Instruct~\citep{grattafiori2024llama}, Qwen3-4B-Instruct-2507~\citep{yang2025qwen3}, and Ministral-8B-Instruct-2410. The decoding-heavy benchmark instead requires models that produce extended chains of thought, so we evaluate Qwen3-4B-Instruct-2507 together with Phi-4-mini-reasoning~\citep{xu2025phi}.
\begin{itemize}[leftmargin=5mm,itemsep=1pt,topsep=2pt]
\item \textbf{LongBench}~\citep{bai2024longbench}: $16$ real-world long-document tasks, each with its official metric. We run all methods under a tight $25\%$ and a relaxed $50\%$ budget, and report the per-model macro-average over the $16$ tasks.
\item \textbf{RULER}~\citep{hsieh2024ruler}: a synthetic length-stress retrieval suite. We sweep context lengths $\{4, 8, 16, 32, 64\}$K at the same two budgets and report the macro-average over its $13$ subtasks per length.
\item \textbf{AIME-25}: American Invitational Mathematics Examination (AIME) 2025, stressing whether eviction preserves the reasoning state built during a long generation. We use a $32$K generation budget with an absolute cache budget swept over $\{512, 1024, 2048, 4096\}$ tokens, and report Mean@$4$ and Pass@$4$.
\end{itemize}

Beyond main experiments, \appref{app:ablation} ablates the feature dimension $D$ and the surrogate normalizer.

\subsection{LongBench}

Table~\ref{tab:lb_avg} reports the LongBench macro-averages of all methods on the three backbones at the $25\%$ and $50\%$ budgets. Per-subtask scores are in \appref{app:lb_full}. On Llama-3.2-3B-Instruct, we observe that QUILL and KeyDiff are comparable and lead the other methods at both budgets: $35.52$ versus $35.53$ at $25\%$, and $37.65$ versus $37.56$ at $50\%$, with QUILL within $0.11$ points of the full cache. On Qwen3-4B-Instruct-2507 the ordering reverses. KeyDiff drops to $28.78$ at $25\%$, the weakest of all methods and more than $16$ points below the full cache. ManifoldKV, which also scores by key atypicality, fares better but stays behind CapKV and QUILL. This is the channel-location effect of Section~\ref{sec:mot_channel} surfacing downstream: on Qwen, the informative signal resides more in the values, and scores that measure atypicality on the keys alone miss much of it. On Ministral-8B-Instruct-2410, KeyDiff recovers to second place while the value-side scores trail. No baseline remains competitive on all three backbones. QUILL is the only method that does. It leads every column except Llama at $25\%$, where it trails KeyDiff by $0.01$ points, and in the cross-model mean it is ahead of the best baseline by $2.44$ points at $25\%$ and $1.10$ at $50\%$.

\begin{table}[t]
\centering
\setlength{\tabcolsep}{4pt}
\renewcommand{\arraystretch}{1.15}
\resizebox{\linewidth}{!}{
\begin{tabular}{l cc cc cc cc}
\toprule
 & \multicolumn{2}{c}{Llama-3.2-3B} & \multicolumn{2}{c}{Qwen3-4B} & \multicolumn{2}{c}{Ministral-8B} & \multicolumn{2}{c}{Mean} \\
\cmidrule(lr){2-3}\cmidrule(lr){4-5}\cmidrule(lr){6-7}\cmidrule(lr){8-9}
Method & $25\%$ & $50\%$ & $25\%$ & $50\%$ & $25\%$ & $50\%$ & $25\%$ & $50\%$ \\
\midrule
Full Attention & \multicolumn{2}{c}{$37.76$} & \multicolumn{2}{c}{$45.13$} & \multicolumn{2}{c}{$49.16$} & \multicolumn{2}{c}{$44.02$} \\
\midrule
KeyDiff    & $\mathbf{35.53}$ & $37.56$ & $28.78$ & $37.42$ & $44.79$ & $47.68$ & $36.37$ & $40.89$ \\
CapKV      & $32.98$ & $36.33$ & $40.66$ & $43.54$ & $42.59$ & $47.89$ & $38.74$ & $42.59$ \\
EA         & $32.77$ & $37.12$ & $37.27$ & $42.83$ & $41.20$ & $46.69$ & $37.08$ & $42.21$ \\
TOVA       & $32.01$ & $35.91$ & $36.01$ & $41.10$ & $40.97$ & $46.24$ & $36.33$ & $41.08$ \\
ManifoldKV & $32.43$ & $36.49$ & $37.75$ & $42.40$ & $43.02$ & $47.33$ & $37.73$ & $42.07$ \\
\rowcolor{gray!10}
\textbf{QUILL} & $35.52$ & $\mathbf{37.65}$ & $\mathbf{41.55}$ & $\mathbf{44.44}$ & $\mathbf{46.48}$ & $\mathbf{48.98}$ & $\mathbf{41.18}$ & $\mathbf{43.69}$ \\
\bottomrule
\end{tabular}}
\caption{LongBench macro-average under uniform head budget; Mean averages the three backbones, abbreviated from Llama-3.2-3B-Instruct, Qwen3-4B-Instruct-2507, and Ministral-8B-Instruct-2410. Best per column in bold.}
\label{tab:lb_avg}
\end{table}

\subsection{RULER}
\label{subsec:ruler}

\begin{figure}
  \centering
  \includegraphics[width=0.47\textwidth]{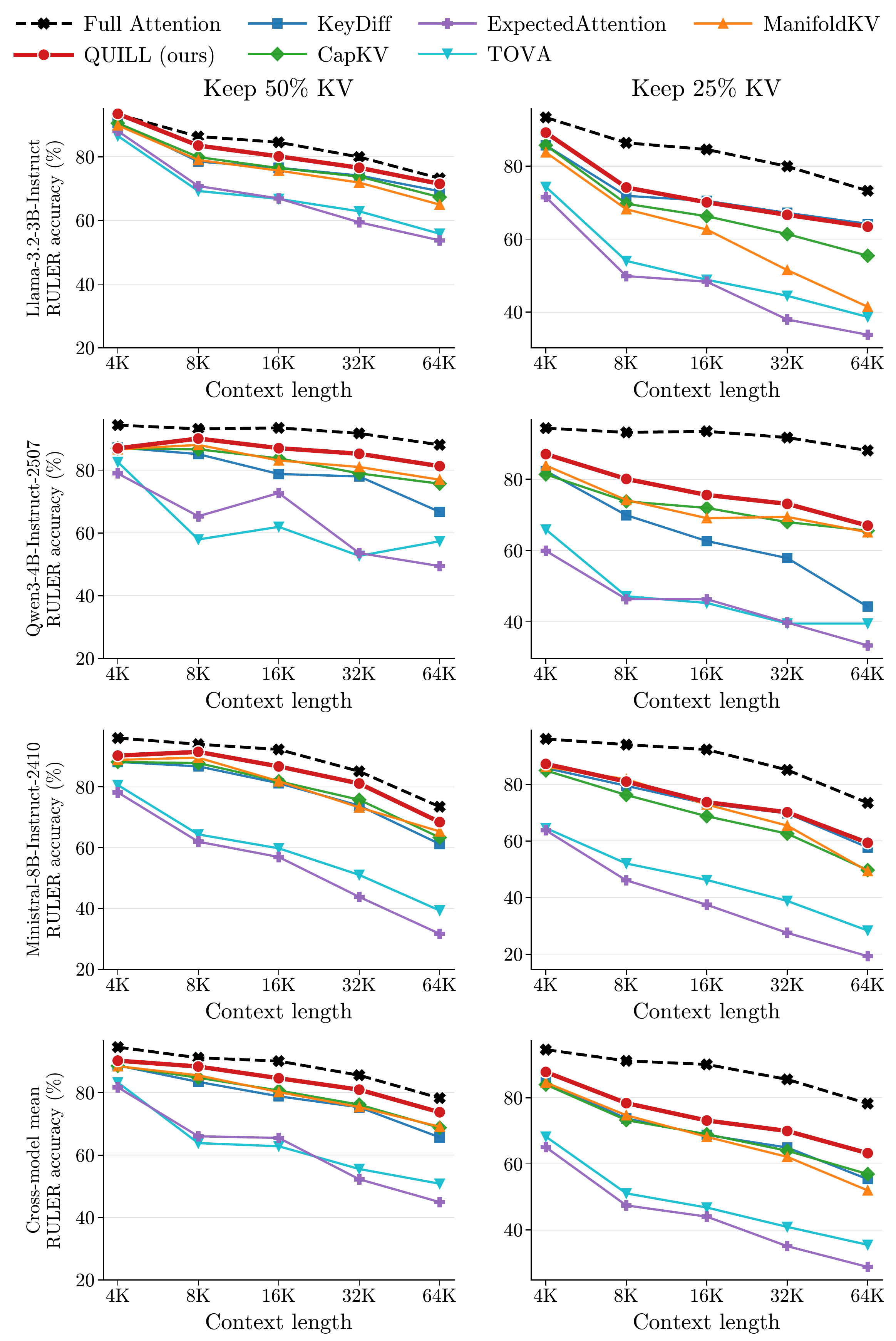}
  \caption{RULER macro accuracy against context length under a uniform per-head KV
  budget, for the $50\%$ budget (left column) and the $25\%$ budget (right column).}
  \label{fig:ruler-macro}
\end{figure}

Figure~\ref{fig:ruler-macro} reports macro accuracy over the $13$ RULER subtasks as a function of context length, while \appref{subsec:ruler-task-breakdown} reports the per-subtask results. Averaged over the three backbones, QUILL leads every baseline at all five context lengths and both budgets. Averaged over contexts, it reaches $83.6$ against $79.8$ for the strongest baseline at the $50\%$ budget, and $74.5$ against $69.5$ at the $25\%$ budget, corresponding to $95.1\%$ and $84.7\%$ of full-cache accuracy. The lead is widest where the task is hardest: at $64$K it reaches $+4.7$ points at the $50\%$ budget and $+6.3$ points at the $25\%$ budget. No baseline is consistently second: CapKV leads them at the $50\%$ budget and KeyDiff at the $25\%$ budget, and their order changes across backbones. QUILL instead stays within a narrow band, retaining $97.1\%$, $93.4\%$, and $94.8\%$ of full-cache accuracy at the $50\%$ budget on the three backbones.

\subsection{AIME-25}
\label{sec:aime}

AIME-25 differs from the previous two benchmarks in where the cache comes from: the prompts are short, and eviction acts on the reasoning trace that the model has just written. On Qwen3-4B-Instruct-2507, QUILL attains the best Pass@$4$ at every budget and the best Mean@$4$ at three of the four. At $B = 4096$ it reaches $45.0$ Mean@$4$, above the un-evicted cache at $41.7$. On Phi-4-mini-reasoning, four of the five baselines collapse to at most $3.3$ Pass@$4$ at every budget. QUILL is the only method above this floor at $B = 512$. At $B = 4096$ it reaches $25.8$ Mean@$4$, within $0.9$ of the un-evicted cache, and ManifoldKV is the only competitive baseline at $21.7$.

\begin{figure}
\centering
\includegraphics[width=0.95\linewidth]{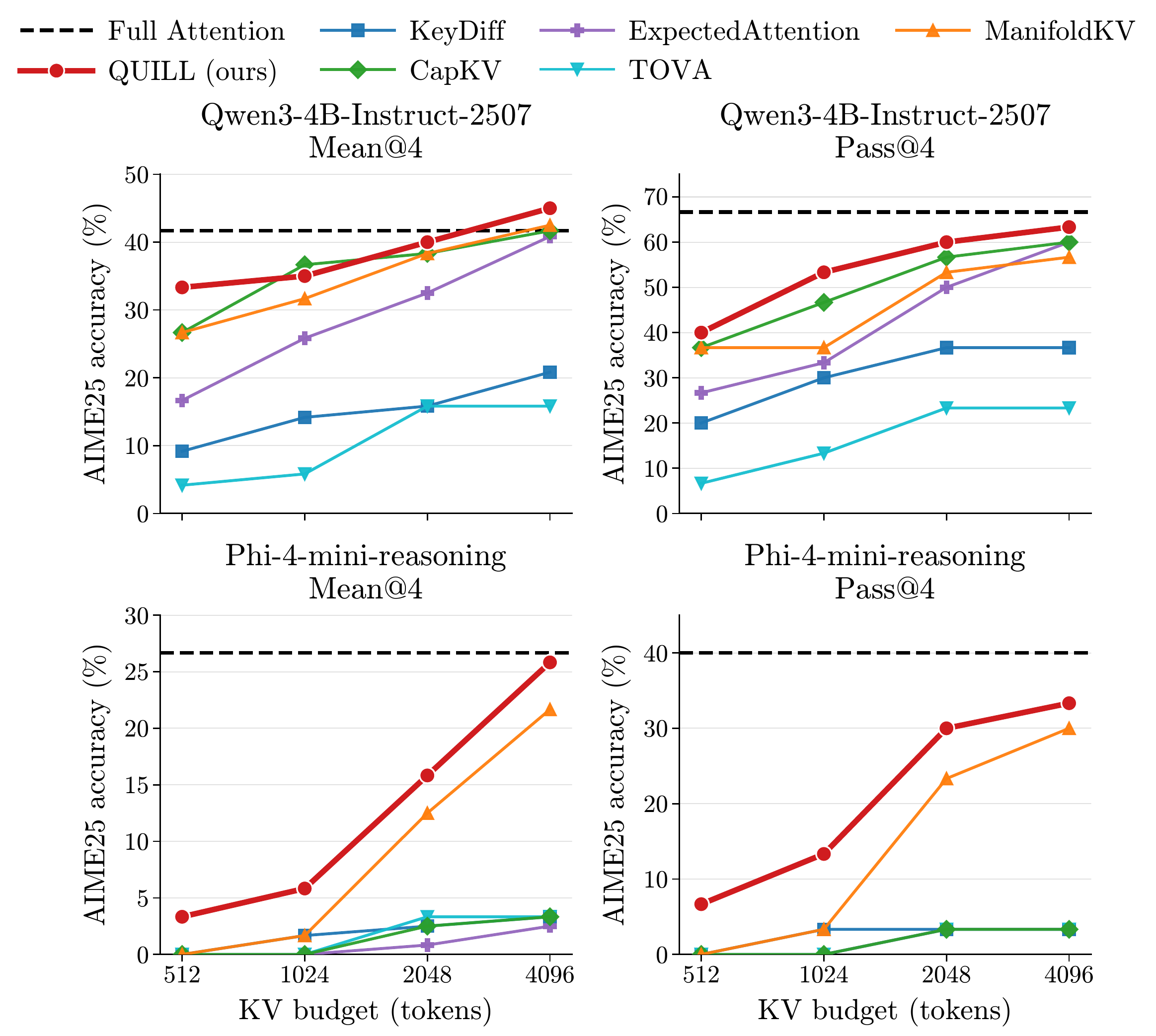}
\caption{AIME-25 accuracy under KV-cache eviction with absolute budgets of $512$ to $4096$ retained tokens.}
\label{fig:aime}
\end{figure}

\subsection{Adaptive Budget Allocation Across Heads}
\label{subsec:adaptive-allocation}

The experiments so far give every head the same budget to isolate the scoring rule. Since some heads benefit from a larger budget, we now apply AdaKV~\citep{feng2026ada} to QUILL and all baselines, which redistributes the budget across heads and leaves each scoring rule untouched. On RULER, adaptive allocation changes the picture qualitatively. QUILL retains $99.8\%$ of full-cache accuracy at the $50\%$ budget and $96.4\%$ at the $25\%$ budget, against $95.1\%$ and $84.7\%$ under a uniform budget. At $64$K with half the cache, it matches the full cache outright, $78.4$ against $78.3$. Retention at the $50\%$ budget is $99.0\%$, $99.9\%$, and $100.4\%$ on the three backbones, so the result is not carried by one architecture. The margin over the baselines widens under the tighter budget, from $+2.2$ points at the $50\%$ budget to $+8.3$ points at the $25\%$ budget, and to $+10.2$ points at $64$K. On LongBench, QUILL keeps the best mean at both budgets, $42.14$ and $44.28$, and at the $50\%$ budget it exceeds the un-evicted cache on all three backbones. It leads the strongest baseline by $2.58$ and $1.13$ points, and remains the only method without a collapse on any backbone: KeyDiff leads on Llama but falls to 35.21 on Qwen, while CapKV and ManifoldKV reverse this.

\begin{table}[t]
\centering
\setlength{\tabcolsep}{4pt}
\renewcommand{\arraystretch}{1.15}
\resizebox{\linewidth}{!}{
\begin{tabular}{l cc cc cc cc}
\toprule
 & \multicolumn{2}{c}{Llama-3.2-3B} & \multicolumn{2}{c}{Qwen3-4B} & \multicolumn{2}{c}{Ministral-8B} & \multicolumn{2}{c}{Mean} \\
\cmidrule(lr){2-3}\cmidrule(lr){4-5}\cmidrule(lr){6-7}\cmidrule(lr){8-9}
Method & $25\%$ & $50\%$ & $25\%$ & $50\%$ & $25\%$ & $50\%$ & $25\%$ & $50\%$ \\
\midrule
Full attention & \multicolumn{2}{c}{$37.76$} & \multicolumn{2}{c}{$45.13$} & \multicolumn{2}{c}{$49.16$} & \multicolumn{2}{c}{$44.02$} \\
\midrule
KeyDiff    & $\mathbf{37.81}$ & $\mathbf{39.10}$ & $35.21$ & $41.57$ & $43.50$ & $48.14$ & $38.84$ & $42.94$ \\
CapKV      & $34.13$ & $37.55$ & $41.35$ & $43.89$ & $43.19$ & $48.00$ & $39.56$ & $43.15$ \\
EA         & $33.06$ & $37.39$ & $37.73$ & $43.24$ & $41.38$ & $47.83$ & $37.39$ & $42.82$ \\
TOVA       & $30.36$ & $34.01$ & $34.42$ & $38.18$ & $37.60$ & $42.62$ & $34.12$ & $38.27$ \\
ManifoldKV & $33.84$ & $38.10$ & $41.43$ & $43.91$ & $41.54$ & $45.40$ & $38.94$ & $42.47$ \\
\rowcolor{gray!10}
\textbf{QUILL} & $37.15$ & $38.18$ & $\mathbf{44.07}$ & $\mathbf{45.44}$ & $\mathbf{45.21}$ & $\mathbf{49.23}$ & $\mathbf{42.14}$ & $\mathbf{44.28}$ \\
\bottomrule
\end{tabular}}
\caption{LongBench macro-average under adaptive head allocation with AdaKV, per backbone and budget; Mean averages the three backbones, abbreviated from Llama-3.2-3B-Instruct, Qwen3-4B-Instruct-2507, and Ministral-8B-Instruct-2410. Best per column in bold.}
\label{tab:lb_adakv_avg}
\end{table}
\begin{figure}[t!]
\centering
\includegraphics[width=0.47\textwidth]{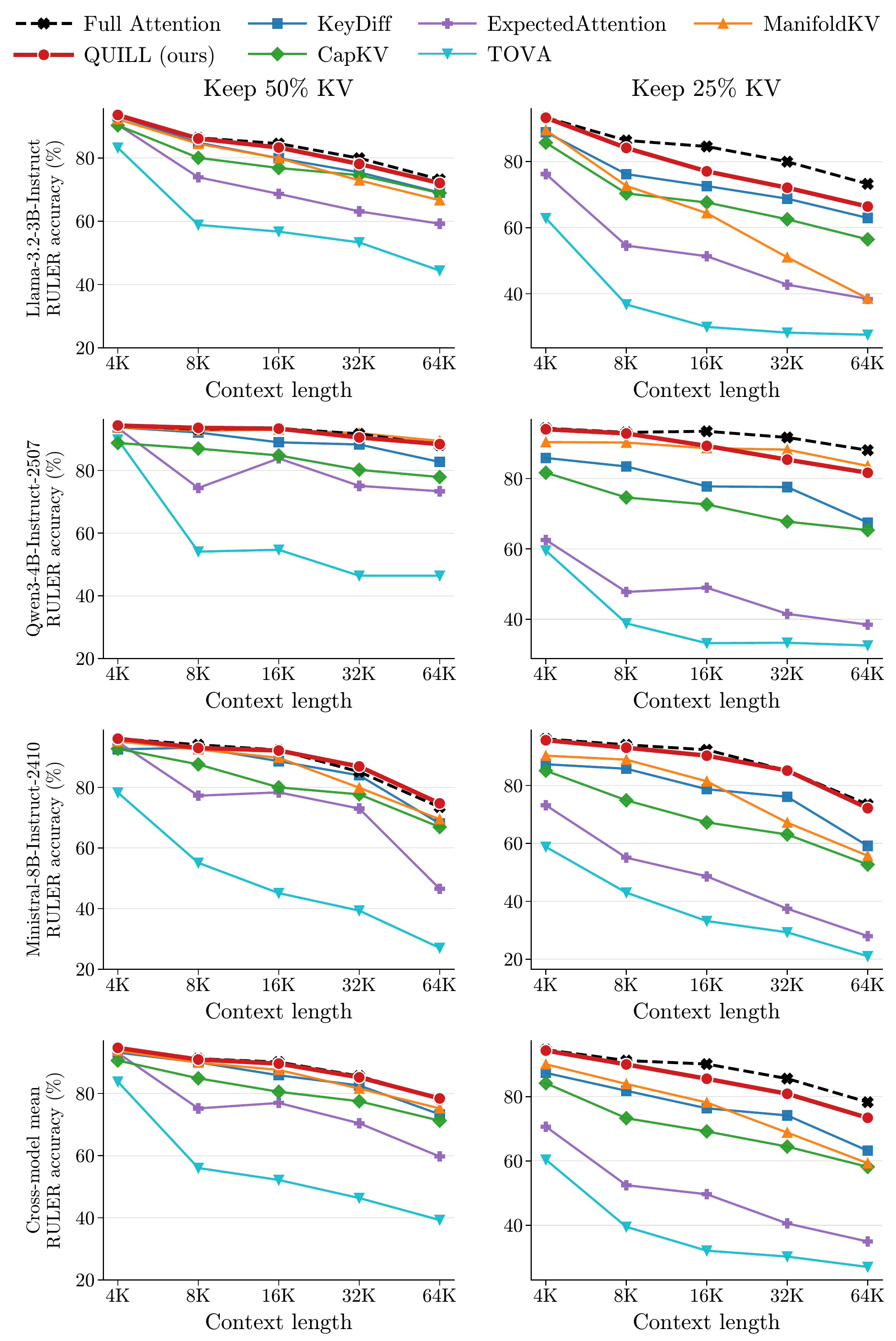}
\caption{RULER macro accuracy over the $13$ subtasks against context length under adaptive head allocation with AdaKV, at the $50\%$ budget (top row) and the $25\%$ budget (bottom row).}
\label{fig:ruler-macro-adakv}
\end{figure}

\subsection{On the Efficiency of Eviction}
\label{sec:efficiency}

\begin{table}[t]
\centering
\small
\setlength{\tabcolsep}{2.5pt}
\renewcommand{\arraystretch}{1.1}
\begin{tabular}{l cc cc cc cc}
\toprule
Context & \multicolumn{4}{c}{$32$K} & \multicolumn{4}{c}{$64$K} \\
\cmidrule(lr){2-5}\cmidrule(lr){6-9}
Budget & \multicolumn{2}{c}{$50\%$} & \multicolumn{2}{c}{$25\%$} & \multicolumn{2}{c}{$50\%$} & \multicolumn{2}{c}{$25\%$} \\
\cmidrule(lr){2-3}\cmidrule(lr){4-5}\cmidrule(lr){6-7}\cmidrule(lr){8-9}
Metric & tput & mem & tput & mem & tput & mem & tput & mem \\
\midrule
\multicolumn{9}{l}{\emph{Uniform per-head budget}} \\
Best baseline & $1.40$ & $29$ & $1.63$ & $37$ & $1.75$ & $42$ & $1.99$ & $53$ \\
\rowcolor{gray!10}
\textbf{QUILL} & $1.35$ & $29$ & $1.59$ & $37$ & $1.71$ & $42$ & $1.91$ & $52$ \\
\midrule
\multicolumn{9}{l}{\emph{With AdaKV head reallocation}} \\
Best baseline & $1.33$ & $21$ & $1.50$ & $32$ & $1.44$ & $38$ & $1.92$ & $49$ \\
\rowcolor{gray!10}
\textbf{QUILL} & $1.29$ & $20$ & $1.44$ & $31$ & $1.40$ & $36$ & $1.88$ & $46$ \\
\bottomrule
\end{tabular}
\caption{Throughput speed-up (tput) and peak-memory reduction in percent (mem) over the un-evicted cache, averaged over four models at $2048$ generated tokens; higher is better. Best baseline is the fastest baseline per column.}
\label{tab:efficiency}
\end{table}

Table~\ref{tab:efficiency} reports throughput and peak memory against the un-evicted cache. QUILL trails the cheapest scorers by $0.04$ to $0.08\times$ in throughput and by at most three points of memory reduction, because it materializes the random features of Section~\ref{sec:rff} and inverts a $D \times D$ operator with $D = 256$. Neither cost is material. An eviction step fires once per $2048$ tokens, so over a long decode the saving from attending to a smaller cache dominates the cost of scoring.

\section{Conclusion}
\label{sec:conclusion}

QUILL scores a KV pair by the atypicality of the readout it offers to queries, rather than by the atypicality of its key or its value alone. Under a Gaussian query model, this atypicality has a closed form as a ridge leverage score that couples the two channels through the query covariance, and a random-feature realization makes it linear in the pool size for a fixed feature dimension, with a worst-case guarantee on the selected pairs. Across diverse benchmarks, QUILL is the only method that stays competitive on every backbone. A limitation of QUILL is that it acts on a surrogate of the readout rather than on the readout itself, because the softmax normalizer depends on the cache at readout time and is unknown when the score must be computed.

\bibliography{ref}
\ifextended
\appendix

\clearpage
\section{Technical results}
 
\subsection{Proof of Proposition (CapKV)}
\label{app:capkv}
 
\begin{proof}[Proof of Proposition (CapKV)]
Write $u_i \Let \sqrt{w_i}\, v_i \in \R^d$ and let $U_{-i} \Let [u_j]_{j \ne i}$ collect the other atoms as columns. The leave-one-out ridge residual of $u_i$ is
\begin{align*}
\delta_i &\Let \min_{\alpha \in \R^{N-1}} \Bigl( \| u_i - U_{-i}\, \alpha \|_2^2 + \|\alpha\|_2^2 \Bigr) \\
&= u_i^\top \bigl( I_d + U_{-i} U_{-i}^\top \bigr)^{-1} u_i ,
\end{align*}
where the minimizer is $\alpha^\star = ( U_{-i}^\top U_{-i} + I )^{-1} U_{-i}^\top u_i$ and the second equality is the push-through identity $I - U_{-i}( U_{-i}^\top U_{-i} + I )^{-1} U_{-i}^\top = ( I_d + U_{-i} U_{-i}^\top )^{-1}$. Writing $A \Let I_d + \sum_j u_j u_j^\top = ( I_d + U_{-i} U_{-i}^\top ) + u_i u_i^\top$, the Sherman--Morrison identity gives
\begin{align*}
s_i &= u_i^\top A^{-1} u_i \\
&= \frac{u_i^\top ( I_d + U_{-i} U_{-i}^\top )^{-1} u_i}{1 + u_i^\top ( I_d + U_{-i} U_{-i}^\top )^{-1} u_i} \\
&= \frac{\delta_i}{1 + \delta_i} .
\end{align*}
The left-hand side is the CapKV score, and since $t \mapsto \frac{t}{1+t}$ is strictly increasing on $[0, \infty)$, $s_i$ is a strictly increasing function of $\delta_i$.
 
Without the ridge term, the residual factorizes. Substituting $u_j = \sqrt{w_j}\, v_j$ and changing variables to $\gamma_j \Let \alpha_j \sqrt{\frac{w_j}{w_i}}$, a bijection of $\R^{N-1}$ since every $w_j > 0$,
\begin{align*}
\delta_i^{\,0} &\Let \min_{\alpha} \| u_i - U_{-i} \alpha \|_2^2 \\
&= \min_{\gamma} \bigl\| \sqrt{w_i}\, v_i - \sqrt{w_i} \sum_{j \ne i} \gamma_j\, v_j \bigr\|_2^2 \\
&= w_i \min_{\gamma} \bigl\| v_i - \sum_{j \ne i} \gamma_j\, v_j \bigr\|_2^2 ,
\end{align*}
using the homogeneity of the squared norm, which is the claimed factorization. Finally, for a generic collection with $N - 1 \ge d$ the vectors $\{v_j\}_{j \ne i}$ span $\R^d$, so $v_i$ lies in their span and $\delta_i^{\,0} = 0$. This completes the proof.
\end{proof}
 
\subsection{Proof of Proposition~\ref{prop:H_form}}
\label{app:H_form}
\begin{proof}[Proof of Proposition~\ref{prop:H_form}]
Since $v_i, v_j$ are constant in $q$, expanding \eqref{eq:H_def} from the definition \eqref{eq:contrib} gives
\begin{equation*}
H_{ij} = \bigl( v_i^\top v_j \bigr) \cdot \frac{\E_q\!\bigl[ \exp(\frac{q^\top (k_i + k_j)}{\sqrt d}) \bigr]}{\sqrt{\E_q\!\bigl[ \exp(\frac{2 q^\top k_i}{\sqrt d}) \bigr]\, \E_q\!\bigl[ \exp(\frac{2 q^\top k_j}{\sqrt d}) \bigr]}} ,
\end{equation*}
where $\|w_i\|_{P_Q}^2 = \E_q\bigl[ \exp(\frac{2 q^\top k_i}{\sqrt d}) \bigr]$. We evaluate the three expectations under Assumption~\ref{ass:gaussian_query}. For a Gaussian $q \sim \mathcal{N}(\mu_q, \Lambda_q)$ and any vector $t$, the expectation $\E_q[\exp(t^\top q)] = \exp\bigl(t^\top \mu_q + \frac12 t^\top \Lambda_q t\bigr)$. Applying this with $t = \frac{k_i + k_j}{\sqrt d}$, $t = \frac{2 k_i}{\sqrt d}$, and $t = \frac{2 k_j}{\sqrt d}$,
\begin{align*}
\E_q\!\Bigl[ \exp\bigl(\tfrac{q^\top (k_i + k_j)}{\sqrt d}\bigr) \Bigr] &= \exp\!\Bigl( \frac{(k_i + k_j)^\top \mu_q}{\sqrt d} \\
&\quad + \frac{(k_i + k_j)^\top \Lambda_q (k_i + k_j)}{2d} \Bigr) , \\
\E_q\!\Bigl[ \exp\bigl(\tfrac{2 q^\top k_i}{\sqrt d}\bigr) \Bigr] &= \exp\!\Bigl( \frac{2 k_i^\top \mu_q}{\sqrt d} + \frac{2 k_i^\top \Lambda_q k_i}{d} \Bigr) , \\
\E_q\!\Bigl[ \exp\bigl(\tfrac{2 q^\top k_j}{\sqrt d}\bigr) \Bigr] &= \exp\!\Bigl( \frac{2 k_j^\top \mu_q}{\sqrt d} + \frac{2 k_j^\top \Lambda_q k_j}{d} \Bigr) .
\end{align*}
Substituting these into $H_{ij}$, we have
\begin{align*}
H_{ij} &= \bigl( v_i^\top v_j \bigr) \exp\!\Bigl( \frac{(k_i + k_j)^\top \mu_q}{\sqrt d} \\
&\quad + \frac{(k_i + k_j)^\top \Lambda_q (k_i + k_j)}{2d} - \frac{k_i^\top \mu_q}{\sqrt d} \\
&\quad - \frac{k_j^\top \mu_q}{\sqrt d} - \frac{k_i^\top \Lambda_q k_i}{d} - \frac{k_j^\top \Lambda_q k_j}{d} \Bigr) \\
&= \bigl( v_i^\top v_j \bigr) \exp\!\Bigl( -\frac{(k_i - k_j)^\top \Lambda_q (k_i - k_j)}{2d} \Bigr),
\end{align*}
which is \eqref{eq:H_form}. This completes the proof.
\end{proof}
 
\subsection{Proof of Lemma~\ref{lem:loo}}
\label{app:loo}
\begin{proof}[Proof of Lemma~\ref{lem:loo}]
Fix $i$. Let $H_{-i} \in \R^{(N-1) \times (N-1)}$ denote the principal submatrix of $H$ with row and column $i$ removed, and let $h_i \in \R^{N-1}$ denote the $i$-th column of $H$ with entry $i$ deleted, so that $(h_i)_j = \langle G_j, G_i \rangle_{P_Q}$ for $j \ne i$. Expanding the objective of \eqref{eq:loo_G} in the inner product \eqref{eq:l2_inner} gives
\begin{multline*}
\bigl\| G_i - \sum_{j \ne i} \alpha_j G_j \bigr\|_{P_Q}^{2} + \lambda \|\alpha\|_2^2 \\
= H_{ii} - 2\, \alpha^\top h_i + \alpha^\top \bigl( H_{-i} + \lambda I_{N-1} \bigr) \alpha .
\end{multline*}
Since $H \succeq 0$ and $\lambda > 0$, the matrix $H_{-i} + \lambda I_{N-1}$ is positive definite, so this objective is strictly convex with unique minimizer $\alpha^\star = (H_{-i} + \lambda I_{N-1})^{-1} h_i$. Substituting $\alpha^\star$ back,
\[
\delta_i = H_{ii} - h_i^\top \bigl( H_{-i} + \lambda I_{N-1} \bigr)^{-1} h_i .
\]
We now relate the score to the resolvent of $H$. From the identity $H (H + \lambda I_N)^{-1} = I_N - \lambda (H + \lambda I_N)^{-1}$, the $i$-th diagonal entry is
\[
s_i = \bigl[ H (H + \lambda I_N)^{-1} \bigr]_{ii} = 1 - \lambda \bigl[ (H + \lambda I_N)^{-1} \bigr]_{ii} .
\]
Permuting index $i$ to the first position, $H + \lambda I_N$ has the block form with diagonal block $H_{ii} + \lambda$, off-diagonal block $h_i$, and remaining block $H_{-i} + \lambda I_{N-1}$. The block inversion formula gives its $i$-th diagonal entry as the reciprocal of the Schur complement,
\begin{align*}
\bigl[ (H + \lambda I_N)^{-1} \bigr]_{ii}^{-1} &= H_{ii} + \lambda - h_i^\top \bigl( H_{-i} + \lambda I_{N-1} \bigr)^{-1} h_i \\
&= \delta_i + \lambda ,
\end{align*}
where the second equality substitutes the expression for $\delta_i$, and the Schur complement $\delta_i + \lambda$ is positive since $H + \lambda I_N \succ 0$. Combining the last two displays,
\[
s_i = 1 - \frac{\lambda}{\delta_i + \lambda} = \frac{\delta_i}{\delta_i + \lambda} ,
\]
which is the claimed identity. Since $\frac{\mathrm{d}}{\mathrm{d}t} \frac{t}{t + \lambda} = \frac{\lambda}{(t + \lambda)^2} > 0$, the map $t \mapsto \frac{t}{t + \lambda}$ is strictly increasing on $[0, \infty)$, so ranking by $s_i$ coincides with ranking by $\delta_i$. This completes the proof.
\end{proof}
 
\subsection{Proof of Proposition~\ref{prop:product_kernel}}
\label{app:product_kernel}
 
\begin{proof}[Proof of Proposition~\ref{prop:product_kernel}]
The proof has two steps: we identify $A^\top A$ with $H$, then move the inverse to the atom operator by the push-through identity.
 
 The Kronecker product satisfies $(v_i \otimes \Psi(k_i))^\top (v_j \otimes \Psi(k_j)) = (v_i^\top v_j)(\Psi(k_i)^\top \Psi(k_j))$, so
\[
(A^\top A)_{ij} = a_i^\top a_j = (v_i^\top v_j)\,\bigl(\Psi(k_i)^\top \Psi(k_j)\bigr) ,
\]
a value term times a key term. The value term matches the value inner product of \eqref{eq:H_form}. For the key term, write $\tilde{k} \Let \Lambda_q^{1/2} k$, so that $\Psi(k)$ has $n$-th block $\exp\!\bigl( -\tfrac{\|\tilde{k}\|_2^2}{2d} \bigr) \frac{\tilde{k}^{\otimes n}}{\sqrt{n!}\, d^{n/2}}$. The Kronecker identity $\langle x^{\otimes n}, y^{\otimes n} \rangle = (x^\top y)^n$ and the Taylor series of the exponential give
\begin{align*}
\Psi(k_i)^\top \Psi(k_j)
&= \exp\!\Bigl( -\frac{\|\tilde{k}_i\|_2^2 + \|\tilde{k}_j\|_2^2}{2d} \Bigr) \sum_{n \ge 0} \frac{(\tilde{k}_i^\top \tilde{k}_j)^n}{n!\, d^n} \\
&= \exp\!\Bigl( -\frac{\|\tilde{k}_i\|_2^2 + \|\tilde{k}_j\|_2^2}{2d} \Bigr) \exp\!\Bigl( \frac{\tilde{k}_i^\top \tilde{k}_j}{d} \Bigr) \\
&= \exp\!\Bigl( -\frac{\|\tilde{k}_i - \tilde{k}_j\|_2^2}{2d} \Bigr) \\
&= \exp\!\Bigl( -\frac{1}{2d}(k_i - k_j)^\top \Lambda_q (k_i - k_j) \Bigr) ,
\end{align*}
the key kernel of \eqref{eq:H_form}. Hence $(A^\top A)_{ij} = H_{ij}$ for all $i, j$, so $H = A^\top A$.
 
With $H = A^\top A$, the push-through identity $(A^\top A + \lambda I_N)^{-1} A^\top = A^\top (A A^\top + \lambda I)^{-1}$ gives
\[
H (H + \lambda I_N)^{-1} = A^\top (A A^\top + \lambda I)^{-1} A .
\]
Reading the $i$-th diagonal entry with $A e_i = a_i$,
\begin{align*}
s_i &= \bigl[ H (H + \lambda I_N)^{-1} \bigr]_{ii} \\
&= e_i^\top A^\top (A A^\top + \lambda I)^{-1} A\, e_i \\
&= a_i^\top (A A^\top + \lambda I)^{-1} a_i ,
\end{align*}
which is \eqref{eq:pushthrough}. This completes the proof.
\end{proof}
 
\subsection{Proof of Proposition~\ref{prop:rff}}
\label{app:rff_unbiased}
 
\begin{proof}[Proof of Proposition~\ref{prop:rff}]
We prove the entrywise identity $\E[\zeta_i^\top \zeta_j] = H_{ij}$; the matrix identity and positive semidefiniteness follow.
 
By definition $\zeta_i^\top \zeta_j = \sum_{r=1}^{D} [\zeta_i]_r [\zeta_j]_r$, and the $D$ summands are i.i.d., so $\E[\zeta_i^\top \zeta_j] = D\, \E\bigl[ [\zeta_i]_1 [\zeta_j]_1 \bigr]$. Within a single coordinate, $(\omega_1, b_1)$ is drawn independently of $g_1$, so the expectation factors,
\begin{multline*}
\E\bigl[ [\zeta_i]_1 [\zeta_j]_1 \bigr] = \frac{2}{D}\, \E\bigl[ \cos(\omega_1^\top k_i + b_1) \cos(\omega_1^\top k_j + b_1) \bigr] \\
\cdot \E\bigl[ (g_1^\top v_i)(g_1^\top v_j) \bigr] ,
\end{multline*}
where the prefactor collects the two factors $\sqrt{\frac{2}{D}}$.
The Rademacher vector $g_1 \in \{-1, +1\}^d$ has $\E[g_1 g_1^\top] = I_d$: the diagonal entries are $\E[g_{1,a}^2] = 1$, and the off-diagonal entries are $\E[g_{1,a} g_{1,b}] = \E[g_{1,a}] \E[g_{1,b}] = 0$ for $a \ne b$ by independence of the coordinates. Hence
\[
\E\bigl[ (g_1^\top v_i)(g_1^\top v_j) \bigr] = v_i^\top \E[g_1 g_1^\top] v_j = v_i^\top v_j .
\]
With $A = \omega_1^\top k_i + b_1$ and $B = \omega_1^\top k_j + b_1$, the product-to-sum identity gives
\begin{align*}
\cos A \cos B &= \frac{1}{2}\cos(A - B) + \frac{1}{2}\cos(A + B) , \\
A - B &= \omega_1^\top(k_i - k_j) , \\
A + B &= \omega_1^\top(k_i + k_j) + 2 b_1 .
\end{align*}
The first term is free of $b_1$. For the second, fix $\omega_1$ and write $\theta \Let \omega_1^\top(k_i + k_j)$; then
\[
\E_{b_1}\bigl[ \cos(\theta + 2 b_1) \bigr] = \frac{1}{2\pi} \int_0^{2\pi} \cos(\theta + 2 b)\, \mathrm{d}b = 0 ,
\]
since $\sin$ has period $2\pi$. Hence, with $\kappa \Let k_i - k_j$,
\[
\E\bigl[ \cos A \cos B \bigr] = \frac{1}{2}\, \E_{\omega_1}\bigl[ \cos(\omega_1^\top \kappa) \bigr] .
\]
The remaining expectation is the real part of the characteristic function of $\omega_1 \sim \mathcal{N}(0, \tfrac{1}{d}\Lambda_q)$ at $\kappa$; using $\E[e^{\mathrm{i}\, t^\top \omega_1}] = \exp(-\tfrac{1}{2} t^\top \tfrac{1}{d}\Lambda_q\, t)$ with $t = \kappa$, which is real,
\[
\E_{\omega_1}\bigl[ \cos(\omega_1^\top \kappa) \bigr] = \exp\!\Bigl( -\frac{1}{2d}(k_i - k_j)^\top \Lambda_q (k_i - k_j) \Bigr) ,
\]
the key kernel of \eqref{eq:H_form}.
 
A single coordinate has expectation $\tfrac{1}{D}(v_i^\top v_j)$ times the key kernel, which equals $\tfrac{1}{D} H_{ij}$ by \eqref{eq:H_form}. Summing over the $D$ coordinates gives $\E[\zeta_i^\top \zeta_j] = H_{ij}$ for every $i, j$, hence $\E[\hat{H}] = H$. Finally $x^\top \hat{H} x = \|Z x\|_2^2 \ge 0$ for every $x \in \R^N$, so $\hat{H} \succeq 0$. This completes the proof.
\end{proof}

\subsection{Proof of Theorem~\ref{thm:topb}}
\label{app:topb}
 
The proof relies on the following matrix concentration inequality, which we state for symmetric summands. It is the intrinsic-dimension matrix Bernstein inequality of \citet[Theorem~7.3.1]{tropp2015introduction}, in the sample-average form given by \citet[Lemma~7]{avron2017random}.
 
\begin{lemma}[Matrix Bernstein with intrinsic dimension, \citealt{tropp2015introduction}] \label{lem:bernstein}
Let $\Sigma \in \R^{N \times N}$ be fixed, and let $R$ be a random symmetric $N \times N$ matrix with $\E[R] = \Sigma$ and $\|R\|_2 \le L$ almost surely. Let $M$ be a positive semidefinite matrix with $\E[R^2] \preceq M$, and set $m \Let \|M\|_2$ and $\bar{d} \Let \frac{2 \tr(M)}{m}$. Let $R_1, \ldots, R_D$ be independent copies of $R$. Then, for every $t \ge \sqrt{\frac{m}{D}} + \frac{2 L}{3 D}$,
\begin{multline*}
\Pr \biggl( \Bigl\| \frac{1}{D} \sum_{r=1}^{D} R_r - \Sigma \Bigr\|_2 \ge t \biggr) \\
\;\le\; 4 \, \bar{d} \, \exp \Bigl( - \frac{3 \, D \, t^2}{6 \, m + 4 \, L \, t} \Bigr) .
\end{multline*}
\end{lemma}
 
We are now ready to prove Theorem~\ref{thm:topb}.
 
\begin{proof}[Proof of Theorem~\ref{thm:topb}]
Set $\eta \Let \frac{\Delta}{4}$ and consider the two-sided spectral event
\begin{equation} \label{eq:sandwich}
(1 - \eta) \, (H + \lambda I_N) \;\preceq\; \hat{H} + \lambda I_N \;\preceq\; (1 + \eta) \, (H + \lambda I_N) .
\end{equation}
By Lemma~\ref{lem:loo}, every exact score has the form $s_i = \frac{\delta_i}{\delta_i + \lambda}$ with $\delta_i \ge 0$, so $s_i \in [0, 1)$; hence $\Delta \le s_{(B)} < 1$ and $\eta < \frac{1}{4}$. The proof has two parts. Steps~1 and~2 are deterministic and show that, on the event~\eqref{eq:sandwich}, the realized selection coincides with the exact one. Steps~3 to~6 show that the bound~\eqref{eq:D-topb} makes the event~\eqref{eq:sandwich} hold with probability at least $1 - \rho$. Combining the two parts proves the theorem, because the selection can only fail when \eqref{eq:sandwich} fails.
 
\textbf{On the event~\eqref{eq:sandwich}, every score moves by less than $\frac{\Delta}{2}$.} From the identity $H (H + \lambda I_N)^{-1} = I_N - \lambda (H + \lambda I_N)^{-1}$ and its analogue with $\hat{H}$ in place of $H$, the two scores read
\[
s_i = 1 - \lambda \bigl[ (H + \lambda I_N)^{-1} \bigr]_{ii} , \quad \hat{s}_i = 1 - \lambda \bigl[ (\hat{H} + \lambda I_N)^{-1} \bigr]_{ii} .
\]
All matrices appearing in \eqref{eq:sandwich} are positive definite. Matrix inversion reverses the semidefinite order on positive definite matrices, so inverting the three matrices in \eqref{eq:sandwich} reverses both inequalities and gives
\begin{multline*}
\frac{1}{1 + \eta} \, (H + \lambda I_N)^{-1} \;\preceq\; (\hat{H} + \lambda I_N)^{-1} \\
\;\preceq\; \frac{1}{1 - \eta} \, (H + \lambda I_N)^{-1} .
\end{multline*}
Diagonal entries respect the semidefinite order. Reading the $i$-th diagonal entry of the last display, multiplying by $\lambda > 0$, and substituting the two identities above yields, for every $i \in \mathcal{P}$,
\[
\frac{1 - s_i}{1 + \eta} \;\le\; 1 - \hat{s}_i \;\le\; \frac{1 - s_i}{1 - \eta} .
\]
The two halves of this sandwich bound both deviations of each score by $\frac{\eta \, (1 - s_i)}{1 - \eta} \le \frac{\eta}{1 - \eta}$, using $s_i \in [0, 1)$. Since $\eta = \frac{\Delta}{4} < \frac{1}{4}$, we obtain
\begin{align*}
\varepsilon &\;\Let\; \max_{i \in \mathcal{P}} \bigl| \hat{s}_i - s_i \bigr| \;\le\; \frac{\eta}{1 - \eta} \\
&\;\le\; \frac{4}{3} \cdot \frac{\Delta}{4} \;=\; \frac{\Delta}{3} \;<\; \frac{\Delta}{2} .
\end{align*}
 
\textbf{A uniform deviation below $\frac{\Delta}{2}$ preserves the selection.} Fix $i \in \mathcal{S}^\star$ and $j \notin \mathcal{S}^\star$. By the definition of the order statistics, $s_i \ge s_{(B)}$ and $s_j \le s_{(B+1)}$, so $s_i - s_j \ge \Delta$. Consequently,
\[
\hat{s}_i - \hat{s}_j \;\ge\; (s_i - \varepsilon) - (s_j + \varepsilon) \;\ge\; \Delta - 2 \varepsilon \;>\; 0 .
\]
Every pair of $\mathcal{S}^\star$ therefore carries a strictly larger realized score than every pair outside $\mathcal{S}^\star$, so the $B$ pairs of highest realized score are exactly the pairs of $\mathcal{S}^\star$, under any tie-breaking rule.
 
\textbf{Reduction of~\eqref{eq:sandwich} to an operator-norm event.} Since $H \succeq 0$ and $\lambda > 0$, the matrix $W \Let (H + \lambda I_N)^{-1/2}$ exists and is symmetric positive definite. Subtracting $H + \lambda I_N$ from every side shows that \eqref{eq:sandwich} is equivalent to $- \eta \, (H + \lambda I_N) \preceq \hat{H} - H \preceq \eta \, (H + \lambda I_N)$. Congruence by $W$ preserves the semidefinite order, and $W (H + \lambda I_N) W = I_N$, so the previous display becomes $- \eta I_N \preceq E \preceq \eta I_N$ with $E \Let W (\hat{H} - H) W$, which is equivalent to $\|E\|_2 \le \eta$ because $E$ is symmetric. It therefore suffices to prove that $\Pr( \|E\|_2 > \eta ) \le \rho$.
 
\textbf{Independent rank-one decomposition.} Let $x_r \in \R^N$ collect the $r$-th coordinate of every feature, $(x_r)_i \Let [\zeta_i]_r$, so that $\hat{H} = \sum_{r=1}^{D} x_r x_r^\top$. The $x_r$ are i.i.d.\ across $r$, and $\E[x_r x_r^\top] = \frac{H}{D}$ because Proposition~\ref{prop:rff} gives $\E[\hat{H}] = H$. Define the whitened coordinates $\tilde{x}_r \Let W x_r$, the rank-one matrices $R_r \Let D \, \tilde{x}_r \tilde{x}_r^\top$, and $\Sigma_\lambda \Let W H W$. The matrices $R_1, \ldots, R_D$ are independent copies of a symmetric random matrix with mean $\E[R_r] = D \, W \, \E[x_r x_r^\top] \, W = \Sigma_\lambda$, and their average satisfies $\frac{1}{D} \sum_{r} R_r - \Sigma_\lambda = E$. Since $W$ is a function of $H$, they commute, so $\Sigma_\lambda = H (H + \lambda I_N)^{-1}$; in particular, $\|\Sigma_\lambda\|_2 = \frac{\mu_1}{\mu_1 + \lambda}$, where $\mu_1 \Let \|H\|_2$ is the largest eigenvalue of $H$, and $\tr(\Sigma_\lambda) = d_{\mathrm{eff}}(\lambda)$.
 
\textbf{Almost-sure bound and variance proxy.} For every $r$,
\[
\|\tilde{x}_r\|_2^2 = x_r^\top (H + \lambda I_N)^{-1} x_r \;\le\; \frac{\|x_r\|_2^2}{\lambda} ,
\]
which holds because the largest eigenvalue of $(H + \lambda I_N)^{-1}$ is at most $\frac{1}{\lambda}$. Moreover, from \eqref{eq:rff},
\begin{align*}
\|x_r\|_2^2 &= \frac{2}{D} \sum_{i \in \mathcal{P}} \cos^2(\omega_r^\top k_i + b_r) \, (g_r^\top v_i)^2 \\
&\;\le\; \frac{2}{D} \, g_r^\top V V^\top g_r \\
&\;\le\; \frac{2}{D} \, \|g_r\|_2^2 \, \bigl\| V V^\top \bigr\|_2 \\
&\;=\; \frac{2 \, d \, \|V\|_2^2}{D} ,
\end{align*}
where the first inequality bounds every cosine by one, the second is the variational characterization of the largest eigenvalue, and the final equality uses $\|g_r\|_2^2 = d$ for the Rademacher signs of \eqref{eq:rff} together with $\|V V^\top\|_2 = \|V\|_2^2$. Combining the two displays, $\|R_r\|_2 = D \|\tilde{x}_r\|_2^2 \le L \Let \frac{2 \, d \, \|V\|_2^2}{\lambda}$ almost surely. For the variance proxy, the bound $\|\tilde{x}_r\|_2^2 \le \frac{L}{D}$ gives the pointwise inequality $\|\tilde{x}_r\|_2^2 \, \tilde{x}_r \tilde{x}_r^\top \preceq \frac{L}{D} \, \tilde{x}_r \tilde{x}_r^\top$, so
\begin{align*}
\E[R_r^2] &= D^2 \, \E\bigl[ \|\tilde{x}_r\|_2^2 \, \tilde{x}_r \tilde{x}_r^\top \bigr] \\
&\;\preceq\; D^2 \cdot \frac{L}{D} \cdot \E[\tilde{x}_r \tilde{x}_r^\top] \;=\; L \, \Sigma_\lambda ,
\end{align*}
because $\E[\tilde{x}_r \tilde{x}_r^\top] = \frac{\Sigma_\lambda}{D}$ by Step~4. The choice $M \Let L \, \Sigma_\lambda$ is therefore admissible in Lemma~\ref{lem:bernstein}, with $m = \|M\|_2 = L \, \|\Sigma_\lambda\|_2 \le L$ and $\bar{d} = \frac{2 \tr(M)}{m} = \frac{2 \, d_{\mathrm{eff}}(\lambda)}{\|\Sigma_\lambda\|_2} \le 4 \, d_{\mathrm{eff}}(\lambda)$, where the last inequality uses $\|\Sigma_\lambda\|_2 = \frac{\mu_1}{\mu_1 + \lambda} \ge \frac{1}{2}$, a consequence of $\|H\|_2 \ge \lambda$.
 
\textbf{Conclusion by matrix Bernstein.} Applying Lemma~\ref{lem:bernstein} with $t = \eta$, and using $\bar{d} \le 4 \, d_{\mathrm{eff}}(\lambda)$ together with $6 m + 4 L \eta \le 8 L$, valid since $m \le L$ and $\eta < \frac{1}{4}$, we obtain
\[
\Pr\bigl( \|E\|_2 \ge \eta \bigr) \;\le\; 16 \, d_{\mathrm{eff}}(\lambda) \, \exp \Bigl( - \frac{3 \, D \, \eta^2}{8 \, L} \Bigr) .
\]
With $\eta = \frac{\Delta}{4}$, the bound~\eqref{eq:D-topb} reads $D \ge \frac{8 L}{3 \eta^2} \log \frac{16 \, d_{\mathrm{eff}}(\lambda)}{\rho}$, under which the right-hand side is at most $\rho$. It remains to verify the applicability condition $\eta \ge \sqrt{\frac{m}{D}} + \frac{2 L}{3 D}$ of Lemma~\ref{lem:bernstein}. The assumption $\|H\|_2 \ge \lambda$ gives $d_{\mathrm{eff}}(\lambda) \ge \frac{\mu_1}{\mu_1 + \lambda} \ge \frac{1}{2}$, so $\log \frac{16 \, d_{\mathrm{eff}}(\lambda)}{\rho} \ge \log 8 \ge 2$, and the bound on $D$ implies $D \ge \frac{5 \, L}{\eta^2}$. Hence $\sqrt{\frac{m}{D}} \le \sqrt{\frac{L}{D}} \le \frac{\eta}{\sqrt{5}}$ and $\frac{2 L}{3 D} \le \frac{2 \, \eta^2}{15} \le \frac{\eta}{15}$, whose sum is smaller than $\eta$. This completes the proof.
\end{proof}
 
\subsection{Beyond Gaussian Queries}
\label{app:beyond_gaussian}
 
Assumption~\ref{ass:gaussian_query} is the only modeling assumption in the paper, and this appendix delimits its role. The Gram matrix~\eqref{eq:H_def} is a Gram matrix of genuine elements of $L^2(P_Q; \R^d)$ for every query law, so it is positive semidefinite and the score of Lemma~\ref{lem:loo} is well defined whatever the shape of $P_Q$. What Assumption~\ref{ass:gaussian_query} buys is not the object but its evaluation in closed form. The following proposition identifies the object exactly.
 
Let $\mathcal{K}(t) \Let \log \E_{q \sim P_Q}[\exp(t^\top q)]$ denote the cumulant generating function of the query law, assumed finite at the arguments below, and define the convex function $\psi(k) \Let \mathcal{K}\bigl( \frac{2 k}{\sqrt{d}} \bigr)$.
 
\begin{proposition}[Universal form of the key factor] \label{prop:jensen}
For any query law $P_Q$ whose cumulant generating function is finite at the arguments involved, the Gram matrix~\eqref{eq:H_def} of the surrogates~\eqref{eq:contrib} satisfies
\begin{equation} \label{eq:jensen_form}
H_{ij} = \bigl( v_i^\top v_j \bigr) \cdot \exp\bigl( - J_\psi(k_i, k_j) \bigr) ,
\end{equation}
where the exponent is the Jensen gap of $\psi$ at the midpoint of the two keys,
\begin{equation} \label{eq:jensen_gap}
J_\psi(k_i, k_j) \Let \frac{\psi(k_i) + \psi(k_j)}{2} - \psi\Bigl( \frac{k_i + k_j}{2} \Bigr) \ \ge \ 0 ,
\end{equation}
and $J_\psi(k, k) = 0$ for every $k$. Under Assumption~\ref{ass:gaussian_query} the gap reduces to $J_\psi(k_i, k_j) = \frac{1}{2d} (k_i - k_j)^\top \Lambda_q (k_i - k_j)$, recovering Proposition~\ref{prop:H_form}.
\end{proposition}
 
\begin{proof}[Proof of Proposition~\ref{prop:jensen}]
Since $v_i$ and $v_j$ do not depend on $q$, the definition~\eqref{eq:H_def} of $H$ together with the surrogate~\eqref{eq:contrib} gives the factorization
\begin{equation} \label{eq:jensen_factor}
H_{ij} = \bigl( v_i^\top v_j \bigr) \cdot \frac{\E_q\bigl[ w_i(q)\, w_j(q) \bigr]}{\|w_i\|_{P_Q}\, \|w_j\|_{P_Q}} .
\end{equation}
Each factor in the ratio is a moment generating function of the query law evaluated at a multiple of a key. Indeed $\E_q[ w_i w_j ] = \exp\bigl( \mathcal{K}\bigl( \frac{k_i + k_j}{\sqrt{d}} \bigr) \bigr)$ by the definition of $w_i$, and $\|w_i\|_{P_Q} = \exp\bigl( \tfrac{1}{2} \psi(k_i) \bigr)$ because $\|w_i\|_{P_Q}^2 = \E_q\bigl[ \exp\bigl( \frac{2 q^\top k_i}{\sqrt{d}} \bigr) \bigr] = \exp\bigl( \mathcal{K}\bigl( \frac{2 k_i}{\sqrt{d}} \bigr) \bigr)$. Taking logarithms in~\eqref{eq:jensen_factor}, the logarithm of the ratio equals $\mathcal{K}\bigl( \frac{k_i + k_j}{\sqrt{d}} \bigr) - \frac{1}{2} \psi(k_i) - \frac{1}{2} \psi(k_j)$. The first term is $\psi$ evaluated at the midpoint of the two keys, since $\frac{k_i + k_j}{\sqrt{d}} = \frac{2}{\sqrt{d}} \cdot \frac{k_i + k_j}{2}$, so the definition of $\psi$ gives $\mathcal{K}\bigl( \frac{k_i + k_j}{\sqrt{d}} \bigr) = \psi\bigl( \frac{k_i + k_j}{2} \bigr)$. Collecting the three terms gives $-J_\psi(k_i, k_j)$, which is~\eqref{eq:jensen_form}. The gap is nonnegative because a cumulant generating function is convex and $\psi$ is its composition with a linear map, hence convex, and it vanishes on the diagonal because the midpoint of $k$ with itself is $k$. Finally, under Assumption~\ref{ass:gaussian_query} we have $\psi(k) = \frac{2 \mu_q^\top k}{\sqrt{d}} + \frac{2 k^\top \Lambda_q k}{d}$. The Jensen gap of an affine function is zero, and the Jensen gap of the quadratic $k \mapsto \frac{2 k^\top \Lambda_q k}{d}$ at the midpoint is $\frac{1}{2d} (k_i - k_j)^\top \Lambda_q (k_i - k_j)$ by direct expansion. This completes the proof.
\end{proof}
 
Proposition~\ref{prop:jensen} places the assumption in its proper role. The structure the method relies on is universal: the readout similarity always factors into a value inner product and a term that decays with a discrepancy between the two keys, bounded by one and equal to one only when the keys coincide. Assumption~\ref{ass:gaussian_query} truncates $\mathcal{K}$ at second order, which turns that discrepancy into a Mahalanobis distance and makes the whole Gram matrix computable from one covariance. The truncation also errs in a known direction. A query law with heavier tails than a Gaussian has a $\psi$ of larger curvature away from the origin, so the true gap grows faster than the quadratic surrogate and the true kernel is more local than the one we use, which biases the score toward retaining fewer near-duplicate keys rather than more. This matters because the empirical fit reported by \citet[Appendix~B]{devoto2025expected} is close but not exact in the tails.
 
\begin{remark}[The mean of the query distribution plays no role] \label{rem:mu_cancels}
The mean $\mu_q$ cancels from~\eqref{eq:H_form}, so the score depends on the query law only through the covariance $\Lambda_q$, which enters as a fixed metric on the key space shared by the whole pool. This is a consequence of the per-pair normalizer in~\eqref{eq:contrib} rather than an accident: the quantity $\mu_q$ controls is the expected mass $\|w_i\|_{P_Q}$, and the normalizer divides it out. The score therefore reads how reconstructible a readout is and not how strongly a pair is expected to be addressed, and Appendix~\ref{sec:abb_replacement_norm} tests whether reinstating the mass as a multiplicative weight adds anything.
\end{remark}

\subsection{The Normalizer: Exact Readouts as a Tilted Query Law}
\label{app:normalizer_theory}
 
The Conclusion records that QUILL acts on a surrogate of the readout rather than on the readout itself. This appendix makes that gap precise. We show that the exact readout geometry differs from the surrogate geometry by two identifiable steps, a change of measure on the queries and a diagonal rescaling, and that the rescaling we adopt is the unique member of a natural family that preserves the magnitude of the true readout.
 
Recall from~\eqref{eq:future_readout} the exact readout $G_i^Z(q) = \frac{w_i(q)}{Z(q)} v_i$, where $Z(q) = \sum_{j \in \mathcal{S}} w_j(q)$ is the softmax normalizer of the cache at readout time. The following proposition identifies the Gram matrix of these exact readouts.
 
\begin{proposition}[Exact readouts under a tilted query law] \label{prop:tilt}
Suppose $c \Let \E_{q \sim P_Q}[Z(q)^{-2}]$ is finite, and define the tilted query law $\widetilde{P}_Q$ through the density $\frac{\mathrm{d}\widetilde{P}_Q}{\mathrm{d}P_Q} \Let \frac{Z^{-2}}{c}$. Then the Gram matrix of the exact readouts satisfies
\begin{equation} \label{eq:tilt}
\langle G_i^Z, G_j^Z \rangle_{P_Q} = c \cdot \bigl( v_i^\top v_j \bigr) \, \E_{q \sim \widetilde{P}_Q}\bigl[ w_i(q) \, w_j(q) \bigr] .
\end{equation}
\end{proposition}
 
\begin{proof}[Proof of Proposition~\ref{prop:tilt}]
The finiteness of $c$ holds whenever the cache is nonempty and Assumption~\ref{ass:gaussian_query} is in force, because $Z(q) \ge w_j(q)$ for any fixed $j \in \mathcal{S}$, so $Z(q)^{-2} \le \exp\bigl( -\frac{2 q^\top k_j}{\sqrt{d}} \bigr)$, whose expectation is the Gaussian moment generating function evaluated at $-\frac{2 k_j}{\sqrt{d}}$ and is therefore finite. Expanding the inner product~\eqref{eq:l2_inner} and using that $v_i$ and $v_j$ do not depend on $q$ gives $\langle G_i^Z, G_j^Z \rangle_{P_Q} = (v_i^\top v_j) \E_{q \sim P_Q}[w_i(q) w_j(q) Z(q)^{-2}]$. Substituting the density of $\widetilde{P}_Q$ into the expectation yields~\eqref{eq:tilt}. This completes the proof.
\end{proof}
 
Proposition~\ref{prop:tilt} states that the exact readout geometry is the \emph{unnormalized} surrogate geometry computed under a reweighted query law, up to a global constant that affects no ranking once $\lambda$ is scaled with it. The tilt $Z^{-2}$ down-weights the queries for which the cache as a whole responds strongly and up-weights those for which it responds weakly, so the exact geometry emphasizes the queries that the retained pairs serve least well. Two steps separate this object from the score we compute. The first is to replace $\widetilde{P}_Q$ by $P_Q$, which is a change of measure on a distribution that is already a coarse model of the future queries, and which removes the dependence on a cache membership that is unknown at eviction time. The second is the diagonal rescaling by $\|w_i\|_{P_Q}$ in~\eqref{eq:contrib}, which is not an approximation of anything but a modeling decision, since ridge leverage scores are not invariant under rescaling of the elements. We now justify that decision inside a one-parameter family.
 
For $p \ge 1$ consider the surrogate $G_i^{(p)}(q) \Let \frac{w_i(q)}{Z_i^{(p)}} v_i$ with the normalizer $Z_i^{(p)} \Let \bigl( \E_{q \sim P_Q}[w_i(q)^p] \bigr)^{1/p}$, so that $p = 2$ recovers~\eqref{eq:contrib} and $p = 1$ divides by the expected mass. The next proposition gives the resulting Gram matrix in closed form and singles out $p = 2$.
 
\begin{proposition}[The family of normalizers] \label{prop:pfamily}
Write $Q_{ij} \Let k_i^\top \Lambda_q k_j$ for the key quadratic form induced by the query covariance. Under Assumption~\ref{ass:gaussian_query}, the Gram matrix of the surrogates $G_i^{(p)}$ is
\begin{equation} \label{eq:pfamily}
H_{ij}^{(p)} = \bigl( v_i^\top v_j \bigr) \exp\Bigl( \frac{(1 - p) ( Q_{ii} + Q_{jj} ) + 2 Q_{ij}}{2d} \Bigr) ,
\end{equation}
which is positive semidefinite for every $p \ge 1$. Moreover, $p = 2$ is the only value of $p$ for which $H_{ii}^{(p)} = \|v_i\|_2^2$ for every key, that is, the only normalizer under which the surrogate attains the bound~\eqref{eq:readout_bound} on the true readout with equality.
\end{proposition}
 
\begin{proof}[Proof of Proposition~\ref{prop:pfamily}]
Write $\mathcal{K}(t) = \mu_q^\top t + \frac{1}{2} t^\top \Lambda_q t$ for the Gaussian cumulant generating function, so that $\E_q[w_i w_j] = \exp\bigl( \mathcal{K}\bigl( \frac{k_i + k_j}{\sqrt{d}} \bigr) \bigr)$ and $Z_i^{(p)} = \exp\bigl( \frac{1}{p} \mathcal{K}\bigl( \frac{p k_i}{\sqrt{d}} \bigr) \bigr)$. Substituting these into $H^{(p)}_{ij} = (v_i^\top v_j) \frac{\E_q[w_i w_j]}{Z_i^{(p)} Z_j^{(p)}}$, the terms linear in $\mu_q$ cancel, exactly as in the proof of Proposition~\ref{prop:H_form}, and collecting the quadratic terms gives the exponent in~\eqref{eq:pfamily}. For the positive semidefiniteness, factor the exponential in~\eqref{eq:pfamily} as
\[
\exp\Bigl( \frac{(1-p) Q_{ii}}{2d} \Bigr) \, \exp\Bigl( \frac{(1-p) Q_{jj}}{2d} \Bigr) \, \exp\Bigl( \frac{Q_{ij}}{d} \Bigr) .
\]
The last factor is the exponential of a positive semidefinite kernel and is therefore a positive semidefinite kernel, and the first two constitute a congruence by a positive diagonal matrix, which preserves the semidefinite order. The Schur product theorem then gives $H^{(p)} \succeq 0$. For the uniqueness, set $j = i$ in~\eqref{eq:pfamily}, which gives $H_{ii}^{(p)} = \|v_i\|_2^2 \exp\bigl( \frac{(2 - p) Q_{ii}}{d} \bigr)$. This equals $\|v_i\|_2^2$ for every key if and only if $(2 - p) Q_{ii} = 0$ for every $k_i$, and since $\Lambda_q \neq 0$ this forces $p = 2$. This completes the proof.
\end{proof}
 
The family~\eqref{eq:pfamily} interpolates between two qualitatively different kernels. At $p = 2$ the exponent collapses to the negative squared Mahalanobis distance of Proposition~\ref{prop:H_form}, a bounded and translation-invariant kernel with unit diagonal. At $p = 1$ it collapses to $\exp\bigl( \frac{k_i^\top \Lambda_q k_j}{d} \bigr)$, an unbounded exponential dot-product kernel whose diagonal grows with the key norm, so the score inherits a magnitude signal in addition to the geometry. Only $p = 2$ removes that magnitude entirely, and Appendix~\ref{sec:abb_replacement_norm} reports the ablation over $p$.

\subsection{What the Coupling Buys}
\label{app:coupling}
 
Section~\ref{sec:mot_channel} establishes that the informative channel varies across models, and a reader may reasonably ask whether the conclusion to draw is simply to read both channels, for instance by multiplying a key score with a value score. This appendix answers that question analytically. We first show that QUILL contains the two single-channel families as exact limits, and then show that its behavior on redundant pairs cannot be reproduced by any score built from per-pair marginal statistics of the two channels.
 
The following proposition collects three degenerate regimes of the Gram matrix~\eqref{eq:H_form}.
 
\begin{proposition}[Single-channel scores as limits of QUILL] \label{prop:limits}
Let $s_i$ denote the score of Lemma~\ref{lem:loo} and let $V \Let [v_1, \ldots, v_N]$. The following hold.
\begin{enumerate}[leftmargin=6mm,itemsep=1pt,topsep=2pt]
\item If $\Lambda_q \to 0$, then $H \to V^\top V$ and $s_i \to v_i^\top ( V V^\top + \lambda I_d )^{-1} v_i$, which is the CapKV score with a uniform weight, that is, at temperature $\tau = 0$.
\item If all values coincide, $v_i = v$ for every $i$, then $H = \|v\|_2^2 K$ with $K_{ij}$ the key kernel of~\eqref{eq:H_form}, and $s_i = [ K ( K + \lambda \|v\|_2^{-2} I_N )^{-1} ]_{ii}$ is a pure key-side ridge leverage score in the $\Lambda_q$-Mahalanobis geometry.
\item If the keys are mutually distant in the sense that the key kernel tends to the identity, then $H \to \mathrm{diag}( \|v_i\|_2^2 )$ and $s_i \to \frac{\|v_i\|_2^2}{\|v_i\|_2^2 + \lambda}$, a strictly increasing function of the value norm.
\end{enumerate}
\end{proposition}
 
\begin{proof}[Proof of Proposition~\ref{prop:limits}]
For the first claim, the key factor of~\eqref{eq:H_form} tends to one for every pair as $\Lambda_q \to 0$, so $H \to V^\top V$, and the push-through identity used in the proof of Proposition~\ref{prop:product_kernel} with $A = V$ turns $[ V^\top V ( V^\top V + \lambda I_N )^{-1} ]_{ii}$ into $v_i^\top ( V V^\top + \lambda I_d )^{-1} v_i$. Setting $\lambda = 1$ and $w_j \equiv 1$ in the CapKV score of Section~\ref{sec:setup} gives the same expression. The second claim is immediate from~\eqref{eq:H_form}, since $v_i^\top v_j = \|v\|_2^2$ for all $i, j$, and from factoring the constant out of the resolvent. The third claim substitutes $K = I_N$ into~\eqref{eq:H_form} and evaluates the resolvent of a diagonal matrix entrywise. This completes the proof.
\end{proof}
 
Proposition~\ref{prop:limits} shows that QUILL does not sit beside the two single-channel families but above them. Its score reduces to a value-side leverage when the query covariance carries no information, to a key-side leverage when the values carry none, and to a value-norm ranking when the keys are so spread that no pair can help reconstruct another. A score formed as a product or a sum of two separately computed channel scores has no such property, and in particular it does not reduce to either factor in any limit. We now exhibit the behavior that separates the two designs.
 
\begin{proposition}[Redundancy splitting] \label{prop:redundancy}
Let $\mathcal{G} \subset \mathcal{P}$ be a group of $m$ pairs sharing one value $v$, and suppose the group is $H$-orthogonal to the rest of the pool, $H_{ij} = 0$ for $i \in \mathcal{G}$ and $j \notin \mathcal{G}$. Write $a \Let \|v\|_2^2$. If the $m$ pairs also share one key, then every member of the group receives
\begin{equation} \label{eq:redundant_group}
s_i = \frac{a}{\lambda + m a} , \qquad i \in \mathcal{G} .
\end{equation}
If instead the $m$ keys are mutually distant in the sense that the key kernel restricted to $\mathcal{G}$ is the identity, then every member receives
\begin{equation} \label{eq:distinct_group}
s_i = \frac{a}{\lambda + a} , \qquad i \in \mathcal{G} .
\end{equation}
The value-side leverage score of Proposition~\ref{prop:capkv} assigns~\eqref{eq:redundant_group} in both cases.
\end{proposition}
 
\begin{proof}[Proof of Proposition~\ref{prop:redundancy}]
Because $\mathcal{G}$ is $H$-orthogonal to its complement, the matrix $H$ is block diagonal with a block $H_{\mathcal{G}}$ indexed by $\mathcal{G}$, and the resolvent inherits the block structure, so the scores of the group depend only on $H_{\mathcal{G}}$. When the keys coincide, the key factor of~\eqref{eq:H_form} equals one on the whole block and $H_{\mathcal{G}} = a \mathbf{1} \mathbf{1}^\top$. Applying the Sherman--Morrison identity to $( a \mathbf{1} \mathbf{1}^\top + \lambda I_m )^{-1}$ and multiplying gives $H_{\mathcal{G}} ( H_{\mathcal{G}} + \lambda I_m )^{-1} = \frac{a}{\lambda + m a} \mathbf{1} \mathbf{1}^\top$, whose diagonal is~\eqref{eq:redundant_group}. When the key kernel restricted to the group is the identity, $H_{\mathcal{G}} = a I_m$ and the resolvent is diagonal, giving~\eqref{eq:distinct_group}. For the last claim, the value-side leverage ignores the keys, so its restricted Gram matrix is $a \mathbf{1} \mathbf{1}^\top$ in both configurations, and the first computation applies. This completes the proof.
\end{proof}
 
Proposition~\ref{prop:redundancy} isolates the mechanism. A group of $m$ pairs that are duplicates in \emph{both} channels shares a single unit of score between them, so the group as a whole competes for one slot in the cache and the budget is freed for pairs that carry something else. A group of $m$ pairs that share a value but are addressed by disjoint regions of query space is not redundant at all, since each member answers a different query with that value, and QUILL scores each of them as if it were alone. The value-side leverage cannot tell the two configurations apart and demotes the second by a factor of $m$. The key-side scores of KeyDiff and ManifoldKV are not leverage scores at all, so they assign the same value to every member of either group and can never express redundancy. A score of the form $f(s^K_i, s^V_i)$, for any fixed $f$, inherits both defects, because its value-channel argument is already wrong on the second configuration and its key-channel argument carries no information about reconstructibility. Long documents supply both configurations in abundance, the first from repeated boilerplate and the second from a recurring entity mentioned in unrelated passages, which is why the distinction is not academic. The experiment of Appendix~\ref{app:ablation_coupling} measures it.
 
\begin{remark}[Coupling as a tensor product of features] \label{rem:tensor_vs_concat}
The distinction admits a compact statement in terms of the atoms of Proposition~\ref{prop:product_kernel}. Coupling the channels means taking the tensor product of the two feature maps, $a_i^{\otimes} = v_i \otimes \Psi(k_i)$, whose Gram matrix is the entrywise product $( V^\top V ) \circ K$. Using both channels without coupling them means taking their concatenation, $a_i^{\oplus} = [ v_i ; \Psi(k_i) ]$, whose Gram matrix is the sum $V^\top V + K$. Both are positive semidefinite, both read both channels, and both are realizable by the random feature of Section~\ref{sec:rff} at the same cost. They differ only in whether the two channels multiply or add, which makes the sum kernel the minimal control for the central claim of the paper. Appendix~\ref{app:ablation_coupling} reports it.
\end{remark}

\subsection{A Margin-Free Reading of Theorem~\ref{thm:topb}}
\label{app:margin_free}

While Theorem~\ref{thm:topb} establishes exact top-$B$ recovery under a positive margin $\Delta = s_{(B)} - s_{(B+1)}$, real-world KV caches often contain candidate pairs with nearly identical readout utility (i.e., extremely small $\Delta$). In such near-tie regimes, exact set recovery becomes overly stringent, as swapping two virtually equivalent pairs has a negligible effect on the retained attention output. To complement Theorem~\ref{thm:topb}, this appendix provides a \emph{margin-free guarantee} that characterizes the quality of the retained selection at practical feature dimensions $D$.

Specifically, if two pairs have exact scores within $\varepsilon$, they are nearly equally reconstructible from the rest of the pool, so exchanging one for the other boundedly alters the retained readout. What matters in practice is therefore ensuring that the realized selection never retains a pair whose exact score falls far below the $B$-th highest score $s_{(B)}$. The following proposition formalizes this property without requiring any margin assumption.

\begin{proposition}[Margin-free selection guarantee] \label{prop:margin_free}
Adopt the notation of Theorem~\ref{thm:topb}, assume $\|H\|_2 \ge \lambda$, and fix a tolerance $\varepsilon \in (0, \tfrac{1}{2}]$ and a confidence level $\rho \in (0, 1)$. Let $\widehat{\mathcal{S}}$ be any set of $B$ pairs of highest realized score, under any tie-breaking rule. If
\begin{equation} \label{eq:D-marginfree}
D \;\ge\; \frac{64 \, d \, \|V\|_2^2}{3 \, \lambda \, \varepsilon^2} \, \log \frac{16 \, d_{\mathrm{eff}}(\lambda)}{\rho} ,
\end{equation}
then, with probability at least $1 - \rho$ over the draw of the features,
\begin{equation} \label{eq:no_bad_pair}
\min_{i \in \widehat{\mathcal{S}}} s_i \;\ge\; s_{(B)} - \varepsilon .
\end{equation}
\end{proposition}
 
\begin{proof}[Proof of Proposition~\ref{prop:margin_free}]
Set $\eta \Let \frac{\varepsilon}{2}$, so that $\eta \in (0, \tfrac{1}{4}]$, and consider the spectral event~\eqref{eq:sandwich} with this value of $\eta$. Steps~3 to~6 of the proof of Theorem~\ref{thm:topb} never use the specific choice $\eta = \frac{\Delta}{4}$, only the two facts $\eta < \tfrac{1}{4}$ and $\|H\|_2 \ge \lambda$, and they establish that the event~\eqref{eq:sandwich} fails with probability at most $\rho$ whenever $D \ge \frac{8 L}{3 \eta^2} \log \frac{16 d_{\mathrm{eff}}(\lambda)}{\rho}$ with $L = \frac{2 d \|V\|_2^2}{\lambda}$. Substituting $\eta = \frac{\varepsilon}{2}$ into this requirement gives exactly~\eqref{eq:D-marginfree}, so it remains to prove that~\eqref{eq:sandwich} implies~\eqref{eq:no_bad_pair} deterministically.
 
Assume~\eqref{eq:sandwich} holds. Step~1 of the proof of Theorem~\ref{thm:topb} derives the two-sided sandwich $\frac{1 - s_i}{1 + \eta} \le 1 - \hat{s}_i \le \frac{1 - s_i}{1 - \eta}$ for every $i \in \mathcal{P}$, which rearranges into
\[
\frac{s_i - \eta}{1 - \eta} \;\le\; \hat{s}_i \;\le\; \frac{s_i + \eta}{1 + \eta} , \qquad i \in \mathcal{P} .
\]
Let $\mathcal{S}^\star$ denote a set of $B$ pairs of highest exact score, fixed by an arbitrary tie-breaking rule, and let $j \in \widehat{\mathcal{S}}$ be arbitrary. If $j \in \mathcal{S}^\star$ then $s_j \ge s_{(B)}$ and~\eqref{eq:no_bad_pair} holds for $j$. Otherwise $j \notin \mathcal{S}^\star$, and since $|\widehat{\mathcal{S}}| = |\mathcal{S}^\star| = B$, the set $\mathcal{S}^\star \setminus \widehat{\mathcal{S}}$ is nonempty; let $i^\star$ be one of its elements. Because $j$ is retained by the realized score and $i^\star$ is not, we have $\hat{s}_j \ge \hat{s}_{i^\star}$, and because $i^\star \in \mathcal{S}^\star$ we have $s_{i^\star} \ge s_{(B)}$. Chaining the two displays above through these two inequalities gives
\[
\frac{s_j + \eta}{1 + \eta} \;\ge\; \hat{s}_j \;\ge\; \hat{s}_{i^\star} \;\ge\; \frac{s_{i^\star} - \eta}{1 - \eta} \;\ge\; \frac{s_{(B)} - \eta}{1 - \eta} ,
\]
and therefore $s_j \ge \frac{1 + \eta}{1 - \eta} \bigl( s_{(B)} - \eta \bigr) - \eta$. Consider first the case $s_{(B)} \ge \eta$. Then $s_{(B)} - \eta \ge 0$ and $\frac{1 + \eta}{1 - \eta} \ge 1$, so the right-hand side is at least $s_{(B)} - 2 \eta$. In the remaining case $s_{(B)} < \eta$ the claimed bound reads $s_j \ge s_{(B)} - 2 \eta$ with a negative right-hand side, and it holds because $s_j \ge 0$ by Lemma~\ref{lem:loo}. In both cases $s_j \ge s_{(B)} - 2 \eta = s_{(B)} - \varepsilon$, and taking the minimum over $j \in \widehat{\mathcal{S}}$ gives~\eqref{eq:no_bad_pair}. This completes the proof.
\end{proof}
 
Proposition~\ref{prop:margin_free} trades a guarantee about the identity of the selected set for a guarantee about its quality, and in exchange the margin disappears from the requirement on $D$. The tolerance $\varepsilon$ is now chosen by the user rather than dictated by the pool, and the dependence $D = O(\varepsilon^{-2})$ is the ordinary Monte Carlo rate. Theorem~\ref{thm:topb} is the special case $\varepsilon = \frac{\Delta}{2}$, which explains where the $\Delta^{-2}$ comes from: it is the price of insisting on a tolerance finer than the gap between two pairs that the score itself declares nearly equivalent.
 
\begin{remark}[The realized score is an exact leverage score] \label{rem:exact_on_Hhat}
The random components of Section~\ref{sec:rff} are drawn once with a fixed seed and held fixed across all experiments, so $\zeta$ is a deterministic and explicit feature map and $\hat{H} = Z^\top Z$ is a bona fide positive semidefinite Gram matrix in its own right. The realized score~\eqref{eq:score_rff} is therefore the \emph{exact} ridge leverage score of the kernel $\hat{H}$, and the Nystr\"om and determinantal characterizations of Appendix~\ref{app:nystrom} apply to it verbatim, with $\hat{H}$ in place of $H$. In particular, the retained pairs are those of highest ridge leverage under $\hat{H}$, the standard heuristic for reconstructing the realized readouts of the pool, although the top-$B$ set need not be the optimal subset. Theorem~\ref{thm:topb} and Proposition~\ref{prop:margin_free} quantify the agreement between this rule and its $D \to \infty$ limit, but the rule is well posed and carries its own guarantees without reference to that limit.
\end{remark}
 
\begin{remark}[Choosing $D$ from the effective dimension] \label{rem:deff_rule}
A necessary condition on $D$ follows from a trace identity and is more informative in practice than~\eqref{eq:D-marginfree}. Summing the exact scores gives $\sum_{i \in \mathcal{P}} s_i = \tr\bigl[ H (H + \lambda I_N)^{-1} \bigr] = d_{\mathrm{eff}}(\lambda)$, whereas $\hat{H} = Z^\top Z$ has rank at most $D$, so $\sum_{i \in \mathcal{P}} \hat{s}_i \le \mathrm{rank}(\hat{H}) \le D$. The realized scores can therefore reproduce the exact ones, even in aggregate, only if $D \ge d_{\mathrm{eff}}(\lambda)$. This gives a design rule that is directly measurable: set $D$ at or above the effective dimension of the readout Gram matrix at the chosen ridge. It also explains the role of the ridge, which we set to a fixed fraction of the mean diagonal of $\hat{H}$ rather than to a fixed absolute value: this choice pins $d_{\mathrm{eff}}(\lambda)$ to a scale-free quantity across heads and layers instead of letting it drift with the value magnitudes. Appendix~\ref{app:rff_empirical} measures $d_{\mathrm{eff}}(\lambda)$ at real eviction steps and compares it against $D = 256$.
\end{remark}

\section{The Nystr\"om View of the Eviction Rule}
\label{app:nystrom}
 
This appendix develops the connection, stated in Section~\ref{sec:motivation}, between our score and landmark selection for the Nystr\"om method. The connection matters for two reasons. It identifies the objective that the score serves, which is a reconstruction objective over the whole pool rather than a per-pair notion of importance, and it connects the selection rule to an established literature on leverage-based selection. We first recall the general construction, then show that our rule is the instance $K = H$, and finally record what the guarantees do and do not deliver.
 
\subsection{The Nystr\"om Method and Ridge Leverage Scores}
\label{app:nystrom_general}
 
Consider $N$ elements $u_1, \ldots, u_N$ of a Hilbert space $\mathcal{U}$, with inner product $\langle \cdot, \cdot \rangle_{\mathcal{U}}$, induced norm $\|\cdot\|_{\mathcal{U}}$, and Gram matrix $K \in \R^{N \times N}$ given by $K_{ij} \Let \langle u_i, u_j \rangle_{\mathcal{U}}$. The Nystr\"om method~\citep{williams2000using,drineas2005nystrom,derezinski2020improved} selects $B$ \emph{landmark} elements whose span best reconstructs the whole collection,
\begin{align} \label{eq:landmark_obj}
\min_{S,\ |S| = B}&\ \bigl\| K - K_{\cdot S}\, K_{SS}^{+}\, K_{S \cdot} \bigr\|_{*} \nonumber \\
&= \min_{S,\ |S| = B}\ \sum_{i=1}^{N}\ \min_{\alpha_i \in \R^{B}} \Bigl\| u_i - \sum_{j \in S} (\alpha_i)_j\, u_j \Bigr\|_{\mathcal{U}}^{2} ,
\end{align}
where $K_{\cdot S}\, K_{SS}^{+}\, K_{S \cdot}$ is the Nystr\"om approximation of $K$ from the rows and columns indexed by $S$, and $\|\cdot\|_{*}$ is the trace norm. The equality in~\eqref{eq:landmark_obj} holds because the residual matrix $K - K_{\cdot S} K_{SS}^{+} K_{S \cdot}$ is the Gram matrix of the residuals $u_i - P_S u_i$, where $P_S$ denotes the orthogonal projection onto the span of the landmarks. That residual matrix is positive semidefinite, so its trace norm equals its trace, and its $i$-th diagonal entry is the squared norm of the $i$-th residual, which is the inner minimum on the right-hand side.
 
Problem~\eqref{eq:landmark_obj} is intractable. Column subset selection is NP-complete already for $\mathcal{U} = \R^m$ with the Euclidean inner product~\citep{shitov2021column}, and since the objective depends on the elements only through $K$, and every positive semidefinite $K$ of size $N$ is the Gram matrix of some collection in a Hilbert space of dimension at most $N$, the problem is no easier for a general $\mathcal{U}$.
 
Since problem~\eqref{eq:landmark_obj} is intractable, the standard practice scores each element by its \emph{ridge leverage score}~\citep{alaoui2015fast},
\begin{equation} \label{eq:leverage}
s_i \Let \bigl[ K (K + \lambda I_N)^{-1} \bigr]_{ii} ,
\end{equation}
where $\lambda > 0$ is a ridge parameter, and selects the elements of highest score. This practice carries guarantees for the same squared-error objective. Sampling $O(B \log B + \frac{B}{\epsilon})$ elements in proportion to the scores, with a specific $\lambda$, returns a subset whose span reconstructs the collection within a $(1 + \epsilon)$ factor of the best rank-$B$ approximation~\citep[Theorem~1]{cohen2017input}. Analogous guarantees hold for the deterministic rule that retains every element whose score exceeds a threshold~\citep{mccurdy2018ridge}. Retaining the $B$ elements of highest score, which is the rule we adopt, is that threshold rule with the threshold set at the $B$-th largest score, so the budget takes the place of the threshold. Since the budget fixes the threshold rather than the other way round, these guarantees motivate the rule but do not transfer to it verbatim, and the top-$B$ set need not be the optimal subset of~\eqref{eq:landmark_obj}.
 
\subsection{Our Rule as Nystr\"om Selection on $H$}
\label{app:nystrom_ours}
 
Our eviction rule is the instance $K = H$ of this construction. The readouts $\{G_i\}$ of Section~\ref{sec:motivation} are elements of the Hilbert space $\mathcal{U} = L^2(P_Q; \R^d)$, their Gram matrix is $H$ by~\eqref{eq:H_def}, and the score $s_i$ of Lemma~\ref{lem:loo} is exactly the ridge leverage score~\eqref{eq:leverage} of this collection. The landmark objective~\eqref{eq:landmark_obj} then reads
\begin{equation} \label{eq:our_landmark}
\min_{S,\ |S| = B}\ \sum_{i=1}^{N}\ \min_{\alpha_i \in \R^{B}} \Bigl\| G_i - \sum_{j \in S} (\alpha_i)_j\, G_j \Bigr\|_{P_Q}^{2} ,
\end{equation}
the total readout that the retained pairs fail to reproduce over the future queries. Retaining the $B$ pairs of highest atypicality is thus the leverage heuristic for landmark selection in the Nystr\"om approximation of $H$, not an exact solution of~\eqref{eq:our_landmark}.
 
Two consequences are worth stating. The first is interpretive. Because~\eqref{eq:our_landmark} sums over the whole pool rather than over the retained pairs, the score does not measure how useful a pair is in isolation but how much of the pool nothing else can supply, which is why redundant pairs are demoted as a group in Proposition~\ref{prop:redundancy} rather than each on its own merit. The second is that this reading applies to the score we actually compute. By Remark~\ref{rem:exact_on_Hhat} the realized score~\eqref{eq:score_rff} is the exact ridge leverage score of the positive semidefinite matrix $\hat{H}$, so the discussion of Appendix~\ref{app:nystrom_general} applies to it with $\hat{H}$ in place of $H$, and no approximation-quality assumption is needed for the rule to be well posed.
 
We emphasize that the selection rule is not what is new here. Ridge leverage selection is standard, and its guarantees are borrowed rather than proved. What the paper contributes is the object the rule acts on, namely the Gram matrix $H$ of the readouts, whose closed form~\eqref{eq:H_form} couples the keys and the values through the geometry of the future queries. We also note the limit of what~\eqref{eq:our_landmark} certifies: it bounds the reconstruction of the pool of readouts, not the accuracy of the model on a downstream task, and the link between the two is established empirically in Section~\ref{sec:experiments} rather than proved.
 
\subsection{A Determinantal View of the Score}
\label{app:dpp}
 
The score admits a second characterization that makes its treatment of redundancy explicit and that supplies a principled way to set the ridge. Determinantal point processes are a family of stochastic models originating from quantum physics, where they describe the repulsive behavior of fermions~\citep{ref:macchi1975coincidence}, and they have since become a standard tool for modeling diversity in subset selection~\citep{kulesza2012determinantal}. Given $N$ items, the corresponding process is defined as follows.
 
\begin{definition}[$L$-ensemble DPP, \citealt{kulesza2012determinantal}] \label{def:dpp}
Given a matrix $L \in \PSD^N$, an $L$-ensemble DPP is a distribution over all $2^N$ index subsets $J \subseteq \{1, \ldots, N\}$ such that
\[
\mathrm{Prob}(J) = \frac{\det(L_J)}{\det(I_N + L)} ,
\]
where $L_J$ denotes the $|J|$-by-$|J|$ submatrix of $L$ with rows and columns indexed by $J$.
\end{definition}
 
The denominator normalizes the distribution, owing to the identity $\sum_{J} \det(L_J) = \det(I_N + L)$~\citep{kulesza2012determinantal}. When $L$ is the Gram matrix of a collection of feature vectors, $\det(L_J)$ is the squared volume of the parallelepiped spanned by the vectors indexed by $J$, so the distribution assigns high probability to subsets of mutually dissimilar items: including two nearly parallel vectors collapses this volume and drives the probability of the subset toward zero.
 
We instantiate Definition~\ref{def:dpp} on the candidate pool by identifying the items with the pairs of $\mathcal{P}$ and taking $L \Let \frac{H}{\lambda}$, where $H$ is the Gram matrix~\eqref{eq:H_def} of the surrogate readouts and $\lambda > 0$ is the ridge parameter of Lemma~\ref{lem:loo}. This choice is a valid $L$-ensemble kernel, since $H \succeq 0$ by the Schur product theorem as established after Proposition~\ref{prop:H_form}, and dividing by $\lambda > 0$ preserves positive semidefiniteness. The inclusion probabilities of an $L$-ensemble admit a closed form.
 
\begin{lemma}[Inclusion probabilities, Theorem~2.2 in \citealt{kulesza2012determinantal}] \label{lem:dpp_marginal}
Let $J$ be distributed according to the $L$-ensemble DPP of Definition~\ref{def:dpp}. Then, for every item $i$,
\[
\mathrm{Prob}( i \in J ) = \bigl[ L ( I_N + L )^{-1} \bigr]_{ii} .
\]
\end{lemma}
 
Substituting $L = \frac{H}{\lambda}$ gives $L ( I_N + L )^{-1} = H ( H + \lambda I_N )^{-1}$, whose $i$-th diagonal entry is the score of Lemma~\ref{lem:loo}. Hence
\begin{equation} \label{eq:dpp_identity}
s_i = \mathrm{Prob}( i \in J ) , \qquad J \sim \mathrm{DPP}\Bigl( \frac{H}{\lambda} \Bigr) .
\end{equation}
In view of Definition~\ref{def:dpp}, this process places its mass on subsets of readouts spanning large volumes in $L^2( P_Q; \R^d )$, so identity~\eqref{eq:dpp_identity} states that QUILL retains the $B$ pairs that a diversity-seeking process on the readouts is most likely to include. The identity also explains the mechanism of Proposition~\ref{prop:redundancy} in probabilistic terms: a group of $m$ mutually redundant readouts spans a degenerate volume, so the process almost never includes two of its members, and the inclusion probability of any one of them falls to roughly $\frac{1}{m}$.
 
\begin{remark}[The ridge sets the expected cardinality] \label{rem:lambda_cardinality}
Summing~\eqref{eq:dpp_identity} over the pool gives $\E|J| = \sum_{i \in \mathcal{P}} s_i = d_{\mathrm{eff}}(\lambda)$, so the ridge parameter controls the expected size of the subset that the diversity-seeking process draws, and that size is exactly the effective dimension of Remark~\ref{rem:deff_rule}. This observation ties three quantities together. It gives the ridge an operational meaning, namely the number of readouts the pool can support as mutually non-redundant at the resolution $\lambda$. While our deployed method defaults to a trace-scaled ridge and deterministic top-$B$ selection, Appendix~\ref{app:rff_empirical} evaluates the measured effective dimension under this configuration and its relationship to the feature dimension. We leave the cardinality-matched ridge as a principled alternative for future design.
\end{remark}

\section{Experimental Details}

\subsection{Channel-Location Probe (Section~\ref{sec:mot_channel})}
\label{app:channel_probe}

This appendix gives the full protocol for the channel-location probe of Section~\ref{sec:mot_channel}; the main text uses a curated subset.

\textbf{Models.} We probe seven instruction-tuned models spanning five architectures: Llama-3.2-1B-Instruct, Llama-3.2-3B-Instruct, Qwen3-4B-Instruct-2507, Qwen2.5-7B-Instruct-1M, DeepSeek-R1-Distill-Qwen-7B, Mistral-7B-Instruct-v0.3, and Phi-3.5-mini-instruct. Figure~\ref{fig:kv_shift} abbreviates these as Llama-3.2-1B, Llama-3.2-3B, Qwen3-4B, Qwen2.5-7B-1M, R1-Distill-7B, Mistral-7B, and Phi-3.5-mini respectively. They span architectural variation relevant to the probe: Qwen3 applies per-head QK-normalization, Phi-3.5 fuses the $q, k, v$ projections and uses LongRoPE with a non-unit attention scaling, Mistral uses grouped-query attention with a distinct head layout, and the R1 distill shares the Qwen2.5 backbone but is reasoning-tuned. All models run in \texttt{bfloat16} on a single GPU.

\textbf{Passages.} We draw $80$ passages from the ProLong \texttt{long-context-65536} corpus~\citep{gao2025train}, sampling eight documents from each of ten domains with a fixed seed. From each document we take a contiguous span of $2048$ tokens at a random offset. 

\textbf{Summarization prompt.} Each passage is wrapped in a fixed instruction and the model's chat template, asking for a comprehensive paragraph-long summary that captures every key fact, named entity, number, and claim. We locate the contiguous block of passage tokens inside the templated prompt by offset mapping, so keys and values are collected only for passage positions and exclude the instruction and template tokens.

\textbf{Generation and re-forward.} We greedily generate the summary, up to $1024$ new tokens, then run one forward pass over the full prompt and summary with caching disabled. This pass captures, at every layer, the attention each summary query pays to each passage key, together with the passage keys, values, and queries. The generated summary thus serves as a bank of held-out queries that reveal which passage tokens the model consults when it reproduces the content.

\textbf{Attention capture.} A forward hook on each self-attention module recomputes the summary-row attention, mirroring the architecture's own projection, QK-norm, RoPE, attention scaling, and causal mask. For each layer, query head, and passage token $i$ it accumulates, over all summary rows $g$,
\begin{equation} \label{eq:tf_sq}
\mathrm{tf}_i \Let \sum_g A[g, i] , \qquad \mathrm{sq}_i \Let \sum_g A[g, i]^2 ,
\end{equation}
where $A[g, i]$ is the post-softmax attention from summary query $g$ to passage token $i$. Under grouped-query attention the per-query-head statistics are summed over each key-value group, giving one pair of statistics per key-value head, the granularity at which the cache is stored and evicted.

\textbf{Informativeness label.} Ranking passage tokens by raw attention mass is dominated by generically-attended tokens such as function words, so we use a TF--IDF label built from \eqref{eq:tf_sq}. The term-frequency is $\mathrm{tf}_i$, the total attention token $i$ receives across the $n_{\mathrm{gen}}$ summary queries. The participation ratio
\begin{equation} \label{eq:pr}
\mathrm{pr}_i \Let \frac{\mathrm{tf}_i^2}{\mathrm{sq}_i} \in [1, n_{\mathrm{gen}}]
\end{equation}
is the effective number of summary queries that attend to $i$: a token read uniformly by all queries has $\mathrm{pr}_i \approx n_{\mathrm{gen}}$, one read by a single query has $\mathrm{pr}_i \approx 1$. The label
\begin{equation} \label{eq:label}
m_i \Let \mathrm{tf}_i \cdot \log\bigl( n_{\mathrm{gen}} / \mathrm{pr}_i \bigr)_{+}
\end{equation}
multiplies the term-frequency by an inverse-document-frequency factor: a token attended by nearly every query is suppressed, while a token consulted by a concentrated group is up-weighted. The label is computed per layer and key-value head, and the \emph{informative} pairs of a head are those of largest $m_i$.

\textbf{Query samples for the probes.} The probes score each pair using the passage keys and values together with query samples that stand in for the upcoming queries, obtained from the captured passage queries following the CapKV construction.

\textbf{Channel probes.} A channel probe scores each pair from a single channel and induces a per-head ranking of the pool. The \emph{key probe} is the KeyDiff atypicality $s_i^K = 1 - \cos(k_i, \mu_K)$, where $\mu_K$ is the mean of the L2-normalized passage keys, largest when the key points away from the bulk. The \emph{value probe} is the CapKV value atypicality $s_i^V = v_i^\top ( \sum_j v_j v_j^\top + \lambda_V I )^{-1} v_i$ with $\lambda_V = \eta\, \tr( \sum_j v_j v_j^\top ) / T$ and $\eta = 0.05$, largest when the value is hard to reconstruct from the others.

\textbf{Metrics.} Each metric compares a probe's ranking against the label $m_i$, per head, under a keep-$25\%$ budget. The \emph{top-$25\%$ overlap} is the fraction of the probe's top $25\%$ that falls in the top $25\%$ by $m_i$; the two sets are equal in size, so this is also precision at $25\%$ and a random probe scores $0.25$. The \emph{Spearman} metric is the rank correlation between the probe score and $m_i$ over the pool. Both are averaged over heads, layers, and the $80$ passages, and reported per model in Figure~\ref{fig:kv_shift}.

\subsection{Constructing the Query Covariance}
\label{app:lambda_q}
 
The score depends on the query law only through the covariance $\Lambda_q$ of Assumption~\ref{ass:gaussian_query}, so this is the only quantity we estimate. We use the estimator of \citet{devoto2025expected}, restated here in our notation.
 
At the eviction step of a chunk occupying positions $t+1, \ldots, t+C$, the queries available are those of the chunk itself, while the pairs retained will be read by queries arriving after position $t+C$. Using the observed queries directly would carry their rotary phase, which is tied to the positions they occupy rather than to the positions that follow. We therefore strip the rotary rotation from every query of the chunk and re-apply the rotary matrices of the next $n_{\mathrm{future}}$ positions, averaged into
\begin{equation} \label{eq:rbar}
\bar{R} \Let \frac{1}{n_{\mathrm{future}}} \sum_{j = 1}^{n_{\mathrm{future}}} R_{t + C + j} ,
\end{equation}
where $R_p$ is the rotary matrix at position $p$. Write $\mathcal{Q}$ for the queries of the chunk, pooled over the query heads that share the key--value head being evicted, since those are the queries that will read the pairs stored in it, and write $p(q)$ for the position at which $q \in \mathcal{Q}$ was issued. Each query then yields one sample $\tilde{q} \Let \bar{R} R_{p(q)}^{-1} q$, pointing where upcoming queries point without committing to a specific future position, and the covariance is the centered second moment of these samples,
\begin{equation} \label{eq:lambda_q_hat}
\Lambda_q \Let \frac{1}{|\mathcal{Q}|} \sum_{q \in \mathcal{Q}} ( \tilde{q} - \bar{q} )( \tilde{q} - \bar{q} )^\top , \qquad \bar{q} \Let \frac{1}{|\mathcal{Q}|} \sum_{q \in \mathcal{Q}} \tilde{q} ,
\end{equation}
formed once per key--value head at each eviction step. We use $n_{\mathrm{future}} = 512$ throughout.
 
\subsection{Summary of the Procedure and its Hyperparameters}
\label{app:hyperparams}
 
One eviction step of QUILL is summarized in Algorithm~\ref{alg:quill}, and the hyperparameters shared by every experiment are collected in Table~\ref{tab:hyperparams}. We emphasize that a single configuration is used for all models, all benchmarks, and all budgets, and that no per-model tuning was performed.
 
\begin{algorithm}[t]
\caption{One QUILL eviction step, for one key--value head}
\label{alg:quill}
\begin{algorithmic}[1]
\State \textbf{Input:} candidate pool $\{ (k_i, v_i) \}_{i \in \mathcal{P}}$ with $|\mathcal{P}| = N$; budget $B$; chunk queries $\mathcal{Q}$, pooled over the query heads of this key--value head; frozen draws $\{ (\epsilon_r, b_r, g_r) \}_{r=1}^{D}$; ridge fraction $\theta$
\State \textbf{Output:} retained index set of size $B$
\State $\tilde{q} \gets \bar{R} \, R_{p(q)}^{-1} q$ for every $q \in \mathcal{Q}$, with $\bar{R}$ from~\eqref{eq:rbar}
\State $\Lambda_q \gets$ centered covariance of the $\tilde{q}$ by~\eqref{eq:lambda_q_hat}; compute $\Lambda_q^{1/2}$
\State $\omega_r \gets \frac{\Lambda_q^{1/2} \epsilon_r}{\sqrt{d}}$ for $r = 1, \ldots, D$
\State $[\zeta_i]_r \gets \sqrt{\frac{2}{D}} \, \cos(\omega_r^\top k_i + b_r) \, (g_r^\top v_i)$ for all $i, r$
\State $Z \gets [\zeta_1, \ldots, \zeta_N]$
\State $\lambda \gets \theta \cdot \frac{1}{N} \sum_{i \in \mathcal{P}} \| \zeta_i \|_2^2$ \Comment{mean diagonal of $\hat{H}$}
\State Factorize $Z Z^\top + \lambda I_D$ once by Cholesky
\State $\hat{s}_i \gets \zeta_i^\top ( Z Z^\top + \lambda I_D )^{-1} \zeta_i$ for all $i$
\State \Return the $B$ indices of largest $\hat{s}_i$
\end{algorithmic}
\end{algorithm}
 
\begin{table}[t]
\centering
\small
\setlength{\tabcolsep}{5pt}
\renewcommand{\arraystretch}{1.15}
\resizebox{\linewidth}{!}{
\begin{tabular}{llc}
\toprule
Symbol & Meaning & Value \\
\midrule
$D$ & random-feature dimension & $256$ \\
$\theta$ & ridge as a fraction of $\frac{1}{N} \tr \hat{H}$ & $0.05$ \\
$n_{\mathrm{future}}$ & rotary positions averaged in~\eqref{eq:rbar} & $512$ \\
$C$ & chunk size for eviction & $2048$ \\
& feature seed & $\cdot$ \\
\bottomrule
\end{tabular}
}
\caption{Hyperparameters of QUILL, held fixed across every model, benchmark, and budget reported in the paper. The sensitivity of the results to $D$, $\theta$, and $C$ is reported in Appendix~\ref{app:ablation}.}
\label{tab:hyperparams}
\end{table}

\section{Ablation Studies}
\label{app:ablation}
 
Every ablation in this section is run on one reduced grid, so that the entries are comparable across subsections and so that the cost of the sweep remains manageable. We record the grid once here, and each subsection states only what it varies.
 
\textbf{Grid.} All ablations use Qwen3-4B-Instruct-2507 at a $25\%$ retention budget, which is the setting in which the scoring rule matters most. Every component not under ablation is held at the default of Table~\ref{tab:hyperparams}, and all variants share the same chunk-wise protocol, allocator, random-feature draw, and decoding configuration, so that a row differs from the default row in one respect only. One subsection departs from the grid by design: Appendix~\ref{app:ablation_coupling} runs on two backbones rather than one, because the claim it tests is precisely that no fixed channel serves every model.
 
\textbf{Reduced benchmarks.} LongBench-lite is evaluated at $32$K context and comprises NarrativeQA, Qasper, HotpotQA, 2WikiMQA, GovReport, TREC, PassageRetrieval-en, and LCC. This eight-task subset was fixed before any sweep was run, to limit evaluation cost while retaining all six LongBench task categories, so that each category contributes at least one task. RULER is evaluated at $16$K context using all thirteen subtasks. Absolute values on this grid are not comparable to Table~\ref{tab:lb_avg} or Figure~\ref{fig:ruler-macro}, which use the sixteen LongBench tasks and a different set of context lengths, and the entries of every table below should be read only against one another.

\subsection{On the Normalizer Replacement}
\label{sec:abb_replacement_norm}

Section~\ref{sec:motivation} replaces the unavailable softmax
normalizer $Z(q)$ by the pair-specific constant
$Z_i=\|w_i\|_{P_Q}$. Proposition~\ref{prop:pfamily} embeds this
choice in
\begin{equation}
\label{eq:pnorm_family}
Z_i^{(p)}
\Let
\|w_i\|_{L^p(P_Q)}
=
\left(\E_{q\sim P_Q}[w_i(q)^p]\right)^{1/p},
\qquad p\geq1 .
\end{equation}
At $p=2$, the diagonal of the surrogate Gram matrix becomes
$H_{ii}=\|v_i\|_2^2$: marginal attention mass is removed while
value magnitude is preserved.

\noindent\textbf{Configurations.}
Table~\ref{tab:abl-mass} tests four related choices. First,
\emph{no normalization} sets $Z_i=1$, leaving both attention mass
and value magnitude in $H_{ii}$. Second, the \emph{unit-diagonal}
control retains the $p=2$ normalizer but replaces
$v_i$ by $v_i/\|v_i\|_2$, so that $H_{ii}=1$; this isolates whether
value magnitude is useful. Third, the exponent sweep varies only
$p$, where $p=1$ equals $Z_i=\E[w_i]$ and $p=2$ is our default.
Finally, starting from the $p=2$ score, we reinject the removed
first-moment mass using
\begin{equation}
\label{eq:beta_interp}
s_i^{(\beta)}
\Let
s_i^{1-\beta}
\left(\E_{q\sim P_Q}[w_i(q)]\right)^\beta ,
\qquad \beta\in[0,1].
\end{equation}
Here $\beta=0$ is QUILL and $\beta=1$ ranks entirely by expected
attention mass.

\noindent\textbf{Setup.}
All variants use Qwen3-4B-Instruct-2507, $25\%$ KV retention,
$D=256$, a chunk size of $2048$, and the same feature realization,
allocator, and decoding protocol. LongBench-lite contains the fixed
eight-task subset at $32$K context, while RULER contains all
thirteen subtasks at $16$K. Each row changes only the operation
identified above.

\begin{table}[t]
\centering
\small
\setlength{\tabcolsep}{6pt}
\renewcommand{\arraystretch}{1.08}
\begin{tabular}{@{}lcc@{}}
\toprule
Setting & LB & RULER \\
\midrule
\multicolumn{3}{@{}l}{\emph{Structural controls}} \\
No norm.\ ($Z_i=1$)       & 41.01 & 46.20 \\
Unit diag.\ ($H_{ii}=1$)  & 39.97 & 68.96 \\
\midrule
\multicolumn{3}{@{}l}{\emph{Normalizer exponent}} \\
$p=1$                     & 45.67 & 68.46 \\
$p=1.5$                   & \textbf{48.15} & 73.50 \\
\rowcolor{gray!10}
$p=2$, ours               & 48.05 & \textbf{75.04} \\
$p=2.5$                   & 48.02 & 74.06 \\
$p=3$                     & 40.92 & 69.82 \\
$p=4$                     & 37.63 & 67.67 \\
\midrule
\multicolumn{3}{@{}l}{\emph{Mass reinjection from the $p=2$ score}} \\
$\beta=0.25$              & 47.46 & 64.78 \\
$\beta=0.50$              & 42.39 & 49.07 \\
$\beta=0.75$              & 40.92 & 45.72 \\
$\beta=1$                 & 40.37 & 40.04 \\
\bottomrule
\end{tabular}
\caption{Normalizer ablation. LB is the eight-task
LongBench-lite macro; the shaded row is the production setting
and also corresponds to $\beta=0$.}
\label{tab:abl-mass}
\end{table}

\noindent\textbf{Removing it.}
Without normalization, performance falls from $48.05$ to $41.01$
on LongBench-lite and from $75.04$ to $46.20$ on RULER. This
collapse is consistent with the scale of the removed quantity:
the first-to-ninety-ninth percentile range of
$\|w_i\|_{P_Q}$ spans $7.763$ decades at $4$K and $11.043$
decades at $32$K. When $Z_i=1$, this mass remains in
\[
H_{ii}=\E[w_i^2]\|v_i\|_2^2
\]
and overwhelms the value geometry as context length grows.

The unit-diagonal control fails for the opposite reason. It removes
the attention mass, but also removes $\|v_i\|_2^2$, reducing
LongBench-lite and RULER to $39.97$ and $68.96$. Thus, the desired
normalizer must remove attention-profile mass without discarding
value magnitude.

\noindent\textbf{How much to remove.}
LongBench-lite is effectively flat for
$p\in[1.5,2.5]$, where the three scores span only $0.13$ points.
RULER resolves the interior more clearly: performance rises from
$73.50$ at $p=1.5$ to $75.04$ at $p=2$, then falls to $74.06$
at $p=2.5$. More extreme exponents degrade both benchmarks.
Therefore, we do not claim that $p=2$ uniquely maximizes every
suite; rather, it is the theoretically selected point at the
center of the empirically stable region.

\noindent\textbf{Adding it back.}
Reinjecting the removed mass causes monotonic degradation on both
benchmarks. Even $\beta=0.25$ reduces RULER from $75.04$ to
$64.78$, while ranking entirely by expected attention mass
($\beta=1$) yields only $40.04$. Marginal attention mass is
therefore a nuisance factor to normalize out, not a missing
relevance signal to add back.

\subsection{On the Feature Dimension $D$}
\label{sec:feature_dim}

The feature dimension $D$ controls the fidelity of the realized score relative to the exact one, and Remark~\ref{rem:deff_rule} predicts that the relevant scale is the effective dimension $d_{\mathrm{eff}}(\lambda)$ of the readout Gram matrix rather than the pool size. We sweep $D \in \{16, 32, 64, 128, 256, 512, 1024\}$ on Qwen3-4B-Instruct-2507 at a tight $25\%$ cache budget, and compare against the exact reference score ($\infty$) computed directly from the full Gram matrix $H$ via $O(N^3)$ Cholesky decomposition. Table~\ref{tab:ablation-D} reports the results.

On LongBench-lite, performance reaches a plateau as early as $D = 32$ ($47.86$), staying within a narrow $1$-point margin around the exact reference ($48.52$). On RULER, accuracy improves sharply from $D = 16$ ($63.62$) to $D = 128$ ($74.26$), after which it plateaus and matches the exact Gram score ($74.89$) within $0.35$ points. Notably, $D = 256$ ($75.04$) is statistically indistinguishable from the exact reference. This confirms that $D = 256$ lies comfortably on the performance plateau across both benchmarks, effectively capturing the intrinsic dimension of $H$ while being a good trade-off for runtime and performance.

\begin{table}[t]
\centering
\small
\setlength{\tabcolsep}{8pt}
\renewcommand{\arraystretch}{1.15}
\begin{tabular}{lcc}
\toprule
$D$ & LongBench-lite ($\uparrow$) & RULER ($\uparrow$) \\
\midrule
$16$ & $44.75$ & $63.62$ \\
$32$ & $47.86$ & $68.15$ \\
$64$ & $48.21$ & $73.28$ \\
$128$ & $48.08$ & $74.26$ \\
\rowcolor{gray!10}
$256$ (Default) & $48.05$ & $75.04$ \\
$512$ & $47.10$ & $75.27$ \\
$1024$ & $49.08$ & $75.22$ \\
\midrule
$\infty$ (Exact $H$) & $48.52$ & $74.89$ \\
\bottomrule
\end{tabular}
\caption{Sweep over the random-feature dimension $D$ on Qwen3-4B-Instruct-2507 at the $25\%$ budget, reporting LongBench-lite at $32$K and RULER at $16$K. The last row ($\infty$) computes scores directly from the exact Gram matrix $H$ of \eqref{eq:H_form} via Cholesky factorization.}
\label{tab:ablation-D}
\end{table}

\subsection{Coupling the Channels Instead of Adding Them}
\label{app:ablation_coupling}

The readout contribution of a cached pair depends jointly on where its key is read and on what its value returns. This formulation motivates the product kernel in Eq.~\eqref{eq:H_form}, yet it leaves a straightforward alternative: representing the key and value channels separately and adding their kernels. We isolate and evaluate this design choice using matched finite-feature controls.

\textbf{Protocol.}
Let $\zeta_i^K\in\mathbb{R}^D$ be the random Fourier feature of the normalized key kernel $K$, and let $\zeta_i^V\in\mathbb{R}^D$ be the matched Rademacher feature of the value Gram matrix $G=V^\top V$. The four control variants are defined as:
\begin{equation}
\begin{aligned}
  &\text{Key only:}   && \zeta_i^K, \\
  &\text{Value only:} && \zeta_i^V, \\
  &\text{Direct sum:} && 2^{-1/2}[\zeta_i^K;\zeta_i^V], \\
  &\text{Product:}    && \sqrt{D}\,\zeta_i^K\odot\zeta_i^V.
\end{aligned}
\label{eq:coupling-controls}
\end{equation}
Their expected Gram matrices are respectively $K$, $G$, $\tfrac12(K+G)$, and $K\circ G$. Thus, the direct sum incorporates information from both channels independently, lacking cross-channel interaction, whereas the product embodies QUILL's joint readout geometry. Notably, the direct sum serves as a deliberately strong baseline: it utilizes $2D$ coordinates in the matrix solve, compared to $D$ coordinates for all other configurations.

All variants share the random bases from which their active channels are formed, the trace-adaptive ridge rule, per-head bandwidth, allocator, chunk size $C=2048$, and decoding configuration. We evaluate under the tight $25\%$ retention budget using a single random-feature seed. The model dimensions are the deployed values: $D=256$ for both models. LongBench-lite is evaluated at a $32$K context on the eight tasks fixed prior to the ablation (NarrativeQA, Qasper, HotpotQA, 2WikiMQA, GovReport, TREC, PassageRetrieval-en, and LCC), while RULER uses all thirteen subtasks at $16$K.

\begin{table}[t]
\centering
\footnotesize
\setlength{\tabcolsep}{4.5pt}
\renewcommand{\arraystretch}{1.08}
\begin{tabular}{lcccc}
\toprule
& \multicolumn{2}{c}{Llama-3.2-3B} & \multicolumn{2}{c}{Qwen3-4B} \\
\cmidrule(lr){2-3}\cmidrule(lr){4-5}
Operator Feature & LB & RULER & LB & RULER \\
\midrule
Key kernel only, $D$ & 36.72 & 69.28 & 41.43 & 66.77 \\
Value Gram only, $D$ & 35.96 & 67.03 & 46.76 & 73.46 \\
Direct sum, $2D$     & 37.48 & \textbf{71.71} & 46.64 & 73.73 \\
\rowcolor{gray!10}
QUILL, $D$   & \textbf{39.20} & 69.82 & \textbf{48.05} & \textbf{75.04} \\
\bottomrule
\end{tabular}
\caption{Coupling the key and value channels at a $25\%$ retention budget. LB denotes the fixed eight-task LongBench-lite macro-average at $32$K; RULER is the thirteen-task macro-average at $16$K. The projection dimension is $D=256$. The direct sum concatenates two $D$-dimensional blocks, whereas the product couples both channels within $D$ coordinates. Each entry reports performance for a single random-feature seed.}
\label{tab:ablation-coupling}
\end{table}

\textbf{Results.}
Neither individual channel proves uniformly reliable across backbones. The value Gram constitutes the stronger single-channel metric on Qwen ($46.76/73.46$ on LongBench-lite/RULER), whereas the key kernel performs better on Llama ($36.72/69.28$). The product formulation surpasses the stronger single-channel baseline across all four model--suite configurations: by $0.86/1.59$ points on Qwen and $2.48/0.54$ points on Llama. This provides primary empirical support for scoring the contribution of a key--value pair jointly rather than relying on either marginal geometry.

The comparison against the direct sum yields a more nuanced conclusion. The product achieves higher performance in three of the four settings—exceeding the direct sum by $0.98/1.31$ points on Qwen and $1.72$ points on Llama LongBench-lite—despite operating on half the number of operator-feature coordinates. On Llama RULER, however, the $2D$ direct sum holds a $1.88$-point advantage. Given that these are single-seed deviations on the order of one to two points, this experiment does not claim universal accuracy dominance for the product. Rather, it substantiates a more specific structural claim: the key--value interaction offers a robust, dimensionally efficient refinement over independent channels and generally outperforms naive concatenation, with the Llama RULER result transparently reflecting residual model dependence.

\subsection{On the Query Covariance}
\label{app:ablation_sigma}

The query covariance $\Lambda_q$ determines the metric used to compare
keys. We ablate its structure while keeping the adaptive bandwidth and
all other components fixed. Isotropic retains only the average variance,
diagonal additionally retains per-coordinate variances, and full also
retains cross-coordinate correlations.

\begin{table}[t]
\centering
\small
\setlength{\tabcolsep}{4pt}
\renewcommand{\arraystretch}{1.10}
\begin{tabular}{@{}lccc@{}}
\toprule
Structure
& LB$_{\text{32K}}$
& RULER$_{\text{16K}}$
& AIME$_{\text{M@4}}$ \\
\midrule
Identity  & 47.62 & 75.06 & 34.16 \\
Isotropic & 47.92 & \textbf{75.09} & 40.83 \\
Diagonal  & 47.97 & 74.93 & 40.83 \\
\rowcolor{gray!10}
Full      & \textbf{48.05} & 75.04 & \textbf{45.00} \\
\bottomrule
\end{tabular}
\caption{Query-covariance structure for Qwen3-4B with
$25\%$ KV retention. LB denotes the eight-task LongBench-lite
macro, and AIME reports Mean@4.}
\label{tab:ablation-sigma}
\end{table}

The covariance structure has almost no effect on LongBench-lite or
RULER: all variants lie within $0.36$ and $0.17$ points, respectively.
In contrast, AIME improves from $34.16$ with identity covariance to
$40.83$ with an isotropic or diagonal estimate, and to $45.00$ with the
full covariance.

This difference follows naturally from how the queries are observed.
During long reasoning, many cache updates occur after decoding has
started. The queries used to estimate $\Lambda_q$ are then themselves
produced by the model and belong to the same local reasoning trajectory
as the future queries. Their covariance is therefore informative about
which key-space directions will be revisited. During prefill, however,
the observed queries come from the input document, while the future
answer queries remain unseen. The estimated anisotropy is consequently
less predictive, and retaining only its overall scale is sufficient.

QUILL uses the centered covariance but not the query mean $\mu_q$.
Hence a prompt-specific mean direction cannot systematically bias the
key metric when the observed prefill queries differ from the later
decoding queries. This does not eliminate covariance mismatch, but it
removes its first-order directional bias. Overall, full covariance is
most useful when observed and future queries are generated by the same
reasoning process, while the centered construction remains robust when
future-query information is weak.

In contrast, AIME-25 displays a strong dependency on query geometry. Preserving the variance scale via the Isotropic estimate increases Mean@$4$ accuracy from $34.16$ to $40.83$. Incorporating individual coordinate variances via the Diagonal variant yields no additional gain over the Isotropic baseline. Restoring cross-dimensional correlations via the full covariance further elevates performance to $45.00$. This indicates that for autoregressive reasoning, the essential signal lies in the correlated directions along which query representations jointly evolve, rather than in isolated coordinate variances.

This distinction aligns with the underlying computation of each task suite. Prompts in LongBench and RULER primarily require locating static information followed by short generations, where radial novelty in key space suffices. Conversely, long chain-of-thought generation repeatedly accesses intermediate reasoning states across decoding steps, causing query dimensions to vary jointly. The full covariance aligns the key metric with these jointly active directions, an advantage that compounds as eviction recurs throughout long decoding trajectories. We therefore retain the full covariance as default, as it provides substantial gains on reasoning-heavy tasks without sacrificing performance on standard long-context benchmarks.

\subsection{Sensitivity to the Ridge and Chunk Size}
\label{app:ablation_eta_chunk}

We study two parameters that do not change the definition of the
QUILL score. The ridge coefficient $\theta$ controls the regularization
in the feature-space solve,
\[
\lambda
=
\theta\,\frac{\operatorname{tr}(ZZ^\top)}{N},
\]
whereas the prefill chunk size $C$ is a system parameter shared by
all eviction methods.

\noindent\textbf{Setup.}
We vary one parameter at a time using Qwen3-4B-Instruct-2507 with
$25\%$ KV retention and $D=256$. LongBench-lite contains the fixed
eight-task subset at $32$K, while RULER contains all thirteen
subtasks at $16$K. The production configuration uses
$\theta=0.05$ and $C=2048$.

\begin{table}[t]
\centering
\small
\setlength{\tabcolsep}{3pt}
\renewcommand{\arraystretch}{1.08}
\begin{tabular}{@{}ccc@{\hspace{8pt}}ccc@{}}
\toprule
\multicolumn{3}{c}{Ridge sweep}
&
\multicolumn{3}{c}{Chunk sweep} \\
\cmidrule(lr){1-3}\cmidrule(lr){4-6}
$\theta$ & LB & RULER
& $C$ & LB & RULER \\
\midrule
0.0125 & 48.44 & 74.74
& 512  & \textbf{48.82} & 71.96 \\
0.025  & 48.31 & \textbf{75.28}
& 1024 & 47.90 & 73.06 \\
\rowcolor{gray!10}
0.05   & 48.05 & 75.04
& 2048 & 48.05 & 75.04 \\
0.10   & \textbf{48.67} & 74.98
& 4096 & 48.49 & \textbf{79.41} \\
0.20   & 48.15 & 74.74
& \multicolumn{3}{c}{} \\
\bottomrule
\end{tabular}
\caption{Sensitivity to the ridge coefficient and prefill chunk
size. LB denotes the LongBench-lite macro. The shaded entries are
the production configuration.}
\label{tab:abl-eta-chunk}
\end{table}

\noindent\textbf{Ridge coefficient.}
Performance is insensitive to $\theta$ over a $16\times$ range.
LongBench-lite varies by only $0.62$ points and RULER by $0.54$
points. Moreover, the two benchmarks select different nominal
optima. The production value $\theta=0.05$ therefore lies in a broad
stable region rather than at a benchmark-specific tuned optimum.

\noindent\textbf{Chunk-size trade-off.}
LongBench-lite remains nearly flat across chunk sizes, whereas
RULER improves from $71.96$ at $C=512$ to $79.41$ at $C=4096$.
This improvement is not free and should not be attributed solely
to a better score estimate. During chunked prefill, each token
attends to both the retained KV cache and the preceding tokens in
its current chunk. A larger chunk consequently maintains a larger
uncompressed working set and crosses fewer eviction boundaries,
which can preserve more evidence before compression.

At the same time, increasing $C$ raises the peak working memory
from the additional in-chunk KV states and increases the
within-chunk attention computation. It also reduces the number of
score and eviction calls, so its overall runtime effect is a
system-level trade-off rather than a monotonic accuracy
improvement. The chunk size is shared by all methods in our main
comparisons; it does not alter the relative definition of their
scores.

\section{Additional Empirical Results}

\subsection{Empirical Behavior of the Random-Feature Realization}
\label{app:rff_empirical}

This section empirically evaluates four theoretical implications of Proposition~\ref{prop:rff}, Theorem~\ref{thm:topb}, and Proposition~\ref{prop:margin_free}: whether the finite feature representation remains centered on the exact Gram matrix, whether its error contracts at the expected Monte Carlo rate, whether its selected set asymptotically approaches the exact top-$B$ set, and whether the choice between Rademacher and Gaussian value projections materially impacts finite-$D$ selection. We explicitly distinguish exact set identity from the recovery of a nearly identical set, as the former is inherently unstable when the exact decision margin is microscopically small.

To evaluate these properties, we instrument the first streaming scoring step of a $4$K RULER prompt, utilizing a chunk size of $2048$. We evaluate four diverse subtasks (\texttt{niah\_single\_1}, \texttt{niah\_multikey\_2}, \texttt{vt}, and \texttt{qa\_2}) across every attention layer and KV head for both Llama-3.2-3B-Instruct and Qwen3-4B-Instruct-2507, yielding $896$ and $1152$ distinct head-pools, respectively. The selection budgets $\frac{B}{N}\in\{0.25,0.50\}$ denote literal fractions of this active pool and should not be conflated with the global retention fraction.

To strictly test Theorem~\ref{thm:topb}, we compute both the exact and realized scores using a shared ridge coefficient derived from the exact Gram matrix $H$:
\begin{equation}
\lambda = 0.05\,\frac{\operatorname{tr}(H)}{N}.
\label{eq:rff_empirical_lambda}
\end{equation}
We sweep the projection dimension $D\in\{16,32,64,128,256,512,1024\}$ across five independent feature draws. We also replicate the comparison using the deployed trace-adaptive ridge $\hat\lambda=0.05\,\frac{\operatorname{tr}(\hat H)}{N}$, utilizing 32 independent draws at $D=256$ for the entry-wise unbiasedness check. Unless stated otherwise, each reported point reflects the mean over tasks, layers, heads, and draws; shaded regions denote the interquartile range. 

At an exact-score tie on the $B$-th boundary, the exact top-$B$ set is not unique. We therefore classify every pair whose exact score is at least the boundary score as admissible: a realized set is considered exactly recovered if all its $B$ members are admissible, and overlap counts any admissible boundary member as correct. Boundary ties are entirely absent from all $896$ Llama-3.2-3B-Instruct head-pools and occur in only one of the $1152$ Qwen3-4B-Instruct-2507 head-pools at either budget.

\paragraph{Unbiasedness and concentration.}
Table~\ref{tab:rff_unbiasedness_empirical} verifies Proposition~\ref{prop:rff} using 2048 fixed, randomly sampled entries per head-pool. After averaging 32 draws at $D=256$, the normalized signed error is tightly bounded: $9.6\times10^{-4}$ for Llama and $-3.7\times10^{-4}$ for Qwen. The relative RMSE of the 32-draw mean ($5.61\%$ and $5.90\%$) aligns almost perfectly with the single-draw RMSE reduced by a factor of $\sqrt{32}$. More directly, fitting the relative sampled-Gram RMSE against $D$ on log--log axes yields slopes of $-0.498$ for both models, perfectly matching the $D^{-\frac{1}{2}}$ rate utilized in the concentration argument of Theorem~\ref{thm:topb}. The construction $\hat H=Z^\top Z$ guarantees positive semidefiniteness algebraically for every draw, obviating the need for a statistical PSD test.

\begin{table*}[t]
\centering
\small
\setlength{\tabcolsep}{6.0pt}
\renewcommand{\arraystretch}{1.10}
\begin{tabular}{lrrrrrr}
\toprule
Backbone & Signed Bias & Mean RMSE & One-draw RMSE & Slope & $q_{.99}(|z|)$ & $\Pr(|z|>3)$ \\
\midrule
Llama-3.2-3B-Instruct  & $+0.96\!\times\!10^{-3}$ & 5.61\% & 31.55\% & $-0.498$ & 2.66 & 0.54\% \\
Qwen3-4B-Instruct-2507 & $-0.37\!\times\!10^{-3}$ & 5.90\% & 33.29\% & $-0.498$ & 2.67 & 0.52\% \\
\bottomrule
\end{tabular}
\caption{Finite-draw empirical check of Proposition~\ref{prop:rff}. Signed bias, RMSE, and standardized errors utilize 2048 sampled Gram entries per head-pool. ``Mean RMSE'' denotes the relative RMSE of the 32-draw mean at $D=256$; ``One-draw RMSE'' is averaged over the same draws. The slope is fitted to the sampled-Gram relative RMSE across $D\in\{16,\ldots,1024\}$.}
\label{tab:rff_unbiasedness_empirical}
\end{table*}

\begin{figure*}
\centering
\includegraphics[width=0.75\textwidth]{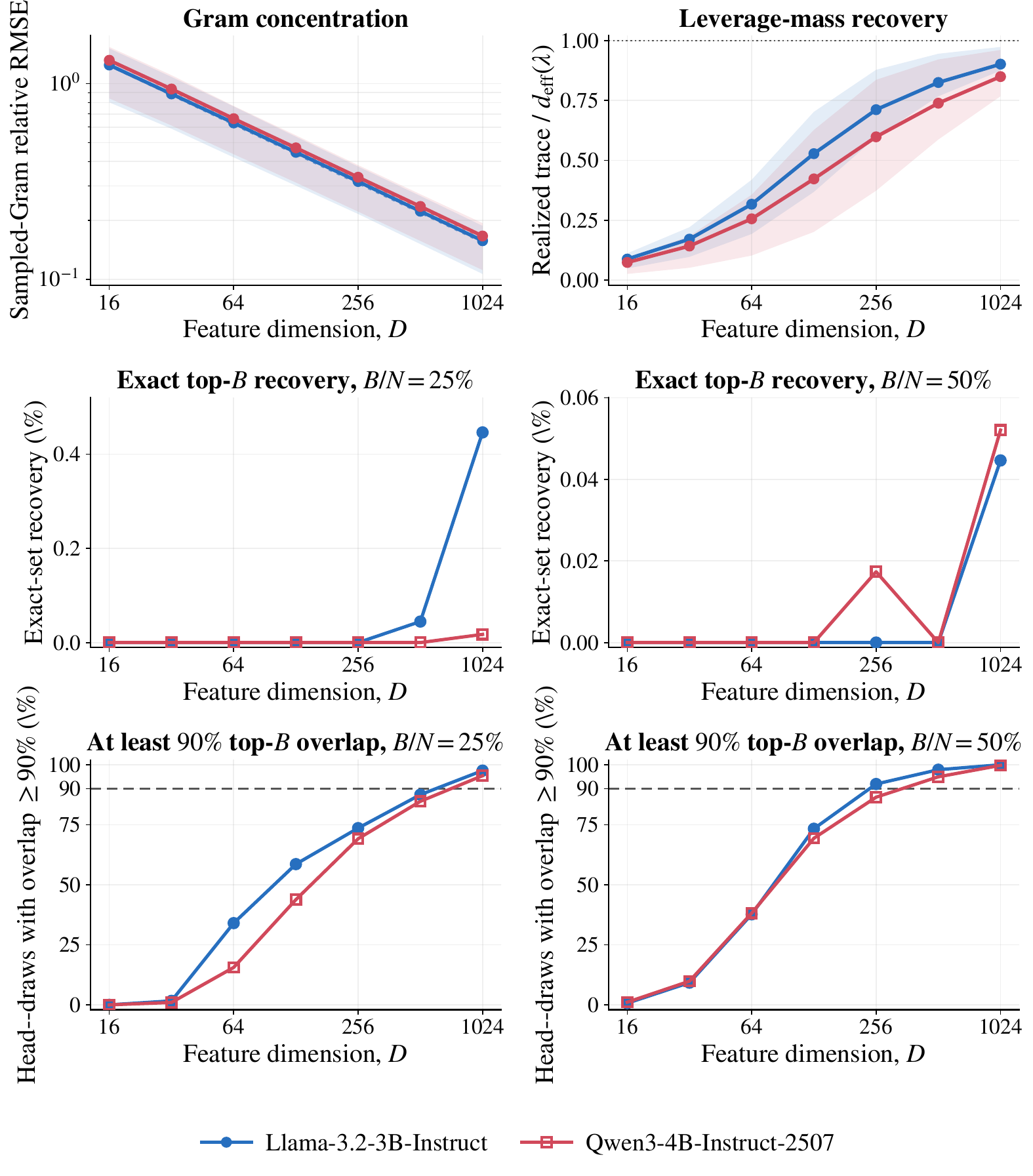}
\caption{Diagnostics tied to the theoretical guarantees. The first row reports sampled-Gram relative RMSE (left) and recovery of total leverage mass (right). The second row reports exact top-$B$ recovery at $\frac{B}{N}=25\%$ and $50\%$ using separate vertical scales because exact recovery is rare. The third row reports the fraction of head--draws whose realized set has at least $90\%$ overlap with the exact top-$B$ set; its horizontal line marks a $90\%$ success rate.}
\label{fig:rff_theorem_diagnostics}
\end{figure*}

\paragraph{The exact-set theorem is margin-limited.}
Empirical margin measurements demonstrate why requiring exact set identity is an overly stringent practical criterion. As shown in Table~\ref{tab:rff_exact_diagnostics}, median margins $\widetilde\Delta$ range from $2.7\times10^{-5}$ to $9.5\times10^{-5}$. Substituting these values into the sufficient condition of Theorem~\ref{thm:topb} yields median sufficient dimensions ($\log_{10}D_{\mathrm{topB}}$) between $17.07$ and $18.17$. These bounds do not imply that such feature dimensions are computationally necessary; rather, they illustrate that establishing a worst-case certificate to distinguish two sets separated by a $10^{-5}$ boundary gap is inherently conservative. Empirically, the exact set is recovered in only $0.45\%$ of Llama head--draws under the most favorable setting ($D=1024$), even though the selected sets already exhibit $97$--$98\%$ overlap.

The bottom row of Figure~\ref{fig:rff_theorem_diagnostics} therefore tracks a more robust event: whether a head--draw recovers at least $90\%$ of the exact top-$B$ set. At the deployed $D=256$, this condition holds for $73.6\%$ and $69.2\%$ of Llama-3.2-3B-Instruct and Qwen3-4B-Instruct-2507 head--draws at $\frac{B}{N}=25\%$, and $92.0\%$ and $86.5\%$ at $\frac{B}{N}=50\%$. At $D=1024$, the corresponding success rates rise to $97.6\%$ and $95.5\%$ for the 25\% budget, and to $100.0\%$ and $99.8\%$ for the 50\% budget. Note that these are success probabilities over head--draws; by contrast, the exact-recovery panels use strict percent units, meaning a value of $0.446$ signifies $0.446\%$, not $44.6\%$.

\begin{table*}
\centering
\small
\setlength{\tabcolsep}{5.5pt}
\renewcommand{\arraystretch}{1.10}
\begin{tabular}{llrrrr}
\toprule
Backbone & $B/N$ & $d_{\mathrm{eff}}$, median [IQR] & $\widetilde\Delta$
& $\widetilde{\log_{10}D_{\mathrm{topB}}}$ & $\widetilde\varepsilon_{256}$ \\
\midrule
Llama-3.2-3B-Instruct  & $25\%$ & 192.5 [141.8, 327.3] & $7.5\!\times\!10^{-5}$ & 17.26 & .0088 \\
Llama-3.2-3B-Instruct  & $50\%$ & 192.5 [141.8, 327.3] & $2.7\!\times\!10^{-5}$ & 18.17 & .0057 \\
Qwen3-4B-Instruct-2507 & $25\%$ & 290.0 [171.5, 618.8] & $9.5\!\times\!10^{-5}$ & 17.07 & .0253 \\
Qwen3-4B-Instruct-2507 & $50\%$ & 290.0 [171.5, 618.8] & $5.5\!\times\!10^{-5}$ & 17.57 & .0154 \\
\bottomrule
\end{tabular}
\caption{Exact-operator diagnostics. Tildes ($\widetilde{\cdot}$) denote medians computed over the measured head-pools (and over feature draws for $\widetilde\varepsilon_{256}$). $D_{\mathrm{topB}}$ represents the mathematically sufficient dimension obtained by substituting each head's constants into Theorem~\ref{thm:topb}; it is a theoretical worst-case bound, not an empirical estimate of necessary dimension.}
\label{tab:rff_exact_diagnostics}
\end{table*}

Figure~\ref{fig:rff_selection_agreement} and Table~\ref{tab:rff_selection_empirical} map the full overlap trajectory using the equal-size-set convention $|\widehat{\mathcal S}\cap\mathcal S^\star|/B$. At the deployed dimension $D=256$, overlap reaches $93.0\%$ and $95.2\%$ for Llama, and $91.1\%$ and $94.5\%$ for Qwen, at $\frac{B}{N}=25\%$ and $50\%$, respectively. The corresponding Spearman rank correlations between all exact and realized scores are exceptionally high ($0.980$ and $0.973$). Replacing the theorem-aligned $\lambda$ with the deployed trace-adaptive $\hat\lambda$ alters any aggregate overlap point by at most $8.4\times10^{-5}$; at $D=256$, the expected ratio $\mathbb{E}[\hat\lambda/\lambda]$ is near unity ($0.9998$ for Llama and $0.9977$ for Qwen).

\begin{figure*}
\centering
\includegraphics[width=\textwidth]{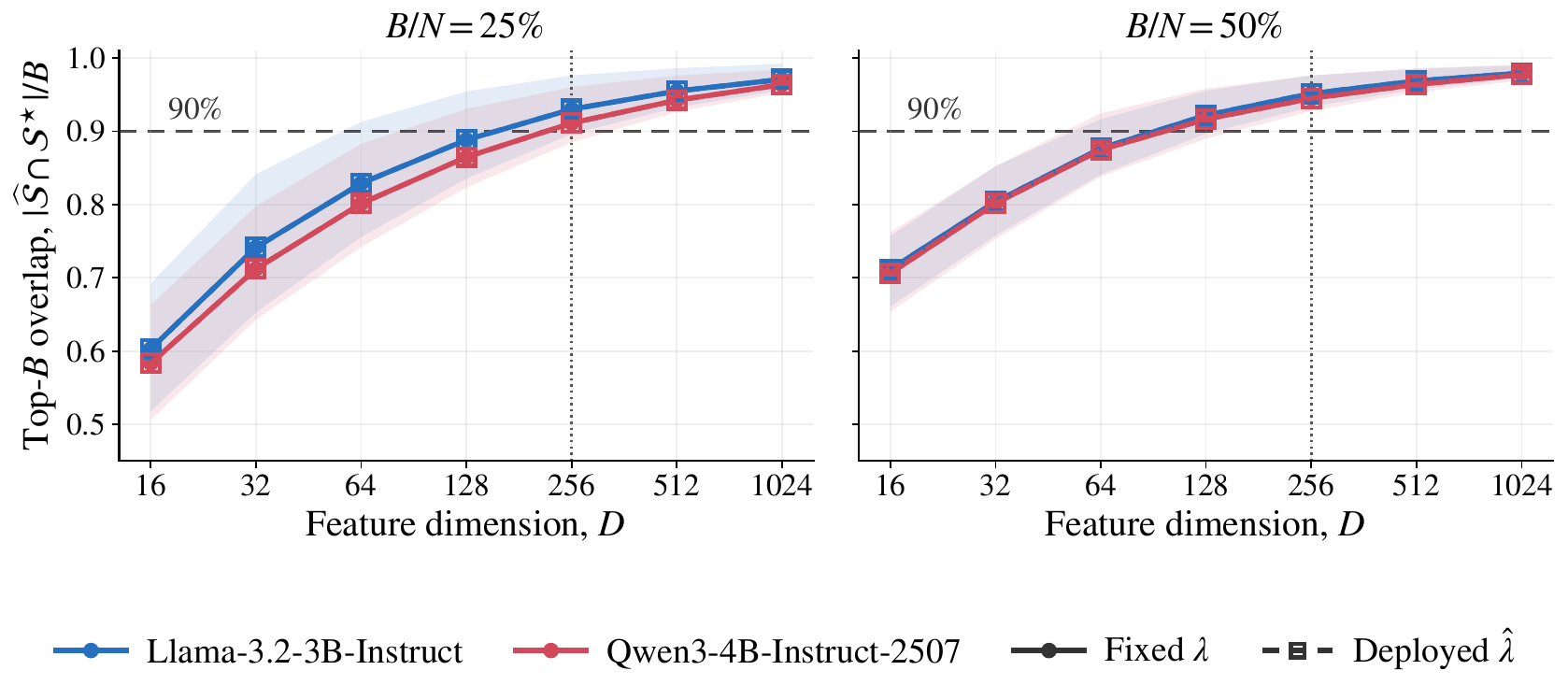}
\caption{Agreement of the realized and exact selections as feature dimension $D$ increases. Solid curves utilize the shared ridge defined in \eqref{eq:rff_empirical_lambda}; dashed curves utilize the deployed trace-adaptive ridge. The curves are visually coincident, confirming algorithmic stability. The vertical dotted line marks the deployed dimension $D=256$, and the horizontal dashed line marks $90\%$ overlap with the exact top-$B$ set.}
\label{fig:rff_selection_agreement}
\end{figure*}

\begin{table*}
\centering
\small
\setlength{\tabcolsep}{6.5pt}
\renewcommand{\arraystretch}{1.10}
\begin{tabular}{llrrrrr}
\toprule
Backbone & $B/N$ & $D{=}16$ & $D{=}64$ & $D{=}256$ & $D{=}1024$ & $\widetilde\varepsilon_{256}$ \\
\midrule
Llama-3.2-3B-Instruct  & $25\%$ & 60.3 & 82.9 & 93.0 & 97.1 & .0088 \\
Llama-3.2-3B-Instruct  & $50\%$ & 71.1 & 87.7 & 95.2 & 97.9 & .0057 \\
Qwen3-4B-Instruct-2507 & $25\%$ & 58.3 & 80.1 & 91.1 & 96.4 & .0253 \\
Qwen3-4B-Instruct-2507 & $50\%$ & 70.6 & 87.5 & 94.5 & 97.7 & .0154 \\
\bottomrule
\end{tabular}
\caption{Mean exact-versus-realized top-$B$ overlap (in percent) employing a shared ridge $\lambda$, averaged across tasks, layers, KV heads, and five feature draws. The final column reports the median observed margin-free deficit $\widetilde\varepsilon_D=s_{(B)}-\min_{i\in\widehat{\mathcal{S}}_D}s_i$ at $D=256$.}
\label{tab:rff_selection_empirical}
\end{table*}

\paragraph{Rademacher versus Gaussian value projections.}
The value factor in~\eqref{eq:rff} requires only a zero-mean isotropic random vector. In particular, both the Rademacher choice used by QUILL, $g_r\sim\mathrm{Unif}\{-1,+1\}^{d_v}$, and the Gaussian alternative, $g_r\sim\mathcal{N}(0,I_{d_v})$, satisfy the condition:
\begin{equation}
\mathbb{E}\!\left[(g_r^\top v_i)(g_r^\top v_j)\right]=v_i^\top v_j.
\label{eq:rff_value_projection_unbiased}
\end{equation}
Independence from the key Fourier feature therefore yields the same unbiased product-kernel realization outlined in Proposition~\ref{prop:rff}. Moreover, the construction $\hat H=Z^\top Z\succeq0$ holds for every finite draw under either distribution, and both laws exhibit identical $D^{-\frac{1}{2}}$ Monte Carlo scaling. Thus, Gaussian projection represents a valid alternative realization of the same geometric operator, rather than a distinct scoring rule.

The two distributions diverge only at their higher moments. Rademacher coordinates possess fixed magnitudes and bounded projections, whereas Gaussian coordinates exhibit unbounded radial variation. More precisely, for a fixed $v$:
\begin{equation}
\mathbb{E}[(g_r^\top v)^4] =
\begin{cases}
3\| v\|_2^4-2\| v\|_4^4, & \text{Rademacher},\\
3\| v\|_2^4, & \text{Gaussian}.
\end{cases}
\label{eq:rff_projection_fourth_moment}
\end{equation}
The bounded law can consequently generate smaller finite-draw variance, although this does not necessarily translate into a materially different top-$B$ set. We test this hypothesis by repeating the complete $D\in\{16,32,64,128,256,512,1024\}$ sweep using the Gaussian alternative. The exact operator, tasks, head-pools, five random seeds, budgets, key Fourier features, and common ridge are all held strictly fixed. This constitutes a tightly matched realization comparison rather than a downstream benchmark ablation.

\begin{figure*}
\centering
\includegraphics[width=\textwidth]{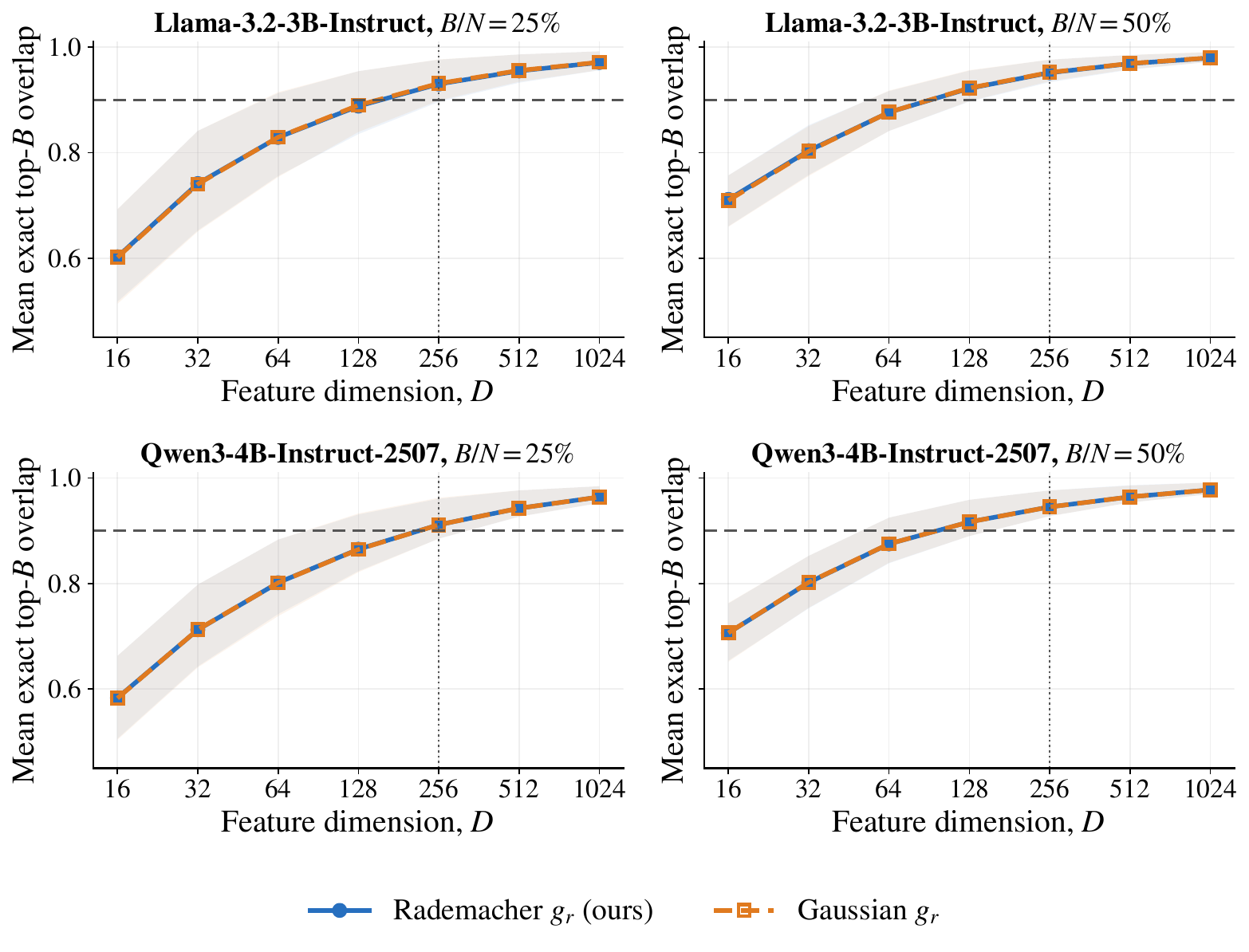}
\caption{Convergence of the realized selection under Rademacher and Gaussian value projections. Each panel fixes the model and budget, varying only the distribution of $g_r$. Curves report mean overlap with the exact top-$B$ set over matched tasks, layers, KV heads, and random-feature draws. Shading indicates the interquartile range; the vertical dotted line marks the deployed dimension $D=256$, and the horizontal dashed line marks $90\%$ overlap.}
\label{fig:rff_projection_law}
\end{figure*}

\begin{table*}
\centering
\small
\setlength{\tabcolsep}{5.5pt}
\renewcommand{\arraystretch}{1.10}
\begin{tabular}{llrrrr}
\toprule
& & \multicolumn{2}{c}{$D=256$} & \multicolumn{2}{c}{$D=1024$} \\
\cmidrule(lr){3-4}\cmidrule(lr){5-6}
Backbone & $B/N$ & Rademacher & Gaussian & Rademacher & Gaussian \\
\midrule
Llama-3.2-3B-Instruct  & $25\%$ & 93.01 & 93.13 & 97.09 & 97.15 \\
Llama-3.2-3B-Instruct  & $50\%$ & 95.15 & 95.21 & 97.95 & 97.99 \\
Qwen3-4B-Instruct-2507 & $25\%$ & 91.12 & 91.11 & 96.38 & 96.37 \\
Qwen3-4B-Instruct-2507 & $50\%$ & 94.50 & 94.49 & 97.73 & 97.72 \\
\bottomrule
\end{tabular}
\caption{Mean exact top-$B$ overlap (in percent) for the two value-projection laws. Every entry is matched precisely on the exact head-pool, key-feature construction, feature dimension, ridge, and five random-feature draws.}
\label{tab:rff_projection_law}
\end{table*}

Figure~\ref{fig:rff_projection_law} and Table~\ref{tab:rff_projection_law} reveal no systematic advantage for either distribution. Across all 28 matched model--budget--dimension combinations, the maximum absolute difference in mean overlap is a mere $0.20$ percentage points. At the deployed $D=256$, this gap shrinks to at most $0.12$ points, and at $D=1024$ it is bounded by $0.06$ points. While the Gaussian realization scores marginally higher on Llama, Rademacher holds a fractional advantage on Qwen, demonstrating that the directional sign does not persist across backbones. This experiment validates the distribution-free nature of the construction: the production Rademacher projection maintains the unbiasedness, PSD structure, convergence rate, and practical selection fidelity of the Gaussian alternative, all while safely avoiding unbounded projection amplitudes.

\paragraph{Margin-free quality.}
For each realized set, we directly measure the empirical deficit controlled by Proposition~\ref{prop:margin_free}:
\begin{equation}
\varepsilon_{\mathrm{obs}}(D)
\Let s_{(B)}-\min_{i\in\widehat{\mathcal S}_D}s_i.
\label{eq:rff_empirical_deficit}
\end{equation}
At $D=256$, the median deficit is negligible: $.0088$ and $.0057$ for Llama, and $.0253$ and $.0154$ for Qwen at $\frac{B}{N}=25\%$ and $50\%$, respectively. The mean deficits ($.0287$ and $.0236$ for Llama, and $.0505$ and $.0420$ for Qwen) reflect a minority of challenging heads, yet the mean loss distributed over the entire selected set remains minimal ($.0020$ and $.0010$, and $.0033$ and $.0019$, respectively). Across the complete $D$ sweep, $\varepsilon_{\mathrm{obs}}$ decays with fitted slopes between $-0.49$ and $-0.57$, whereas the mean selected-set loss decays even faster, exhibiting slopes between $-1.08$ and $-1.10$.

Figure~\ref{fig:rff_margin_free} visualizes the inverted sufficient condition of Proposition~\ref{prop:margin_free} at each measured head. At $D=256$, its median is approximately $1.1\times10^3$---well outside the proposition's admissible $\varepsilon\leq\frac{1}{2}$ range, rendering the theoretical bound numerically vacuous for all measured heads. We report this transparently: the proposition furnishes a rigorous worst-case structural guarantee, whereas the observed empirical deficit is three to five orders of magnitude smaller and dictates actual system performance.

\begin{figure*}
\centering
\includegraphics[width=\textwidth]{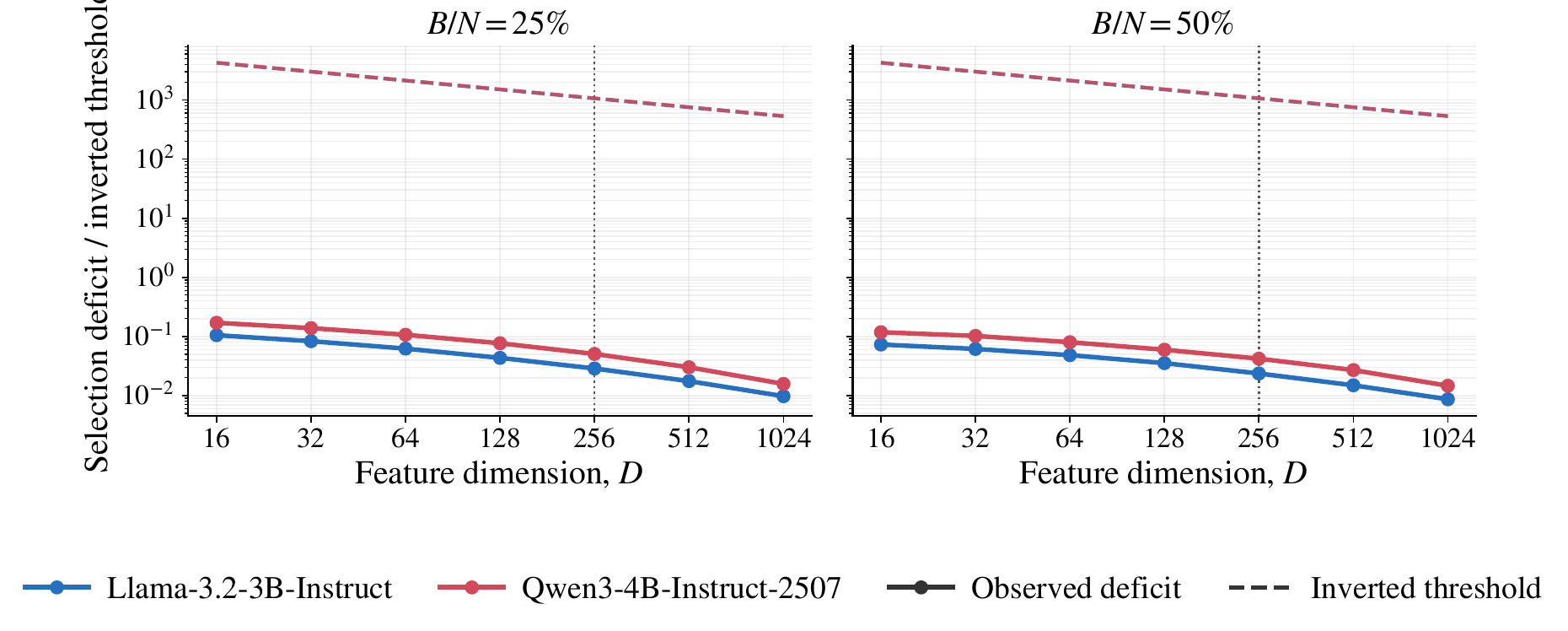}
\caption{Observed margin-free deficit (solid curves) compared against the inverted sufficient threshold derived from Proposition~\ref{prop:margin_free} (dashed curves). The latter lies far outside the proposition's admissible tolerance range and is plotted solely to quantify the profound conservatism of worst-case theoretical bounds.}
\label{fig:rff_margin_free}
\end{figure*}

\paragraph{Effective dimension.}
The median effective dimension $d_{\mathrm{eff}}(\lambda)$ is $192.5$ for Llama (IQR: $[141.8,327.3]$) and $290.0$ for Qwen (IQR: $[171.5,618.8]$). Consequently, $D=256$ safely exceeds $d_{\mathrm{eff}}$ in $66.7\%$ of Llama head-pools, but only $44.4\%$ of Qwen head-pools. This explains why the realized leverage mass at $D=256$ recovers only $71.2\%$ and $59.9\%$ of the exact mass on average, despite the top-$25\%$ set overlap already reaching $93.0\%$ and $91.1\%$. This highlights a crucial functional distinction: while $D\ge d_{\mathrm{eff}}$ is strictly necessary to faithfully reconstruct the entire exact score vector in aggregate, it is not a prerequisite for generating a high-quality top-$B$ selection. We therefore treat $d_{\mathrm{eff}}$ as a diagnostic indicator of realization complexity rather than a rigid lower bound for selecting $D$.

In aggregate, these measurements substantiate the finite realization in the precise capacity required by our framework: it accurately centers on the exact readout Gram matrix, contracts at the mathematically predicted Monte Carlo rate, and at $D=256$, predominantly replaces exact top-$B$ pairs with alternatives of nearly equivalent exact score. These empirical findings validate the margin-free formulation without requiring the unnecessarily strong, and empirically rare, claim that $D=256$ perfectly reproduces the exact theoretical set.

\subsection{LongBench Per-Subtask Breakdown}
\label{app:lb_full}

Table~\ref{tab:lb_full} reports the per-subtask LongBench scores underlying the macro-averages of Table~\ref{tab:lb_avg}, for the three backbones at both budgets. We summarize the patterns by task group.

\textbf{Retrieval and multi-document QA.} These groups hinge on specific passages surviving eviction, and they separate the methods most sharply. On Qwen at the $25\%$ budget, QUILL leads every multi-document QA column and both synthetic columns; on passage retrieval it retains $89.02$ while the full cache attains $93.37$, and KeyDiff and EA fall to $43.08$ and $39.01$. The same ordering holds on Ministral, where QUILL reaches $100.00$ on passage retrieval at both budgets and the closest baseline loses at least seven points at the tight budget.

\textbf{Where single channels fail.} The collapse of KeyDiff on Qwen is broad rather than task-specific: it is last or near last on every group except few-shot, and its synthetic-retrieval mean falls to $22.54$ against $45.73$ for QUILL. EA shows the symmetric weakness on synthetic retrieval on Ministral, dropping to $19.75$ at the $25\%$ budget where QUILL retains $52.00$.

\textbf{Aggregate tasks.} Summarization, few-shot, and code aggregate over the whole context, so all methods sit within a few points of one another. The lead within these groups alternates among EA, TOVA, and QUILL, and no method gains a decisive margin. QUILL is first or second in most columns and never collapses.

\begin{table*}[!htbp]
\centering
\setlength{\tabcolsep}{3pt}
\renewcommand{\arraystretch}{1.15}
\resizebox{\linewidth}{!}{
\begin{tabular}{ll ccc ccc ccc ccc cc cc c}
\toprule
 & & \multicolumn{3}{c}{Single-Doc QA} & \multicolumn{3}{c}{Multi-Doc QA} & \multicolumn{3}{c}{Summarization} & \multicolumn{3}{c}{Few-shot} & \multicolumn{2}{c}{Synthetic} & \multicolumn{2}{c}{Code} & \\
\cmidrule(lr){3-5}\cmidrule(lr){6-8}\cmidrule(lr){9-11}\cmidrule(lr){12-14}\cmidrule(lr){15-16}\cmidrule(lr){17-18}
Bud. & Method & NrtvQA & Qasper & MF-en & HotpotQA & 2WikiMQA & Musique & GovRep & QMSum & MultiNews & TREC & TriviaQA & SAMSum & PCount & PR-en & Lcc & RB-P & \textbf{Avg.} \\
\midrule
\multicolumn{2}{l}{\emph{Llama-3.2-3B-Instruct} } & $24.47$ & $41.95$ & $52.38$ & $51.19$ & $42.15$ & $27.35$ & $34.33$ & $24.26$ & $26.08$ & $10.52$ & $70.26$ & $11.21$ & $4.00$ & $97.00$ & $45.71$ & $41.29$ & $37.76$ \\
\midrule
\multirow{6}{*}{$25\%$}
 & KeyDiff & $24.20$ & $36.25$ & $\mathbf{46.58}$ & $47.00$ & $38.46$ & $\mathbf{28.00}$ & $30.90$ & $21.86$ & $25.16$ & $13.00$ & $75.00$ & $10.65$ & $3.50$ & $87.00$ & $42.89$ & $38.00$ & $\mathbf{35.53}$ \\
 & CapKV & $22.39$ & $36.99$ & $39.46$ & $44.52$ & $32.36$ & $19.95$ & $29.49$ & $22.08$ & $25.25$ & $14.00$ & $78.72$ & $12.82$ & $4.50$ & $64.00$ & $42.34$ & $38.75$ & $32.98$ \\
 & EA & $23.88$ & $36.06$ & $33.90$ & $47.10$ & $\mathbf{39.49}$ & $20.99$ & $29.95$ & $21.12$ & $\mathbf{25.61}$ & $12.50$ & $81.31$ & $14.50$ & $4.00$ & $53.00$ & $42.86$ & $38.00$ & $32.77$ \\
 & TOVA & $22.29$ & $30.88$ & $36.81$ & $45.28$ & $32.96$ & $21.36$ & $28.77$ & $21.19$ & $24.84$ & $\mathbf{15.00}$ & $\mathbf{84.32}$ & $\mathbf{16.44}$ & $4.00$ & $47.00$ & $42.71$ & $38.38$ & $32.01$ \\
 & ManifoldKV & $22.83$ & $33.62$ & $40.76$ & $42.36$ & $32.64$ & $20.67$ & $27.94$ & $21.27$ & $24.27$ & $9.00$ & $78.67$ & $9.41$ & $\mathbf{5.50}$ & $75.00$ & $42.18$ & $32.75$ & $32.43$ \\
\rowcolor{gray!10}
 & \textbf{QUILL} & $\mathbf{24.85}$ & $\mathbf{37.91}$ & $42.67$ & $\mathbf{47.50}$ & $37.50$ & $23.50$ & $\mathbf{32.00}$ & $\mathbf{22.50}$ & $25.00$ & $12.50$ & $79.00$ & $9.70$ & $3.50$ & $\mathbf{87.50}$ & $\mathbf{43.75}$ & $\mathbf{38.86}$ & $35.52$ \\
\cmidrule(l){2-19}
\multirow{6}{*}{$50\%$}
 & KeyDiff & $24.43$ & $40.87$ & $\mathbf{52.11}$ & $49.73$ & $39.65$ & $30.15$ & $32.00$ & $21.50$ & $25.77$ & $\mathbf{18.50}$ & $72.52$ & $10.84$ & $4.00$ & $95.00$ & $44.58$ & $39.38$ & $37.56$ \\
 & CapKV & $25.06$ & $40.37$ & $48.47$ & $44.50$ & $40.92$ & $25.00$ & $32.17$ & $22.00$ & $25.67$ & $15.50$ & $71.01$ & $10.54$ & $4.00$ & $93.00$ & $44.60$ & $38.50$ & $36.33$ \\
 & EA & $\mathbf{25.37}$ & $39.14$ & $47.23$ & $\mathbf{50.56}$ & $42.43$ & $\mathbf{30.29}$ & $32.13$ & $21.50$ & $25.61$ & $10.50$ & $\mathbf{75.93}$ & $\mathbf{12.00}$ & $5.50$ & $90.50$ & $44.67$ & $40.50$ & $37.12$ \\
 & TOVA & $23.35$ & $38.55$ & $45.93$ & $48.78$ & $\mathbf{42.50}$ & $28.49$ & $31.11$ & $22.29$ & $25.74$ & $9.13$ & $74.77$ & $\mathbf{12.00}$ & $5.50$ & $81.50$ & $43.90$ & $\mathbf{41.00}$ & $35.91$ \\
 & ManifoldKV & $24.13$ & $42.27$ & $51.09$ & $48.26$ & $38.02$ & $26.99$ & $31.16$ & $22.09$ & $25.57$ & $9.06$ & $73.54$ & $9.04$ & $\mathbf{6.00}$ & $93.75$ & $44.00$ & $38.93$ & $36.49$ \\
\rowcolor{gray!10}
 & \textbf{QUILL} & $23.44$ & $\mathbf{42.70}$ & $49.38$ & $48.76$ & $\mathbf{42.50}$ & $27.76$ & $\mathbf{32.74}$ & $\mathbf{22.58}$ & $\mathbf{26.50}$ & $15.00$ & $73.50$ & $\mathbf{12.00}$ & $3.50$ & $\mathbf{96.00}$ & $\mathbf{45.09}$ & $\mathbf{41.00}$ & $\mathbf{37.65}$ \\
\midrule
\multicolumn{2}{l}{\emph{Qwen3-4B-Instruct-2507} } & $30.62$ & $43.54$ & $47.88$ & $52.56$ & $36.55$ & $17.98$ & $30.40$ & $22.90$ & $24.03$ & $77.00$ & $85.22$ & $40.20$ & $2.54$ & $93.37$ & $63.13$ & $54.08$ & $45.13$ \\
\midrule
\multirow{6}{*}{$25\%$}
 & KeyDiff & $16.32$ & $27.40$ & $36.79$ & $16.64$ & $20.92$ & $5.91$ & $26.37$ & $21.11$ & $21.76$ & $48.50$ & $67.72$ & $35.66$ & $2.00$ & $43.08$ & $43.70$ & $26.67$ & $28.78$ \\
 & CapKV & $24.93$ & $37.50$ & $41.44$ & $46.00$ & $31.56$ & $13.45$ & $\mathbf{28.88}$ & $21.04$ & $23.69$ & $68.00$ & $81.50$ & $39.05$ & $1.96$ & $83.40$ & $56.00$ & $\mathbf{52.19}$ & $40.66$ \\
 & EA & $22.17$ & $36.48$ & $32.71$ & $41.97$ & $31.56$ & $11.55$ & $28.50$ & $20.06$ & $\mathbf{23.95}$ & $\mathbf{75.00}$ & $83.34$ & $38.84$ & $1.73$ & $39.01$ & $58.05$ & $51.44$ & $37.27$ \\
 & TOVA & $19.61$ & $33.23$ & $32.40$ & $36.01$ & $28.81$ & $9.57$ & $27.89$ & $19.89$ & $23.10$ & $63.50$ & $80.42$ & $38.11$ & $0.89$ & $54.06$ & $\mathbf{58.30}$ & $50.40$ & $36.01$ \\
 & ManifoldKV & $24.50$ & $34.37$ & $39.50$ & $35.16$ & $28.15$ & $9.61$ & $27.29$ & $20.50$ & $22.25$ & $64.50$ & $81.44$ & $38.03$ & $1.84$ & $78.49$ & $56.58$ & $41.85$ & $37.75$ \\
\rowcolor{gray!10}
 & \textbf{QUILL} & $\mathbf{24.98}$ & $\mathbf{38.58}$ & $\mathbf{44.15}$ & $\mathbf{46.17}$ & $\mathbf{34.15}$ & $\mathbf{15.75}$ & $28.79$ & $\mathbf{21.50}$ & $23.24$ & $65.50$ & $\mathbf{83.60}$ & $\mathbf{39.13}$ & $\mathbf{2.45}$ & $\mathbf{89.02}$ & $57.40$ & $50.40$ & $\mathbf{41.55}$ \\
\cmidrule(l){2-19}
\multirow{6}{*}{$50\%$}
 & KeyDiff & $22.63$ & $37.42$ & $45.00$ & $30.44$ & $30.27$ & $9.03$ & $29.19$ & $21.79$ & $23.44$ & $64.50$ & $75.69$ & $38.74$ & $2.35$ & $80.96$ & $55.37$ & $31.93$ & $37.42$ \\
 & CapKV & $27.00$ & $41.57$ & $44.83$ & $50.00$ & $36.71$ & $16.10$ & $29.82$ & $21.36$ & $24.13$ & $76.00$ & $84.74$ & $\mathbf{39.67}$ & $1.73$ & $89.49$ & $59.75$ & $53.74$ & $43.54$ \\
 & EA & $25.09$ & $40.53$ & $40.49$ & $49.53$ & $36.05$ & $14.19$ & $\mathbf{30.32}$ & $21.33$ & $24.35$ & $\mathbf{78.00}$ & $84.60$ & $39.49$ & $\mathbf{3.42}$ & $82.83$ & $\mathbf{61.22}$ & $\mathbf{53.89}$ & $42.83$ \\
 & TOVA & $24.04$ & $39.74$ & $43.70$ & $44.66$ & $33.60$ & $14.52$ & $29.48$ & $21.56$ & $23.82$ & $68.00$ & $82.67$ & $39.40$ & $1.64$ & $76.97$ & $61.01$ & $52.77$ & $41.10$ \\
 & ManifoldKV & $27.50$ & $42.90$ & $46.87$ & $45.44$ & $35.97$ & $14.73$ & $29.39$ & $21.88$ & $23.68$ & $71.50$ & $83.38$ & $39.58$ & $1.83$ & $88.04$ & $61.18$ & $44.52$ & $42.40$ \\
\rowcolor{gray!10}
 & \textbf{QUILL} & $\mathbf{27.82}$ & $\mathbf{43.22}$ & $\mathbf{47.28}$ & $\mathbf{51.95}$ & $\mathbf{39.81}$ & $\mathbf{17.90}$ & $29.98$ & $\mathbf{22.00}$ & $\mathbf{24.50}$ & $75.50$ & $\mathbf{84.86}$ & $39.00$ & $1.96$ & $\mathbf{91.87}$ & $60.80$ & $52.60$ & $\mathbf{44.44}$ \\
\midrule
\multicolumn{2}{l}{\emph{Ministral-8B-Instruct-2410} } & $30.20$ & $47.98$ & $55.52$ & $62.00$ & $54.09$ & $38.26$ & $31.75$ & $24.28$ & $26.50$ & $54.50$ & $88.79$ & $42.19$ & $7.00$ & $100.00$ & $63.68$ & $59.87$ & $49.16$ \\
\midrule
\multirow{6}{*}{$25\%$}
 & KeyDiff & $28.21$ & $39.87$ & $47.55$ & $53.70$ & $43.57$ & $32.80$ & $28.87$ & $23.40$ & $25.42$ & $\mathbf{67.50}$ & $87.86$ & $\mathbf{45.48}$ & $\mathbf{6.00}$ & $92.50$ & $47.85$ & $46.13$ & $44.79$ \\
 & CapKV & $28.61$ & $40.45$ & $44.27$ & $50.08$ & $45.25$ & $31.71$ & $28.51$ & $23.16$ & $25.79$ & $61.50$ & $81.18$ & $43.48$ & $3.00$ & $69.50$ & $53.60$ & $51.33$ & $42.59$ \\
 & EA & $27.03$ & $41.00$ & $38.55$ & $55.23$ & $43.13$ & $28.68$ & $29.03$ & $22.64$ & $\mathbf{25.97}$ & $66.00$ & $\mathbf{89.89}$ & $45.33$ & $2.00$ & $37.50$ & $52.90$ & $54.39$ & $41.20$ \\
 & TOVA & $25.51$ & $35.25$ & $35.64$ & $52.77$ & $44.45$ & $29.87$ & $27.96$ & $21.85$ & $25.37$ & $60.50$ & $87.85$ & $44.61$ & $1.00$ & $54.50$ & $\mathbf{54.00}$ & $54.40$ & $40.97$ \\
 & ManifoldKV & $30.67$ & $38.83$ & $46.19$ & $47.07$ & $46.96$ & $31.55$ & $27.95$ & $23.29$ & $24.96$ & $\mathbf{67.50}$ & $73.42$ & $43.95$ & $4.50$ & $87.50$ & $52.41$ & $41.63$ & $43.02$ \\
\rowcolor{gray!10}
 & \textbf{QUILL} & $\mathbf{31.00}$ & $\mathbf{41.22}$ & $\mathbf{48.03}$ & $\mathbf{55.50}$ & $\mathbf{50.03}$ & $\mathbf{34.63}$ & $\mathbf{29.50}$ & $\mathbf{24.00}$ & $25.21$ & $63.50$ & $85.50$ & $43.95$ & $4.00$ & $\mathbf{100.00}$ & $52.60$ & $\mathbf{55.00}$ & $\mathbf{46.48}$ \\
\cmidrule(l){2-19}
\multirow{6}{*}{$50\%$}
 & KeyDiff & $27.30$ & $45.00$ & $51.33$ & $60.28$ & $52.52$ & $38.72$ & $30.56$ & $23.42$ & $26.35$ & $51.00$ & $88.16$ & $42.01$ & $7.00$ & $\mathbf{100.00}$ & $62.63$ & $56.57$ & $47.68$ \\
 & CapKV & $28.70$ & $42.50$ & $51.07$ & $59.92$ & $52.76$ & $\mathbf{39.00}$ & $30.00$ & $22.35$ & $25.50$ & $61.00$ & $88.00$ & $42.39$ & $5.00$ & $97.00$ & $62.00$ & $59.00$ & $47.89$ \\
 & EA & $26.70$ & $\mathbf{45.50}$ & $49.46$ & $59.73$ & $50.79$ & $38.36$ & $\mathbf{30.98}$ & $22.90$ & $\mathbf{26.53}$ & $57.50$ & $88.00$ & $41.97$ & $5.00$ & $81.00$ & $63.09$ & $59.51$ & $46.69$ \\
 & TOVA & $26.77$ & $43.28$ & $48.22$ & $61.58$ & $52.96$ & $34.77$ & $30.15$ & $23.22$ & $26.31$ & $44.00$ & $88.87$ & $41.81$ & $\mathbf{8.00}$ & $86.50$ & $63.20$ & $\mathbf{60.20}$ & $46.24$ \\
 & ManifoldKV & $28.83$ & $45.00$ & $51.61$ & $57.31$ & $51.21$ & $36.70$ & $30.29$ & $22.95$ & $25.86$ & $62.00$ & $86.59$ & $42.65$ & $6.00$ & $96.25$ & $62.31$ & $51.68$ & $47.33$ \\
\rowcolor{gray!10}
 & \textbf{QUILL} & $\mathbf{29.85}$ & $\mathbf{45.50}$ & $\mathbf{52.00}$ & $\mathbf{62.00}$ & $\mathbf{53.81}$ & $36.97$ & $30.67$ & $\mathbf{23.84}$ & $26.03$ & $\mathbf{63.00}$ & $\mathbf{89.00}$ & $\mathbf{43.00}$ & $5.50$ & $\mathbf{100.00}$ & $\mathbf{63.46}$ & $59.00$ & $\mathbf{48.98}$ \\
 \bottomrule
\end{tabular}
}
\caption{LongBench per-subtask scores, grouped by backbone. Within each panel, the Full row is the un-evicted full-cache reference and each budget block compares eviction methods at the same keep ratio. Best eviction method per column within each budget block in $\mathbf{bold}$.}
\label{tab:lb_full}
\end{table*}

\begin{table*}[!htbp]
\centering
\setlength{\tabcolsep}{3pt}
\renewcommand{\arraystretch}{1.15}
\resizebox{\linewidth}{!}{
\begin{tabular}{ll ccc ccc ccc ccc cc cc c}
\toprule
 & & \multicolumn{3}{c}{Single-Doc QA} & \multicolumn{3}{c}{Multi-Doc QA} & \multicolumn{3}{c}{Summarization} & \multicolumn{3}{c}{Few-shot} & \multicolumn{2}{c}{Synthetic} & \multicolumn{2}{c}{Code} & \\
\cmidrule(lr){3-5}\cmidrule(lr){6-8}\cmidrule(lr){9-11}\cmidrule(lr){12-14}\cmidrule(lr){15-16}\cmidrule(lr){17-18}
Bud. & Method & NrtvQA & Qasper & MF-en & HotpotQA & 2WikiMQA & Musique & GovRep & QMSum & MultiNews & TREC & TriviaQA & SAMSum & PCount & PR-en & Lcc & RB-P & \textbf{Avg.} \\
\midrule
\multicolumn{2}{l}{\emph{Llama-3.2-3B-Instruct} } & $24.47$ & $41.95$ & $52.38$ & $51.19$ & $42.15$ & $27.35$ & $34.33$ & $24.26$ & $26.08$ & $10.52$ & $70.26$ & $11.21$ & $4.00$ & $97.00$ & $45.71$ & $41.29$ & $37.76$ \\
\midrule
\multirow{6}{*}{$25\%$}
 & KeyDiff & $24.67$ & $40.11$ & $50.89$ & $49.14$ & $38.14$ & $\mathbf{26.77}$ & $31.93$ & $23.24$ & $\mathbf{25.19}$ & $\mathbf{21.50}$ & $76.15$ & $11.93$ & $3.00$ & $93.50$ & $47.55$ & $41.20$ & $\mathbf{37.81}$ \\
 & CapKV & $23.90$ & $36.55$ & $40.66$ & $45.76$ & $34.10$ & $19.76$ & $29.53$ & $22.36$ & $25.01$ & $15.50$ & $80.78$ & $14.64$ & $\mathbf{4.50}$ & $68.50$ & $45.08$ & $39.51$ & $34.13$ \\
 & EA & $23.64$ & $36.34$ & $35.83$ & $46.44$ & $37.20$ & $21.02$ & $29.37$ & $21.68$ & $25.18$ & $10.50$ & $79.99$ & $18.77$ & $3.50$ & $56.00$ & $44.79$ & $38.63$ & $33.06$ \\
 & TOVA & $23.33$ & $31.49$ & $33.40$ & $40.43$ & $33.44$ & $17.62$ & $27.68$ & $21.11$ & $24.67$ & $15.54$ & $\mathbf{85.85}$ & $\mathbf{25.85}$ & $1.50$ & $23.50$ & $42.49$ & $37.85$ & $30.36$ \\
 & ManifoldKV & $23.55$ & $36.93$ & $46.32$ & $43.20$ & $35.65$ & $21.39$ & $28.90$ & $21.65$ & $24.86$ & $9.75$ & $72.86$ & $10.46$ & $3.50$ & $83.00$ & $\mathbf{48.06}$ & $31.43$ & $33.84$ \\
\rowcolor{gray!10}
 & \textbf{QUILL} & $\mathbf{24.86}$ & $\mathbf{40.22}$ & $\mathbf{51.33}$ & $\mathbf{50.21}$ & $\mathbf{38.51}$ & $25.95$ & $\mathbf{32.00}$ & $\mathbf{23.50}$ & $24.95$ & $18.50$ & $64.00$ & $12.50$ & $\mathbf{4.50}$ & $\mathbf{94.50}$ & $46.80$ & $\mathbf{42.00}$ & $37.15$ \\
\cmidrule(l){2-19}
\multirow{6}{*}{$50\%$}
 & KeyDiff & $26.13$ & $43.49$ & $\mathbf{53.39}$ & $50.81$ & $40.62$ & $\mathbf{29.65}$ & $33.42$ & $\mathbf{23.93}$ & $25.73$ & $\mathbf{18.00}$ & $77.68$ & $11.98$ & $3.00$ & $\mathbf{97.00}$ & $47.54$ & $43.30$ & $\mathbf{39.10}$ \\
 & CapKV & $26.27$ & $42.39$ & $49.46$ & $49.64$ & $40.08$ & $27.05$ & $32.12$ & $23.30$ & $\mathbf{25.74}$ & $16.00$ & $72.90$ & $12.90$ & $3.50$ & $94.00$ & $45.91$ & $39.57$ & $37.55$ \\
 & EA & $25.23$ & $40.76$ & $44.51$ & $50.75$ & $\mathbf{43.51}$ & $29.25$ & $31.70$ & $23.35$ & $25.44$ & $9.50$ & $77.16$ & $15.15$ & $4.00$ & $92.00$ & $44.91$ & $41.08$ & $37.39$ \\
 & TOVA & $23.28$ & $36.17$ & $44.27$ & $47.80$ & $39.07$ & $23.89$ & $29.36$ & $22.12$ & $25.07$ & $11.00$ & $\mathbf{84.24}$ & $\mathbf{17.96}$ & $0.50$ & $57.00$ & $43.68$ & $38.77$ & $34.01$ \\
 & ManifoldKV & $25.38$ & $40.39$ & $51.51$ & $51.11$ & $42.28$ & $27.12$ & $31.35$ & $22.91$ & $25.55$ & $9.64$ & $76.45$ & $11.26$ & $\mathbf{6.00}$ & $\mathbf{97.00}$ & $\mathbf{48.10}$ & $\mathbf{43.62}$ & $38.10$ \\
\rowcolor{gray!10}
 & \textbf{QUILL} & $\mathbf{26.50}$ & $\mathbf{43.50}$ & $52.12$ & $\mathbf{51.50}$ & $41.15$ & $27.72$ & $\mathbf{33.79}$ & $22.67$ & $\mathbf{25.74}$ & $15.50$ & $67.50$ & $13.00$ & $\mathbf{6.00}$ & $\mathbf{97.00}$ & $46.11$ & $41.00$ & $38.18$ \\
\midrule
\multicolumn{2}{l}{\emph{Qwen3-4B-Instruct-2507} } & $30.62$ & $43.54$ & $47.88$ & $52.56$ & $36.55$ & $17.98$ & $30.40$ & $22.90$ & $24.03$ & $77.00$ & $85.22$ & $40.20$ & $2.54$ & $93.37$ & $63.13$ & $54.08$ & $45.13$ \\
\midrule
\multirow{6}{*}{$25\%$}
 & KeyDiff & $21.32$ & $36.91$ & $41.84$ & $31.07$ & $27.63$ & $10.35$ & $27.41$ & $21.51$ & $22.89$ & $65.50$ & $70.37$ & $36.67$ & $2.69$ & $64.52$ & $55.40$ & $27.33$ & $35.21$ \\
 & CapKV & $25.00$ & $39.82$ & $41.62$ & $45.28$ & $30.14$ & $12.80$ & $28.92$ & $21.85$ & $23.66$ & $69.00$ & $\mathbf{85.41}$ & $\mathbf{38.96}$ & $1.60$ & $82.88$ & $60.37$ & $\mathbf{54.26}$ & $41.35$ \\
 & EA & $21.93$ & $38.87$ & $32.48$ & $41.93$ & $32.00$ & $11.46$ & $28.95$ & $20.60$ & $\mathbf{23.69}$ & $\mathbf{74.00}$ & $83.30$ & $38.87$ & $1.83$ & $42.47$ & $60.06$ & $51.22$ & $37.73$ \\
 & TOVA & $18.04$ & $32.36$ & $27.88$ & $32.77$ & $29.82$ & $8.72$ & $27.37$ & $19.92$ & $23.29$ & $67.50$ & $80.90$ & $37.35$ & $1.16$ & $36.22$ & $58.89$ & $48.46$ & $34.42$ \\
 & ManifoldKV & $27.11$ & $40.27$ & $48.00$ & $43.00$ & $36.00$ & $12.50$ & $28.06$ & $22.10$ & $22.89$ & $69.00$ & $81.94$ & $37.05$ & $\mathbf{2.93}$ & $88.36$ & $\mathbf{60.66}$ & $43.00$ & $41.43$ \\
\rowcolor{gray!10}
 & \textbf{QUILL} & $\mathbf{27.35}$ & $\mathbf{42.54}$ & $\mathbf{48.28}$ & $\mathbf{51.52}$ & $\mathbf{37.04}$ & $\mathbf{19.05}$ & $\mathbf{29.43}$ & $\mathbf{22.34}$ & $23.62$ & $71.00$ & $84.80$ & $38.75$ & $2.58$ & $\mathbf{92.35}$ & $60.60$ & $53.80$ & $\mathbf{44.07}$ \\
\cmidrule(l){2-19}
\multirow{6}{*}{$50\%$}
 & KeyDiff & $26.22$ & $43.87$ & $\mathbf{48.93}$ & $40.85$ & $\mathbf{38.60}$ & $14.55$ & $29.31$ & $22.72$ & $23.70$ & $72.50$ & $80.24$ & $39.40$ & $2.73$ & $85.98$ & $60.96$ & $34.62$ & $41.57$ \\
 & CapKV & $27.63$ & $41.99$ & $43.33$ & $51.92$ & $36.71$ & $15.09$ & $30.04$ & $22.67$ & $23.94$ & $\mathbf{76.50}$ & $84.78$ & $39.75$ & $1.15$ & $91.17$ & $61.79$ & $53.73$ & $43.89$ \\
 & EA & $25.92$ & $41.37$ & $43.09$ & $50.25$ & $33.60$ & $11.91$ & $29.85$ & $22.25$ & $23.84$ & $75.50$ & $84.66$ & $39.76$ & $\mathbf{3.74}$ & $85.58$ & $63.55$ & $\mathbf{57.02}$ & $43.24$ \\
 & TOVA & $21.62$ & $39.64$ & $38.31$ & $36.90$ & $29.48$ & $9.45$ & $28.62$ & $21.68$ & $23.84$ & $67.50$ & $82.60$ & $39.04$ & $1.31$ & $55.62$ & $61.88$ & $53.41$ & $38.18$ \\
 & ManifoldKV & $28.37$ & $44.01$ & $48.07$ & $48.00$ & $36.05$ & $19.06$ & $29.86$ & $21.50$ & $23.80$ & $72.00$ & $82.50$ & $38.50$ & $1.00$ & $94.67$ & $\mathbf{64.21}$ & $51.00$ & $43.91$ \\
\rowcolor{gray!10}
 & \textbf{QUILL} & $\mathbf{29.09}$ & $\mathbf{44.11}$ & $48.89$ & $\mathbf{52.00}$ & $38.50$ & $\mathbf{21.13}$ & $\mathbf{30.11}$ & $\mathbf{22.77}$ & $\mathbf{23.99}$ & $\mathbf{76.50}$ & $\mathbf{84.84}$ & $\mathbf{39.89}$ & $2.39$ & $\mathbf{94.74}$ & $64.00$ & $54.13$ & $\mathbf{45.44}$ \\
\midrule
\multicolumn{2}{l}{\emph{Ministral-8B-Instruct-2410} } & $30.20$ & $47.98$ & $55.52$ & $62.00$ & $54.09$ & $38.26$ & $31.75$ & $24.28$ & $26.50$ & $54.50$ & $88.79$ & $42.19$ & $7.00$ & $100.00$ & $63.68$ & $59.87$ & $49.16$ \\
\midrule
\multirow{6}{*}{$25\%$}
 & KeyDiff & $29.04$ & $44.60$ & $50.90$ & $57.50$ & $48.02$ & $39.15$ & $29.63$ & $23.28$ & $26.07$ & $57.50$ & $88.01$ & $41.81$ & $4.50$ & $44.75$ & $62.20$ & $49.00$ & $43.50$ \\
 & CapKV & $\mathbf{30.39}$ & $38.89$ & $42.21$ & $48.69$ & $47.05$ & $33.16$ & $28.76$ & $22.98$ & $25.68$ & $\mathbf{59.00}$ & $86.70$ & $41.61$ & $2.00$ & $\mathbf{65.00}$ & $62.40$ & $56.48$ & $43.19$ \\
 & EA & $27.87$ & $42.85$ & $41.89$ & $55.54$ & $46.46$ & $29.29$ & $29.41$ & $22.40$ & $26.02$ & $58.50$ & $\mathbf{88.91}$ & $\mathbf{42.05}$ & $2.00$ & $28.75$ & $62.79$ & $57.38$ & $41.38$ \\
 & TOVA & $24.83$ & $34.25$ & $35.92$ & $45.90$ & $38.73$ & $25.44$ & $26.48$ & $21.70$ & $25.40$ & $54.50$ & $78.49$ & $40.78$ & $0.50$ & $30.50$ & $62.22$ & $55.93$ & $37.60$ \\
 & ManifoldKV & $28.37$ & $44.11$ & $47.87$ & $55.27$ & $45.54$ & $29.76$ & $28.21$ & $22.65$ & $25.25$ & $49.50$ & $84.60$ & $39.47$ & $2.00$ & $49.75$ & $64.14$ & $48.17$ & $41.54$ \\
\rowcolor{gray!10}
 & \textbf{QUILL} & $28.50$ & $\mathbf{45.08}$ & $\mathbf{51.47}$ & $\mathbf{59.31}$ & $\mathbf{54.90}$ & $\mathbf{40.49}$ & $\mathbf{30.77}$ & $\mathbf{23.89}$ & $\mathbf{26.20}$ & $55.50$ & $87.66$ & $41.46$ & $\mathbf{6.00}$ & $49.50$ & $\mathbf{64.78}$ & $\mathbf{57.87}$ & $\mathbf{45.21}$ \\
\cmidrule(l){2-19}
\multirow{6}{*}{$50\%$}
 & KeyDiff & $28.83$ & $\mathbf{47.00}$ & $\mathbf{54.59}$ & $60.41$ & $53.43$ & $36.50$ & $31.16$ & $\mathbf{24.19}$ & $26.11$ & $51.00$ & $88.49$ & $42.17$ & $\mathbf{7.50}$ & $\mathbf{100.00}$ & $63.40$ & $55.45$ & $48.14$ \\
 & CapKV & $29.00$ & $44.61$ & $48.00$ & $59.30$ & $53.04$ & $36.50$ & $30.54$ & $23.95$ & $\mathbf{26.54}$ & $\mathbf{60.50}$ & $88.71$ & $41.96$ & $5.00$ & $99.00$ & $63.40$ & $58.00$ & $48.00$ \\
 & EA & $29.00$ & $46.41$ & $50.90$ & $58.39$ & $52.61$ & $37.18$ & $\mathbf{31.34}$ & $23.90$ & $26.47$ & $58.50$ & $88.50$ & $\mathbf{42.23}$ & $4.00$ & $94.00$ & $63.13$ & $58.66$ & $47.83$ \\
 & TOVA & $29.00$ & $38.57$ & $43.62$ & $56.76$ & $44.70$ & $30.65$ & $28.52$ & $23.07$ & $26.08$ & $53.00$ & $86.97$ & $42.18$ & $1.50$ & $58.50$ & $62.79$ & $56.08$ & $42.62$ \\
 & ManifoldKV & $27.52$ & $\mathbf{47.00}$ & $53.68$ & $62.40$ & $\mathbf{54.58}$ & $36.75$ & $30.06$ & $23.93$ & $26.08$ & $60.00$ & $88.65$ & $41.48$ & $6.50$ & $50.00$ & $63.87$ & $53.97$ & $45.40$ \\
\rowcolor{gray!10}
 & \textbf{QUILL} & $\mathbf{29.22}$ & $46.18$ & $53.80$ & $\mathbf{63.09}$ & $53.40$ & $\mathbf{39.38}$ & $31.28$ & $24.14$ & $26.50$ & $58.50$ & $\mathbf{88.79}$ & $42.08$ & $\mathbf{7.50}$ & $\mathbf{100.00}$ & $\mathbf{64.36}$ & $\mathbf{59.45}$ & $\mathbf{49.23}$ \\
 \bottomrule
\end{tabular}
}
\caption{LongBench per-subtask scores under adaptive head allocation with AdaKV, grouped by backbone. Within each panel, the Full row is the un-evicted full-cache reference and each budget block compares eviction methods at the same keep ratio. Best eviction method per column within each budget block in $\mathbf{bold}$.}
\label{tab:lb_adakv_full}
\end{table*}

\subsection{Per-subtask breakdown on RULER}
\label{subsec:ruler-task-breakdown}

Figures~\ref{fig:ruler-tasks-niah-single}--\ref{fig:ruler-tasks-qa2} disaggregate the macro RULER results of Figure~\ref{fig:ruler-macro} into individual subtasks under a uniform per-head budget.
Correspondingly, Figures~\ref{fig:ruler-ada-tasks-niah-single}--\ref{fig:ruler-ada-tasks-qa2} detail the adaptive allocation setting from Figure~\ref{fig:ruler-macro-adakv}.
Each block presents a single subtask at both retention budgets (the $50\%$ budget in the top row, the $25\%$ budget in the bottom row) across the three backbones alongside their cross-model mean.
The full cache serves as the un-evicted reference, with all eviction methods operating under matched budget and chunking constraints.
Note that y-axis ranges are scaled per panel to highlight intra-task dynamics, precluding direct cross-panel magnitude comparisons.

Under a uniform per-head budget, QUILL's advantage concentrates on the retrieval-heavy subtasks that fundamentally motivate KV compression.
On single-needle and multi-query retrieval tasks (NIAH Single~1--2, MultiValue, and MultiQuery), QUILL retains at least $98.8\%$ of full-cache accuracy even at the aggressive $25\%$ budget, outperforming eviction baselines across all context lengths.
The margins widen most where eviction is most challenging: on NIAH MultiKey~2, QUILL achieves $52.5$ versus $44.4$ for the best baseline at the $25\%$ budget, and $95.7$ versus $87.8$ at the $50\%$ budget.
This performance remains within $1\%$ of the full cache, whereas every baseline degrades by at least eight points.
This pattern extends to the QA subtasks, where QUILL leads the strongest baseline by $+5.6$ points on QA-1 and $+2.2$ points on QA-2 at the $25\%$ budget.

Crucially, QUILL is the only method that avoids catastrophic per-subtask failure. Considering the worst-case performance across backbones and context lengths at the $25\%$ budget, QUILL never falls below $83$ on NIAH Single~1--2, MultiValue, and MultiQuery. In contrast, on these same subtasks, ExpectedAttention collapses to single digits and TOVA to the low teens, while KeyDiff drops to $23$ on NIAH Single~2 and CapKV to $77$ on MultiValue.
This disparity underscores the necessity of per-subtask evaluation: a method may appear competitive in aggregate while failing entirely on specific retrieval patterns.

The residual performance gap relative to the full cache under a uniform budget is not distributed evenly; rather, it is concentrated almost entirely in NIAH MultiKey~3.
Here, every method collapses at the $25\%$ budget ($11.3$ for QUILL versus $86.4$ for the full cache) and fails to fully recover at the $50\%$ budget ($33.8$).
Adaptive head allocation effectively resolves this bottleneck. Combined with AdaKV, QUILL's performance on MultiKey~3 surges to $66.1$ at the $25\%$ budget and $84.5$ at the $50\%$ budget---the latter operating within $2.2$ points of the full cache---surpassing the strongest baseline by $+13.4$ and $+5.5$ points, respectively.
MultiKey~2 improves from $52.5$ to $92.0$ at the $25\%$ budget. Furthermore, on NIAH Single~3---the sole retrieval subtask where a baseline maintained a clear advantage under uniform allocation---QUILL improves from $87.3$ to $97.4$, narrowing KeyDiff's lead from $9.8$ to a marginal $2.0$ points. Similar gains are observed in QA subtasks: at the $25\%$ budget, QA-1 improves from $54.9$ to $68.9$, and QA-2 from $48.1$ to $54.2$, thereby extending the lead over the best baseline to $+8.4$ and $+5.7$ points.
Ultimately, multi-key retrieval exposes the fundamental limitations of a uniform per-head budget, demonstrating the efficacy of QUILL's per-head scoring once dynamically allocated.

Two subtasks warrant explicit caveats.
On Common Words Extraction, the full cache itself degrades sharply with extended context on Llama-3.2-3B-Instruct (dropping from $84.5$ at $4$K to $0.1$ beyond $32$K).
Consequently, the ratios above $100\%$ achieved by several compressed methods reflect inherent backbone degeneration on this specific subtask rather than a genuine benefit of eviction. On Frequent Words Extraction, all methods perform comparably, with ExpectedAttention holding a marginal advantage at $64$K under a uniform budget. Alongside NIAH Single~3, these constitute the only subtasks where any baseline outperforms QUILL by a nontrivial margin; notably, adaptive allocation either neutralizes or entirely reverses these anomalies.

\subsection{Robustness Across Backbones}
\label{app:worst_case}
 
Section~\ref{sec:experiments} describes QUILL as the only method that avoids a collapse on any backbone, and this appendix states that claim in a form that can be checked. The absolute macro-averages of Tables~\ref{tab:lb_avg} and~\ref{tab:lb_adakv_avg} are not comparable across backbones, because the un-evicted references differ by more than eleven points, so a method can lead on one backbone and trail on another for reasons that have nothing to do with robustness. The quantity that measures robustness is the fraction of its own full-cache accuracy that a method retains, and the quantity that measures the absence of a failure mode is the worst such fraction over the backbones. We therefore define the retention of a method on a backbone as its macro-average divided by the un-evicted macro-average of that backbone, and we report the minimum and the mean of the retention over the three backbones. Table~\ref{tab:worst-case} reports both.
\begin{table}
\centering
\setlength{\tabcolsep}{3.5pt}
\renewcommand{\arraystretch}{1.05}
\begin{tabular}{lcccc}
\toprule
& \multicolumn{2}{c}{\textbf{Uniform Budget}} & \multicolumn{2}{c}{\textbf{With AdaKV}} \\
\cmidrule(lr){2-3} \cmidrule(lr){4-5}
\textbf{Method} & $25\%$ & $50\%$ & $25\%$ & $50\%$ \\
\midrule
\multicolumn{5}{l}{\textit{Worst-Case Retention Across Backbones} ($\uparrow$)} \\
KeyDiff    & $63.8$ & $82.9$ & $78.0$ & $92.1$ \\
CapKV      & $86.6$ & $96.2$ & $87.9$ & $97.3$ \\
EA         & $82.6$ & $94.9$ & $83.6$ & $95.8$ \\
TOVA       & $79.8$ & $91.1$ & $76.3$ & $84.6$ \\
ManifoldKV & $83.6$ & $94.0$ & $84.5$ & $92.4$ \\
\rowcolor{gray!10}
\textbf{QUILL} & $\mathbf{92.1}$ & $\mathbf{98.5}$ & $\mathbf{92.0}$ & $\mathbf{100.1}$ \\
\addlinespace
\midrule
\multicolumn{5}{l}{\textit{Mean Retention Across Backbones} ($\uparrow$)} \\
KeyDiff    & $83.0$ & $93.1$ & $88.9$ & $97.9$ \\
CapKV      & $88.0$ & $96.7$ & $90.0$ & $98.1$ \\
EA         & $84.4$ & $96.1$ & $85.1$ & $97.4$ \\
TOVA       & $82.6$ & $93.4$ & $77.7$ & $87.1$ \\
ManifoldKV & $85.7$ & $95.6$ & $88.6$ & $96.8$ \\
\rowcolor{gray!10}
\textbf{QUILL} & $\mathbf{93.6}$ & $\mathbf{99.3}$ & $\mathbf{96.0}$ & $\mathbf{100.6}$ \\
\bottomrule
\end{tabular}
\caption{Retention of full-cache LongBench accuracy (\%), derived by dividing each macro-average by the un-evicted macro-average of the same backbone. Top block reports the worst case (minimum) across the three backbones; bottom block reports the mean. Best per column in \textbf{bold}.}
\label{tab:worst-case}
\end{table}

\subsection{RULER Macro Accuracy in Numeric Form}
\label{app:ruler_tables}

Section~\ref{subsec:ruler} reports the RULER results as curves, and the strongest
claims of the paper are stated as numbers inside its prose. We repeat those
results in tabular form here, so that every quantity quoted in the main text can
be located and the retention percentages can be recomputed by the reader.
Tables~\ref{tab:ruler-uniform} and~\ref{tab:ruler-adakv} report the
macro-average over the $13$ subtasks at each context length under the uniform
per-head budget and adaptive head allocation, respectively.

\begin{table}[t]
\centering
\scriptsize
\setlength{\tabcolsep}{2.8pt}
\renewcommand{\arraystretch}{0.92}
\setlength{\aboverulesep}{0.25ex}
\setlength{\belowrulesep}{0.35ex}
\setlength{\abovecaptionskip}{3pt}
\setlength{\belowcaptionskip}{0pt}
\begin{tabular}{llcccccc}
\toprule
Bud. & Method & $4$K & $8$K & $16$K & $32$K & $64$K & Mean \\
\midrule
\multicolumn{8}{l}{\emph{Llama-3.2-3B-Instruct}} \\
& Full cache & 93.3 & 86.4 & 84.6 & 79.9 & 73.2 & 83.5 \\
\multirow{6}{*}{$25\%$} & KeyDiff & \underline{85.7} & \underline{71.9} & \textbf{70.5} & \textbf{67.2} & \textbf{64.2} & \underline{71.9} \\
 & CapKV & \underline{85.7} & 69.7 & 66.3 & 61.4 & 55.4 & 67.7 \\
 & EA & 71.5 & 49.9 & 48.3 & 38.0 & 33.8 & 48.3 \\
 & TOVA & 74.3 & 54.0 & 48.9 & 44.5 & 38.7 & 52.1 \\
 & ManifoldKV & 83.8 & 68.2 & 62.6 & 51.5 & 41.5 & 61.5 \\
\rowcolor{gray!10}
 & QUILL & \textbf{89.2} & \textbf{74.1} & \underline{70.1} & \underline{66.6} & \underline{63.4} & \textbf{72.7} \\
\cmidrule(lr){1-8}
\multirow{6}{*}{$50\%$} & KeyDiff & \underline{90.7} & 78.5 & \underline{76.5} & \underline{74.1} & \underline{69.2} & \underline{77.8} \\
 & CapKV & 90.6 & \underline{79.9} & \underline{76.5} & 73.8 & 67.3 & 77.6 \\
 & EA & 88.1 & 70.8 & 66.9 & 59.4 & 53.7 & 67.8 \\
 & TOVA & 86.6 & 69.3 & 66.8 & 62.9 & 55.8 & 68.3 \\
 & ManifoldKV & 89.9 & 79.0 & 75.7 & 71.9 & 65.0 & 76.3 \\
\rowcolor{gray!10}
 & QUILL & \textbf{93.5} & \textbf{83.5} & \textbf{80.1} & \textbf{76.6} & \textbf{71.5} & \textbf{81.1} \\
\midrule
\multicolumn{8}{l}{\emph{Qwen3-4B-Instruct-2507}} \\
& Full cache & 94.3 & 93.2 & 93.5 & 91.7 & 88.1 & 92.1 \\
\multirow{6}{*}{$25\%$} & KeyDiff & 82.3 & 69.9 & 62.7 & 57.9 & 44.2 & 63.4 \\
 & CapKV & 81.4 & 73.8 & \underline{71.9} & 68.0 & \underline{65.6} & 72.1 \\
 & EA & 59.9 & 46.3 & 46.3 & 39.8 & 33.3 & 45.1 \\
 & TOVA & 65.9 & 47.2 & 45.3 & 39.5 & 39.5 & 47.5 \\
 & ManifoldKV & \underline{83.9} & \underline{74.2} & 69.1 & \underline{69.4} & 65.1 & \underline{72.3} \\
\rowcolor{gray!10}
 & QUILL & \textbf{87.1} & \textbf{80.1} & \textbf{75.6} & \textbf{73.1} & \textbf{67.0} & \textbf{76.6} \\
\cmidrule(lr){1-8}
\multirow{6}{*}{$50\%$} & KeyDiff & \textbf{87.2} & 85.1 & 78.8 & 78.0 & 66.7 & 79.2 \\
 & CapKV & \underline{87.0} & 86.6 & \underline{83.7} & 79.0 & 75.7 & 82.4 \\
 & EA & 78.9 & 65.3 & 72.7 & 53.6 & 49.4 & 64.0 \\
 & TOVA & 82.6 & 57.9 & 61.9 & 52.7 & 57.3 & 62.5 \\
 & ManifoldKV & 86.6 & \underline{88.0} & 83.1 & \underline{81.0} & \underline{76.9} & \underline{83.1} \\
\rowcolor{gray!10}
 & QUILL & \underline{87.0} & \textbf{90.1} & \textbf{87.0} & \textbf{85.2} & \textbf{81.3} & \textbf{86.1} \\
\midrule
\multicolumn{8}{l}{\emph{Ministral-8B-Instruct-2410}} \\
& Full cache & 96.1 & 94.0 & 92.3 & 85.1 & 73.5 & 88.2 \\
\multirow{6}{*}{$25\%$} & KeyDiff & 85.8 & 79.5 & \underline{73.2} & \underline{69.8} & \underline{57.7} & \underline{73.2} \\
 & CapKV & 84.9 & 76.3 & 68.7 & 62.6 & 49.7 & 68.4 \\
 & EA & 63.8 & 46.1 & 37.5 & 27.5 & 19.3 & 38.8 \\
 & TOVA & 64.6 & 52.0 & 46.2 & 38.8 & 28.4 & 46.0 \\
 & ManifoldKV & \underline{86.2} & \textbf{81.8} & 72.9 & 65.5 & 49.4 & 71.1 \\
\rowcolor{gray!10}
 & QUILL & \textbf{87.2} & \underline{81.0} & \textbf{73.7} & \textbf{70.2} & \textbf{59.4} & \textbf{74.3} \\
\cmidrule(lr){1-8}
\multirow{6}{*}{$50\%$} & KeyDiff & 88.2 & 86.8 & 81.2 & 73.8 & 61.2 & 78.2 \\
 & CapKV & 88.2 & 87.8 & \underline{81.9} & \underline{75.8} & 63.4 & 79.4 \\
 & EA & 78.2 & 62.0 & 56.9 & 43.8 & 31.7 & 54.5 \\
 & TOVA & 80.6 & 64.4 & 59.8 & 51.0 & 39.3 & 59.0 \\
 & ManifoldKV & \underline{88.9} & \underline{89.6} & 81.8 & 73.2 & \underline{65.4} & \underline{79.8} \\
\rowcolor{gray!10}
 & QUILL & \textbf{90.3} & \textbf{91.5} & \textbf{86.7} & \textbf{81.1} & \textbf{68.4} & \textbf{83.6} \\
\midrule
\multicolumn{8}{l}{\emph{Average over backbones}} \\
& Full cache & 94.6 & 91.2 & 90.1 & 85.6 & 78.3 & 87.9 \\
\multirow{6}{*}{$25\%$} & KeyDiff & \underline{84.6} & 73.8 & 68.8 & \underline{64.9} & 55.4 & \underline{69.5} \\
 & CapKV & 84.0 & 73.2 & \underline{69.0} & 64.0 & \underline{56.9} & 69.4 \\
 & EA & 65.1 & 47.4 & 44.0 & 35.1 & 28.8 & 44.1 \\
 & TOVA & 68.3 & 51.1 & 46.8 & 40.9 & 35.5 & 48.5 \\
 & ManifoldKV & \underline{84.6} & \underline{74.7} & 68.2 & 62.1 & 52.0 & 68.3 \\
\rowcolor{gray!10}
 & QUILL & \textbf{87.8} & \textbf{78.4} & \textbf{73.1} & \textbf{70.0} & \textbf{63.3} & \textbf{74.5} \\
\cmidrule(lr){1-8}
\multirow{6}{*}{$50\%$} & KeyDiff & \underline{88.7} & 83.5 & 78.8 & 75.3 & 65.7 & 78.4 \\
 & CapKV & 88.6 & 84.8 & \underline{80.7} & \underline{76.2} & 68.8 & \underline{79.8} \\
 & EA & 81.7 & 66.0 & 65.5 & 52.3 & 44.9 & 62.1 \\
 & TOVA & 83.3 & 63.8 & 62.8 & 55.5 & 50.8 & 63.3 \\
 & ManifoldKV & 88.5 & \underline{85.6} & 80.2 & 75.4 & \underline{69.1} & 79.7 \\
\rowcolor{gray!10}
 & QUILL & \textbf{90.3} & \textbf{88.4} & \textbf{84.6} & \textbf{81.0} & \textbf{73.7} & \textbf{83.6} \\
\addlinespace[2pt]
\multicolumn{2}{l}{\emph{64K QUILL lead}} & \multicolumn{3}{c}{25\%: $+6.3$} & \multicolumn{3}{c}{50\%: $+4.7$} \\
\multicolumn{2}{l}{\emph{50\% ret. (L/Q/M)}} & \multicolumn{6}{c}{97.1\% / 93.4\% / 94.8\%} \\
\bottomrule
\end{tabular}
\caption{RULER macro-average over the $13$ subtasks against context length under a uniform per-head budget, giving the numeric form of Figure~\ref{fig:ruler-macro}. The final block averages over backbones; the Mean column averages over the five context lengths. Best and second-best compressed-cache results within each backbone and budget are shown in bold and underlined, respectively.}
\label{tab:ruler-uniform}
\end{table}

\begin{table}[p]
\centering
\scriptsize
\setlength{\tabcolsep}{2.8pt}
\renewcommand{\arraystretch}{0.92}
\setlength{\aboverulesep}{0.25ex}
\setlength{\belowrulesep}{0.35ex}
\setlength{\abovecaptionskip}{3pt}
\setlength{\belowcaptionskip}{0pt}
\begin{tabular}{llcccccc}
\toprule
Bud. & Method & $4$K & $8$K & $16$K & $32$K & $64$K & Mean \\
\midrule
\multicolumn{8}{l}{\emph{Llama-3.2-3B-Instruct}} \\
& Full cache & 93.3 & 86.4 & 84.6 & 79.9 & 73.2 & 83.5 \\
\multirow{6}{*}{$25\%$} & KeyDiff & 88.9 & \underline{76.2} & \underline{72.6} & \underline{68.8} & \underline{62.9} & \underline{73.9} \\
 & CapKV & 85.7 & 70.4 & 67.6 & 62.5 & 56.5 & 68.5 \\
 & EA & 76.2 & 54.6 & 51.4 & 42.8 & 38.4 & 52.7 \\
 & TOVA & 62.9 & 36.8 & 30.0 & 28.2 & 27.6 & 37.1 \\
 & ManifoldKV & \underline{89.5} & 72.6 & 64.4 & 51.0 & 38.6 & 63.2 \\
\rowcolor{gray!10}
 & QUILL & \textbf{93.3} & \textbf{84.1} & \textbf{77.0} & \textbf{72.1} & \textbf{66.4} & \textbf{78.6} \\
\cmidrule(lr){1-8}
\multirow{6}{*}{$50\%$} & KeyDiff & \underline{93.2} & \underline{84.9} & 79.9 & \underline{75.5} & \underline{69.1} & \underline{80.5} \\
 & CapKV & 90.3 & 80.1 & 76.8 & 74.6 & 68.9 & 78.1 \\
 & EA & 90.5 & 73.9 & 68.7 & 63.1 & 59.2 & 71.1 \\
 & TOVA & 83.2 & 58.9 & 56.7 & 53.3 & 44.4 & 59.3 \\
 & ManifoldKV & 92.3 & 84.5 & \underline{80.0} & 72.9 & 66.7 & 79.3 \\
\rowcolor{gray!10}
 & QUILL & \textbf{93.6} & \textbf{86.1} & \textbf{83.3} & \textbf{78.1} & \textbf{72.1} & \textbf{82.6} \\
\midrule
\multicolumn{8}{l}{\emph{Qwen3-4B-Instruct-2507}} \\
& Full cache & 94.3 & 93.2 & 93.5 & 91.7 & 88.1 & 92.1 \\
\multirow{6}{*}{$25\%$} & KeyDiff & 85.9 & 83.5 & 77.8 & 77.6 & 67.5 & 78.4 \\
 & CapKV & 81.7 & 74.6 & 72.7 & 67.8 & 65.3 & 72.4 \\
 & EA & 62.6 & 47.8 & 49.0 & 41.5 & 38.5 & 47.9 \\
 & TOVA & 59.5 & 38.8 & 33.2 & 33.3 & 32.6 & 39.5 \\
 & ManifoldKV & \underline{90.4} & \underline{90.2} & \underline{88.7} & \textbf{88.2} & \textbf{83.6} & \underline{88.2} \\
\rowcolor{gray!10}
 & QUILL & \textbf{94.0} & \textbf{92.8} & \textbf{89.3} & \underline{85.4} & \underline{81.7} & \textbf{88.6} \\
\cmidrule(lr){1-8}
\multirow{6}{*}{$50\%$} & KeyDiff & 93.8 & 92.1 & 89.0 & 88.3 & 82.7 & 89.2 \\
 & CapKV & 88.8 & 87.0 & 84.8 & 80.2 & 77.9 & 83.7 \\
 & EA & 93.6 & 74.4 & 83.9 & 75.1 & 73.4 & 80.1 \\
 & TOVA & 89.9 & 54.1 & 54.7 & 46.4 & 46.4 & 58.3 \\
 & ManifoldKV & \underline{93.9} & \underline{92.7} & \underline{93.0} & \textbf{91.9} & \textbf{89.5} & \textbf{92.2} \\
\rowcolor{gray!10}
 & QUILL & \textbf{94.4} & \textbf{93.6} & \textbf{93.4} & \underline{90.5} & \underline{88.4} & \underline{92.1} \\
\midrule
\multicolumn{8}{l}{\emph{Ministral-8B-Instruct-2410}} \\
& Full cache & 96.1 & 94.0 & 92.3 & 85.1 & 73.5 & 88.2 \\
\multirow{6}{*}{$25\%$} & KeyDiff & 87.3 & 85.8 & 78.7 & \underline{76.1} & \underline{59.1} & \underline{77.4} \\
 & CapKV & 85.1 & 74.9 & 67.2 & 63.1 & 52.7 & 68.6 \\
 & EA & 73.2 & 55.1 & 48.6 & 37.4 & 28.0 & 48.5 \\
 & TOVA & 58.8 & 43.0 & 33.2 & 29.3 & 21.0 & 37.1 \\
 & ManifoldKV & \underline{90.3} & \underline{88.9} & \underline{81.4} & 67.2 & 55.7 & 76.7 \\
\rowcolor{gray!10}
 & QUILL & \textbf{95.6} & \textbf{93.0} & \textbf{90.3} & \textbf{85.1} & \textbf{72.2} & \textbf{87.2} \\
\cmidrule(lr){1-8}
\multirow{6}{*}{$50\%$} & KeyDiff & 92.5 & \textbf{93.1} & 88.6 & \underline{83.9} & 68.1 & 85.2 \\
 & CapKV & 92.7 & 87.6 & 80.0 & 77.7 & 66.9 & 81.0 \\
 & EA & 95.0 & 77.2 & 78.3 & 73.0 & 46.6 & 74.0 \\
 & TOVA & 78.3 & 55.1 & 45.1 & 39.3 & 27.0 & 49.0 \\
 & ManifoldKV & \underline{95.2} & 92.5 & \underline{89.7} & 79.9 & \underline{69.5} & \underline{85.3} \\
\rowcolor{gray!10}
 & QUILL & \textbf{96.0} & \underline{93.0} & \textbf{92.1} & \textbf{86.9} & \textbf{74.7} & \textbf{88.6} \\
\midrule
\multicolumn{8}{l}{\emph{Average over backbones}} \\
& Full cache & 94.6 & 91.2 & 90.1 & 85.6 & 78.3 & 87.9 \\
\multirow{6}{*}{$25\%$} & KeyDiff & 87.4 & 81.8 & 76.4 & \underline{74.2} & \underline{63.2} & \underline{76.6} \\
 & CapKV & 84.2 & 73.3 & 69.2 & 64.5 & 58.2 & 69.8 \\
 & EA & 70.7 & 52.5 & 49.7 & 40.6 & 35.0 & 49.7 \\
 & TOVA & 60.4 & 39.5 & 32.1 & 30.3 & 27.1 & 37.9 \\
 & ManifoldKV & \underline{90.1} & \underline{83.9} & \underline{78.2} & 68.8 & 59.3 & 76.1 \\
\rowcolor{gray!10}
 & QUILL & \textbf{94.3} & \textbf{90.0} & \textbf{85.5} & \textbf{80.9} & \textbf{73.4} & \textbf{84.8} \\
\cmidrule(lr){1-8}
\multirow{6}{*}{$50\%$} & KeyDiff & 93.2 & \underline{90.0} & 85.9 & \underline{82.6} & 73.3 & 85.0 \\
 & CapKV & 90.6 & 84.9 & 80.5 & 77.5 & 71.3 & 81.0 \\
 & EA & 93.0 & 75.2 & 77.0 & 70.4 & 59.7 & 75.1 \\
 & TOVA & 83.8 & 56.0 & 52.2 & 46.4 & 39.3 & 55.5 \\
 & ManifoldKV & \underline{93.8} & 89.9 & \underline{87.6} & 81.6 & \underline{75.2} & \underline{85.6} \\
\rowcolor{gray!10}
 & QUILL & \textbf{94.7} & \textbf{90.9} & \textbf{89.6} & \textbf{85.2} & \textbf{78.4} & \textbf{87.8} \\
\addlinespace[2pt]
\multicolumn{2}{l}{\emph{50\% ret. (L/Q/M)}} & \multicolumn{6}{c}{99.0\% / 99.9\% / 100.4\%} \\
\bottomrule
\end{tabular}
\caption{RULER macro-average over the $13$ subtasks against context length under adaptive head allocation with AdaKV, giving the numeric form of Figure~\ref{fig:ruler-macro-adakv}. The final block averages over backbones; the Mean column averages over the five context lengths. Best and second-best compressed-cache results within each backbone and budget are shown in bold and underlined, respectively.}
\label{tab:ruler-adakv}
\end{table}

\subsection{AIME-25: Numeric Results and Statistical Resolution}
\label{app:aime_tables}

This appendix presents the complete numeric evaluation underlying Figure~\ref{fig:aime} and delineates the statistical resolution at which these results can be meaningfully interpreted. For problem $i \in \{1, \dots, 30\}$ and decoding seed $r \in \{1, \dots, 4\}$, let $Y_{ir} \in \{0,1\}$ denote the binary correctness indicator of the extracted boxed answer. We report two complementary metrics:
\begin{equation}
\begin{aligned}
  \operatorname{Mean@4} &= \frac{1}{30}\sum_{i=1}^{30}\frac{1}{4}\sum_{r=1}^{4}Y_{ir}, \\
  \operatorname{Pass@4} &= \frac{1}{30}\sum_{i=1}^{30} \mathbf{1}\!\left\{\max_{r} Y_{ir}=1\right\}.
\end{aligned}
\label{eq:aime_metrics}
\end{equation}
$\operatorname{Mean@4}$ measures average single-sample accuracy across the four decoding seeds, whereas $\operatorname{Pass@4}$ quantifies the proportion of problems solved at least once across the four attempts.

\paragraph{Evaluation Protocol.}
We evaluate all $30$ problems from AIME-25 across four decoding seeds under absolute KV-cache budgets $B \in \{512, 1024, 2048, 4096\}$ retained tokens. Full attention operates without eviction. All runs enforce a maximum sequence and generation length of $32768$ tokens with a streaming chunk size of $2048$. Following standard sampling protocols for each reasoning backbone, Qwen3-4B-Instruct-2507 uses temperature $0.6$ with top-$p=0.9$, while Phi-4-mini-reasoning uses temperature $0.8$ with top-$p=0.95$. A solution is deemed correct if and only if the standard AIME extraction pipeline recovers a boxed answer matching the reference solution. Table~\ref{tab:aime_numeric} summarizes the benchmark performance.

\begin{table*}[t]
\centering
\small
\setlength{\tabcolsep}{6pt}
\renewcommand{\arraystretch}{1.08}
\begin{tabular}{llcccc}
\toprule
Model & Method & $B=512$ & $B=1024$ & $B=2048$ & $B=4096$ \\
\midrule
\multicolumn{6}{l}{\emph{Qwen3-4B-Instruct-2507}} \\
  & Full attention & \multicolumn{4}{c}{$41.67\,/\,66.67$} \\
  \cmidrule(lr){3-6}
  & \textbf{QUILL} & \textbf{33.33}\,/\,\textbf{40.00}
    & 35.00\,/\,\textbf{53.33}
    & \textbf{40.00}\,/\,\textbf{60.00}
    & \textbf{45.00}\,/\,\textbf{63.33} \\
  & CapKV & 26.67\,/\,36.67 & \textbf{36.67}\,/\,46.67
    & 38.33\,/\,56.67 & 41.67\,/\,60.00 \\
  & ManifoldKV & 26.67\,/\,36.67 & 31.67\,/\,36.67
    & 38.33\,/\,53.33 & 42.50\,/\,56.67 \\
  & ExpectedAttention & 16.67\,/\,26.67 & 25.83\,/\,33.33
    & 32.50\,/\,50.00 & 40.83\,/\,60.00 \\
  & KeyDiff & 9.17\,/\,20.00 & 14.17\,/\,30.00
    & 15.83\,/\,36.67 & 20.83\,/\,36.67 \\
  & TOVA & 4.17\,/\,6.67 & 5.83\,/\,13.33
    & 15.83\,/\,23.33 & 15.83\,/\,23.33 \\
\midrule
\multicolumn{6}{l}{\emph{Phi-4-mini-reasoning}} \\
  & Full attention & \multicolumn{4}{c}{$26.67\,/\,40.00$} \\
  \cmidrule(lr){3-6}
  & \textbf{QUILL} & \textbf{3.33}\,/\,\textbf{6.67}
    & \textbf{5.83}\,/\,\textbf{13.33}
    & \textbf{15.83}\,/\,\textbf{30.00}
    & \textbf{25.83}\,/\,\textbf{33.33} \\
  & CapKV & 0.00\,/\,0.00 & 0.00\,/\,0.00
    & 2.50\,/\,3.33 & 3.33\,/\,3.33 \\
  & ManifoldKV & 0.00\,/\,0.00 & 1.67\,/\,3.33
    & 12.50\,/\,23.33 & 21.67\,/\,30.00 \\
  & ExpectedAttention & 0.00\,/\,0.00 & 0.00\,/\,0.00
    & 0.83\,/\,3.33 & 2.50\,/\,3.33 \\
  & KeyDiff & 0.00\,/\,0.00 & 1.67\,/\,3.33
    & 2.50\,/\,3.33 & 3.33\,/\,3.33 \\
  & TOVA & 0.00\,/\,0.00 & 0.00\,/\,0.00
    & 3.33\,/\,3.33 & 3.33\,/\,3.33 \\
\bottomrule
\end{tabular}
\caption{AIME-25 accuracy metrics under absolute KV-cache budgets $B$. Values are formatted as $\operatorname{Mean@4} / \operatorname{Pass@4}$ in percentage points over $30$ problems and four decoding seeds. Full attention is budget-independent and reported once. Bold figures indicate top performance among cache-eviction methods for each model, budget, and metric. Note that incremental steps of $0.83$ in $\operatorname{Mean@4}$ and $3.33$ in $\operatorname{Pass@4}$ correspond to a single discrete outcome change and should not be interpreted as statistically resolved rankings.}
\label{tab:aime_numeric}
\end{table*}

\paragraph{Statistical Resolution.}
While multi-seed decoding mitigates generation variance, it does not expand the underlying item set. The $\operatorname{Mean@4}$ estimator aggregates $120$ binary evaluation outcomes, resulting in discrete quantization steps of $1/120 \approx 0.83$ percentage points. Similarly, $\operatorname{Pass@4}$ operates over $30$ problem-level outcomes, advancing in steps of $1/30 \approx 3.33$ points. These increments reflect the intrinsic granularity of the estimator rather than confidence bounds; item-level sampling uncertainty is substantially wider. For instance, the binomial standard error for $\operatorname{Pass@4}$ is $\sqrt{p(1-p)/30}$, reaching up to $9.13$ percentage points at $p=0.5$. Furthermore, because multiple decoding trials for a given problem share task difficulty, treating all $120$ trials as independent observations would systematically underestimate variance. Consequently, AIME-25 serves to identify macro-level failure modes and global trends rather than to establish statistical significance for single-item differences.

\paragraph{Performance Trends.}
On Qwen3-4B-Instruct-2507, QUILL achieves the highest $\operatorname{Pass@4}$ across all cache budgets among eviction baselines. The margin over the second-best eviction rule corresponds to one problem at $B \in \{512, 2048, 4096\}$ and two problems at $B=1024$. While individual single-item gaps fall within sampling noise, the key result lies in the sustained superiority across budgets, where QUILL exhibits monotonic scaling from $33.33 / 40.00$ to $45.00 / 63.33$ ($\operatorname{Mean@4} / \operatorname{Pass@4}$). At $B=4096$, QUILL's $\operatorname{Pass@4}$ reaches within one problem of full attention. Although its $\operatorname{Mean@4}$ exceeds full attention by $3.33$ points, this corresponds to just four additional correct draws out of $120$ and should not be construed as evidence that eviction improves full-attention capabilities.

Evaluation on Phi-4-mini-reasoning reveals a far more pronounced performance separation. Baselines such as CapKV, ExpectedAttention, KeyDiff, and TOVA collapse severely, remaining at or below $3.33$ $\operatorname{Pass@4}$ across all budgets (solving at most a single problem). ManifoldKV partially recovers at larger budgets ($23.33$ and $30.00$ $\operatorname{Pass@4}$), whereas QUILL consistently leads at $30.00$ and $33.33$. At $B=4096$, QUILL closely matches full attention in $\operatorname{Mean@4}$ ($25.83$ vs. $26.67$), despite a $6.67$-point deficit in $\operatorname{Pass@4}$. These observations demonstrate that QUILL robustly preserves extended chain-of-thought reasoning across diverse architectures, successfully preventing the catastrophic degradation observed in alternative eviction mechanisms.

\paragraph{Error Analysis of Baseline Collapse.}
The severe performance degradation observed in the alternative baselines is primarily driven by structural reasoning collapse rather than localized calculation errors. By prematurely evicting tokens that are critical to the extended chain-of-thought, these methods strip the model of its logical context. Consequently, the model loses its reasoning trajectory and begins to "wander," engaging in circular or repetitive reasoning. This degenerative loop frequently causes the model to exhaust the $32768$ maximum token limit without ever converging on a final boxed answer. In contrast, QUILL avoids this failure mode by reliably identifying and preserving the crucial reasoning tokens required to maintain logical coherence throughout long-horizon tasks.

\subsection{GPQA}
\label{app:gpqa}

While AIME-25 effectively isolates the primary property of interest---whether eviction preserves a reasoning state built during an extended generation---its evaluation scope is limited to only $30$ items from a single domain. To robustly validate our findings, we extend the decoding-heavy evaluation to the \emph{GPQA Diamond} split~\citep{rein2023gpqa}. This split comprises $198$ graduate-level multiple-choice questions across biology, chemistry, and physics, rigorously curated for high agreement among domain experts and low accuracy among non-experts with web access.

GPQA strengthens the evaluation paradigm in three complementary dimensions. First, its $198$ questions provide over six times the resolution of AIME-25: a single additional correct answer shifts the aggregate accuracy by merely $0.51$ percentage points, compared to a volatile $3.33$ points on AIME-25. Second, spanning three distinct scientific domains mitigates the risk of a compression method being favored by the reasoning style of any single discipline. Third, its four-option format renders extraction substantially less fragile than free-form numeric answering. Degenerate decodes therefore converge toward a $25\%$ random-guessing level rather than absolute zero. Consequently, Table~\ref{tab:gpqa} explicitly incorporates this chance level as the definitive performance floor against which all results must be contextualized.

The eviction protocol remains strictly aligned with the AIME-25 setup: prompts are brief, eviction operates exclusively on the generated reasoning trace, and one eviction step is applied per $2048$-token chunk of generation. We sweep identical absolute cache budgets, ranging from $512$ to $4096$ retained tokens. Unlike AIME-25, the $198$-question volume provides sufficient statistical resolution from a single decode per item; thus, we report Pass@$1$ rather than averaging across four sampled generations. Because the aggregate dataset does not retain per-question correctness vectors, reconstructing paired question-level bootstrap intervals is unfeasible; the ensuing comparisons are therefore inherently descriptive.

For Qwen3-4B-Instruct-2507, QUILL emerges as the strongest compressed-cache method from $512$ through $2048$ tokens, achieving $59.60\%$ at the $2048$ budget versus $57.07\%$ for the full cache. At the $4096$ budget, QUILL, CapKV, and TOVA converge to a tie at $59.09\%$. The advantages are even more pronounced for Phi-4-mini-reasoning, where QUILL is superior at every budget, peaking at $53.03\%$ at $2048$---closely tracking the $52.02\%$ full-cache reference. Crucially, the chance row is substantive rather than purely decorative: at the two most aggressive compression budgets, both EA and TOVA collapse below random chance on Phi-4-mini-reasoning, whereas QUILL decisively maintains performance at $39.39\%$ and $46.97\%$, respectively.

\begin{table}[t]
\centering
\footnotesize
\setlength{\tabcolsep}{3pt}
\renewcommand{\arraystretch}{1.02}
\begin{tabular}{@{}lcccc@{}}
\toprule
Method & $512$ & $1024$ & $2048$ & $4096$ \\
\midrule
\multicolumn{5}{l}{\emph{Qwen3-4B-Instruct-2507}} \\
Chance level & \multicolumn{4}{c}{$25.00$} \\
Full cache & \multicolumn{4}{c}{$57.07$} \\
KeyDiff & $38.89$ & $53.54$ & \underline{$56.57$} & $57.58$ \\
CapKV & \underline{$51.01$} & \underline{$56.06$} & \underline{$56.57$} & \textbf{$59.09$} \\
EA & $43.43$ & $44.95$ & $53.03$ & \underline{$58.08$} \\
TOVA & $44.44$ & $46.97$ & $55.05$ & \textbf{$59.09$} \\
ManifoldKV & $47.47$ & $53.03$ & $55.56$ & $57.07$ \\
\rowcolor{gray!10}
QUILL & \textbf{$53.03$} & \textbf{$58.59$} & \textbf{$59.60$} & \textbf{$59.09$} \\
\midrule
\multicolumn{5}{l}{\emph{Phi-4-mini-reasoning}} \\
Chance level & \multicolumn{4}{c}{$25.00$} \\
Full cache & \multicolumn{4}{c}{$52.02$} \\
KeyDiff & $31.31$ & $43.94$ & $48.99$ & $51.52$ \\
CapKV & \underline{$36.87$} & \underline{$44.95$} & \underline{$50.51$} & \underline{$52.02$} \\
EA & $14.65$ & $22.22$ & $35.35$ & $47.98$ \\
TOVA & $16.16$ & $23.23$ & $36.36$ & $49.49$ \\
ManifoldKV & $35.86$ & $43.43$ & $45.96$ & $47.47$ \\
\rowcolor{gray!10}
QUILL & \textbf{$39.39$} & \textbf{$46.97$} & \textbf{$53.03$} & \textbf{$52.53$} \\
\bottomrule
\end{tabular}
\caption{Pass@$1$ accuracy (\%) on the $198$-question GPQA Diamond split under KV-cache eviction with absolute budgets of $512$--$4096$ retained tokens. Chance is $25\%$ because each question has four options. Among compressed-cache methods, the best result at each budget is bold and the second-best is underlined; ties receive the same formatting.}
\label{tab:gpqa}
\end{table}

\subsection{Comparison with a Learned Retention Score}
\label{app:trimkv}

TrimKV~\citep{bui2025cache} scores a pair by a learned retention gate rather than by atypicality. A lightweight gate predicts, at the moment a token is created, a scalar retention score that decays as decoding proceeds, and the gate is trained by distillation from the frozen model under a capacity loss. This places TrimKV outside the training-free family, and it carries a cost that no score can amortize: the gate is tied to the model it was distilled from, so every new backbone requires its own training run before the method can be used at all. We therefore compare on Phi-3-mini-instruct, the backbone for which trained gates are available, rather than on the three backbones of Section~\ref{sec:experiments}.

Table~\ref{tab:trimkv} reports RULER macro accuracy from $4$K to $32$K at both budgets. QUILL leads at every length and both budgets. Averaged over lengths the margin is $5.7$ points at the $25\%$ budget and $8.7$ points at the $50\%$ budget, and it is widest at $8$K, where it reaches $8.8$ and $9.8$ points. The ordering is the same at both operating points, so the gap is not an artifact of one budget. Read against the full cache, which stays above $87.9$ throughout, QUILL retains $91.2\%$ of full-cache accuracy at the $50\%$ budget and $73.8\%$ at the $25\%$ budget, against $81.7\%$ and $67.5\%$ for TrimKV.

TrimKV is also not monotone in context length, rising from $60.01$ at $8$K to $64.24$ at $16$K at the $25\%$ budget, whereas QUILL decreases monotonically as the context grows. This may be attributed to how the gate is trained: the capacity loss fixes a particular cache capacity, so the retention scores are calibrated to that budget and to the context lengths seen during distillation, and their calibration shifts when either moves. An atypicality score has no such tie, since it is recomputed on the pool present at each eviction step. The comparison therefore isolates what the training buys: the gate has access to the signal of the model itself about future utility, yet a training-free score on the readout is ahead at every point we measure, and transfers to a new backbone with no training at all.

\begin{table}[t]
\centering
\small
\setlength{\tabcolsep}{4pt}
\renewcommand{\arraystretch}{1.15}
\caption{RULER macro accuracy on Phi-3-mini-instruct against context length, at both keep budgets. TrimKV requires a retention gate distilled for this backbone, while QUILL is training-free. Best per column within each budget in $\mathbf{bold}$.}
\label{tab:trimkv}
\begin{tabular}{l ccccc}
\toprule
Method & $4$K & $8$K & $16$K & $32$K & Mean \\
\midrule
Full attention & $92.40$ & $91.10$ & $90.80$ & $87.90$ & $90.55$ \\
\midrule
\multicolumn{6}{l}{\emph{Keep $25\%$}} \\
TrimKV & $64.32$ & $60.01$ & $64.24$ & $55.89$ & $61.12$ \\
\rowcolor{gray!10}
\textbf{QUILL} & $\mathbf{70.61}$ & $\mathbf{68.85}$ & $\mathbf{67.22}$ & $\mathbf{60.53}$ & $\mathbf{66.80}$ \\
\midrule
\multicolumn{6}{l}{\emph{Keep $50\%$}} \\
TrimKV & $76.84$ & $74.14$ & $74.67$ & $70.24$ & $73.97$ \\
\rowcolor{gray!10}
\textbf{QUILL} & $\mathbf{84.58}$ & $\mathbf{83.93}$ & $\mathbf{83.29}$ & $\mathbf{78.70}$ & $\mathbf{82.63}$ \\
\bottomrule
\end{tabular}
\end{table}

\subsection{What the Score Retains}
\label{app:what_retained}

While previous evaluations quantify the downstream performance cost of eviction, this section intrinsically analyzes the composition and geometric properties of the retained cache states. We conduct this evaluation using Qwen3-4B-Instruct-2507 on a fixed subset of $40$ nominal RULER-32K contexts, evenly sampled as five examples from each of the eight NIAH subtasks. This subset was established prior to evaluating any method and provides broad coverage of needle positions throughout the context window. Maintaining strict alignment with the primary experimental protocol, we employ the same $2048$-token streaming chunk size, meticulously tracing every original token position through the deterministic top-$B$ selection mechanism at each eviction step. To ensure strict adherence to the target budgets, the final, partially filled chunk is also subjected to eviction, constraining the final cache to exactly the stated $25\%$ or $50\%$ retention rate. Notably, this diagnostic analysis is performed purely on the pre-filled context, with no subsequent decoding steps.

Figure~\ref{fig:what_retained} provides two complementary perspectives on the resulting cache geometries. The positional retention profiles exhibit stark qualitative differences: CapKV is overwhelmingly end-biased, and ManifoldKV concentrates substantial mass near the beginning of the context. In contrast, QUILL maintains a smoother, U-shaped profile that distinctly preserves meaningful representation throughout the context interior. Importantly, these distributional disparities extend well beyond superficial reorderings near the selection boundary. At the $25\%$ budget, the intersection of QUILL's retained set with CapKV reaches $62.67\%$, yet its overlap with ManifoldKV and KeyDiff plummets to merely $37.55\%$ and $38.48\%$, respectively. This profound divergence reveals a crucial insight: eviction methods that yield comparable aggregate accuracies often instantiate fundamentally different cache geometries, heavily influencing their robustness across diverse retrieval patterns.

\begin{figure}
\centering
\includegraphics[width=\linewidth]{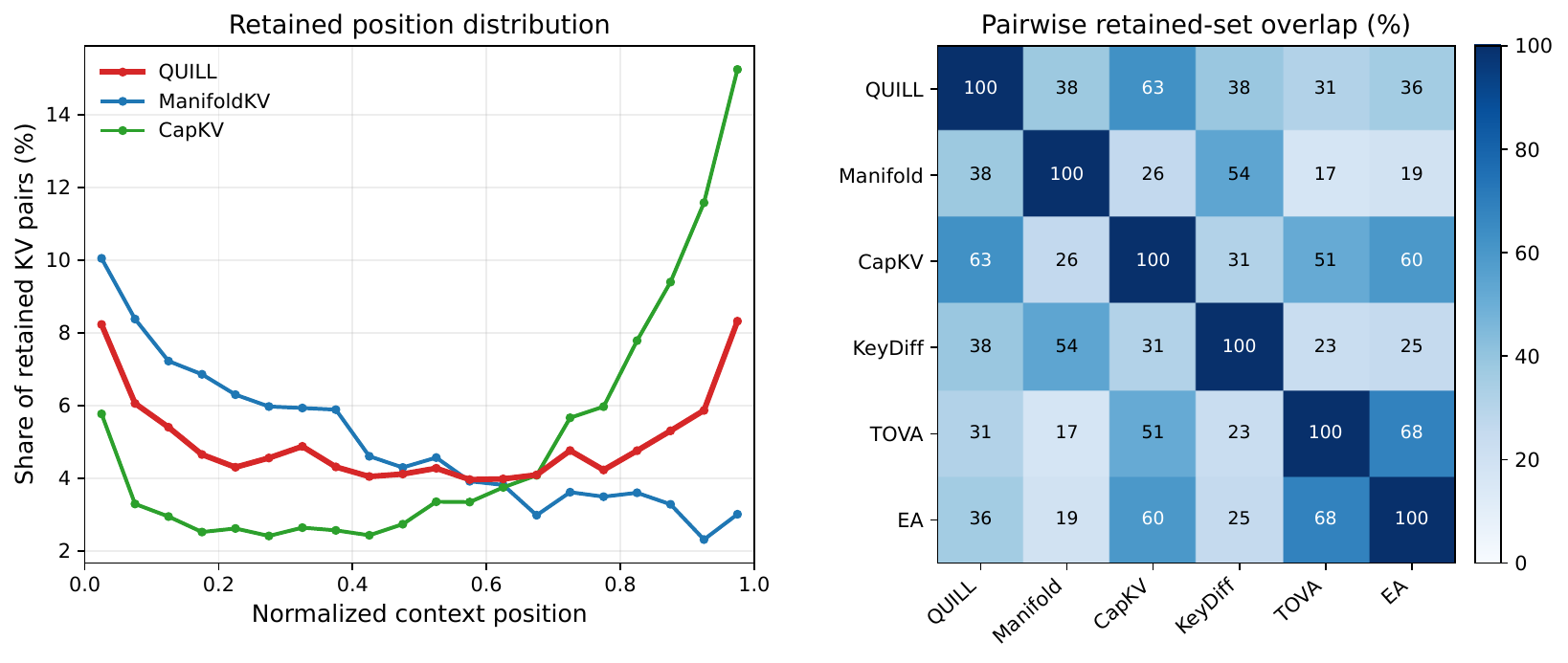}
\caption{Retained-set diagnostics for Qwen3-4B-Instruct-2507 on $40$ fixed RULER-32K NIAH contexts. Left: Distribution of retained KV pairs over normalized position at a $25\%$ budget; the two strongest RULER baselines are plotted alongside QUILL. Right: Pairwise retained-set overlap at a $25\%$ budget, computed within each context, layer, and KV head prior to averaging.}
\label{fig:what_retained}
\end{figure}

\begin{figure*}[p]
  \centering
  \includegraphics[width=\textwidth,height=0.95\textheight,keepaspectratio]{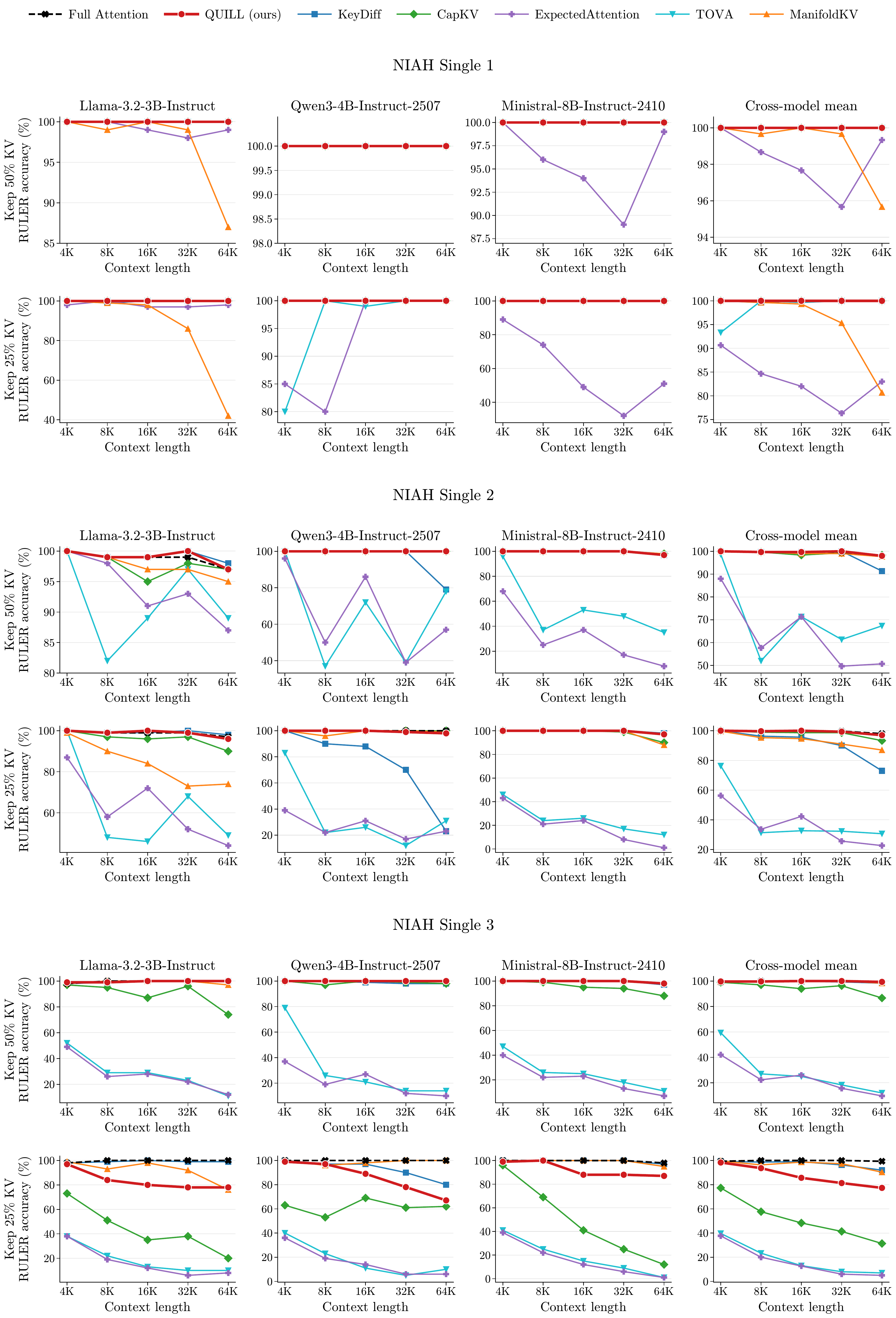}
  \caption{RULER per-subtask breakdown under a uniform per-head budget, on NIAH Single 1, NIAH Single 2, and NIAH Single 3.}
  \label{fig:ruler-tasks-niah-single}
\end{figure*}

\begin{figure*}[p]
  \centering
  \includegraphics[width=\textwidth,height=0.95\textheight,keepaspectratio]{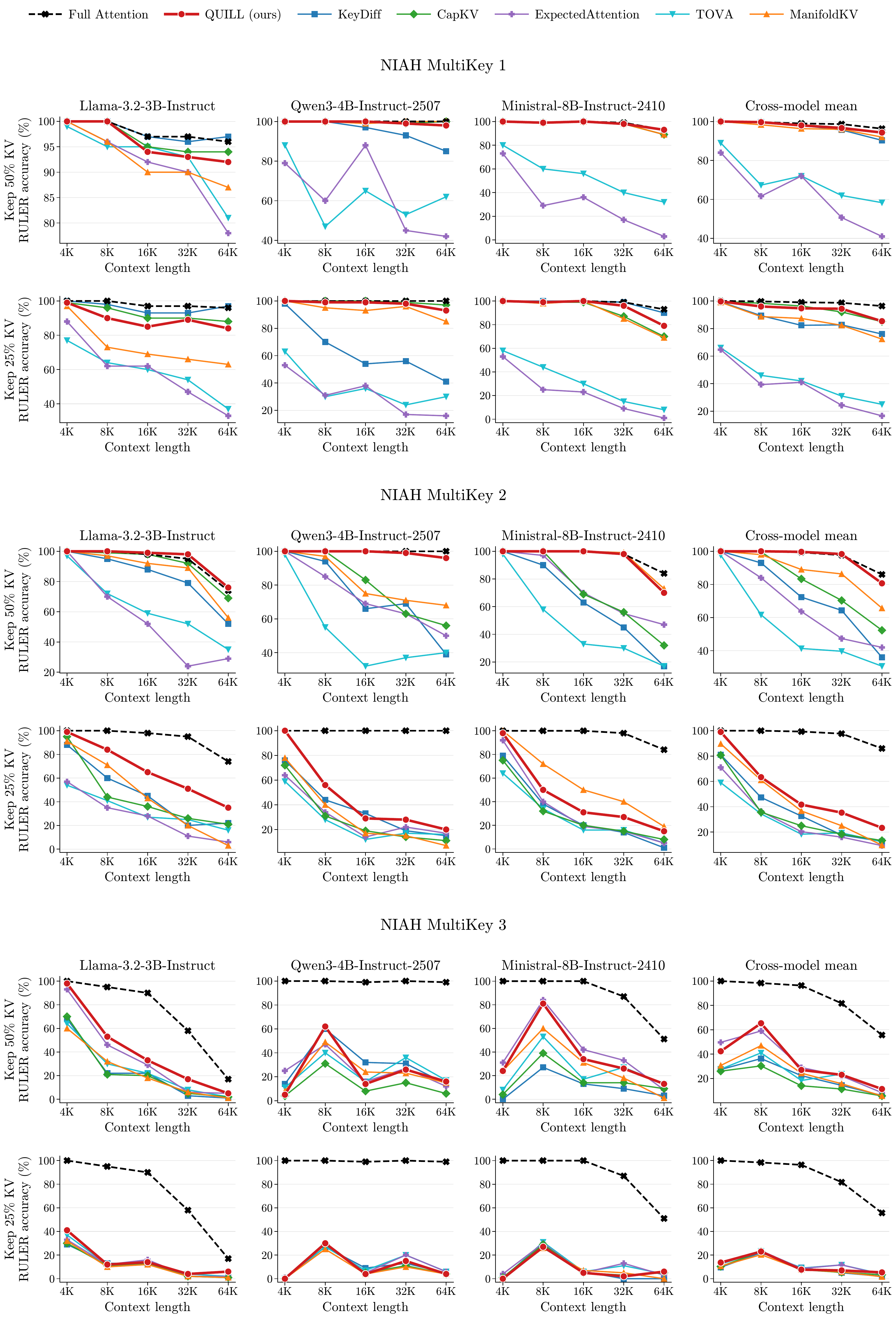}
  \caption{RULER per-subtask breakdown under a uniform per-head budget, on NIAH MultiKey 1, NIAH MultiKey 2, and NIAH MultiKey 3.}
  \label{fig:ruler-tasks-niah-multikey}
\end{figure*}

\begin{figure*}[p]
  \centering
  \includegraphics[width=\textwidth,height=0.95\textheight,keepaspectratio]{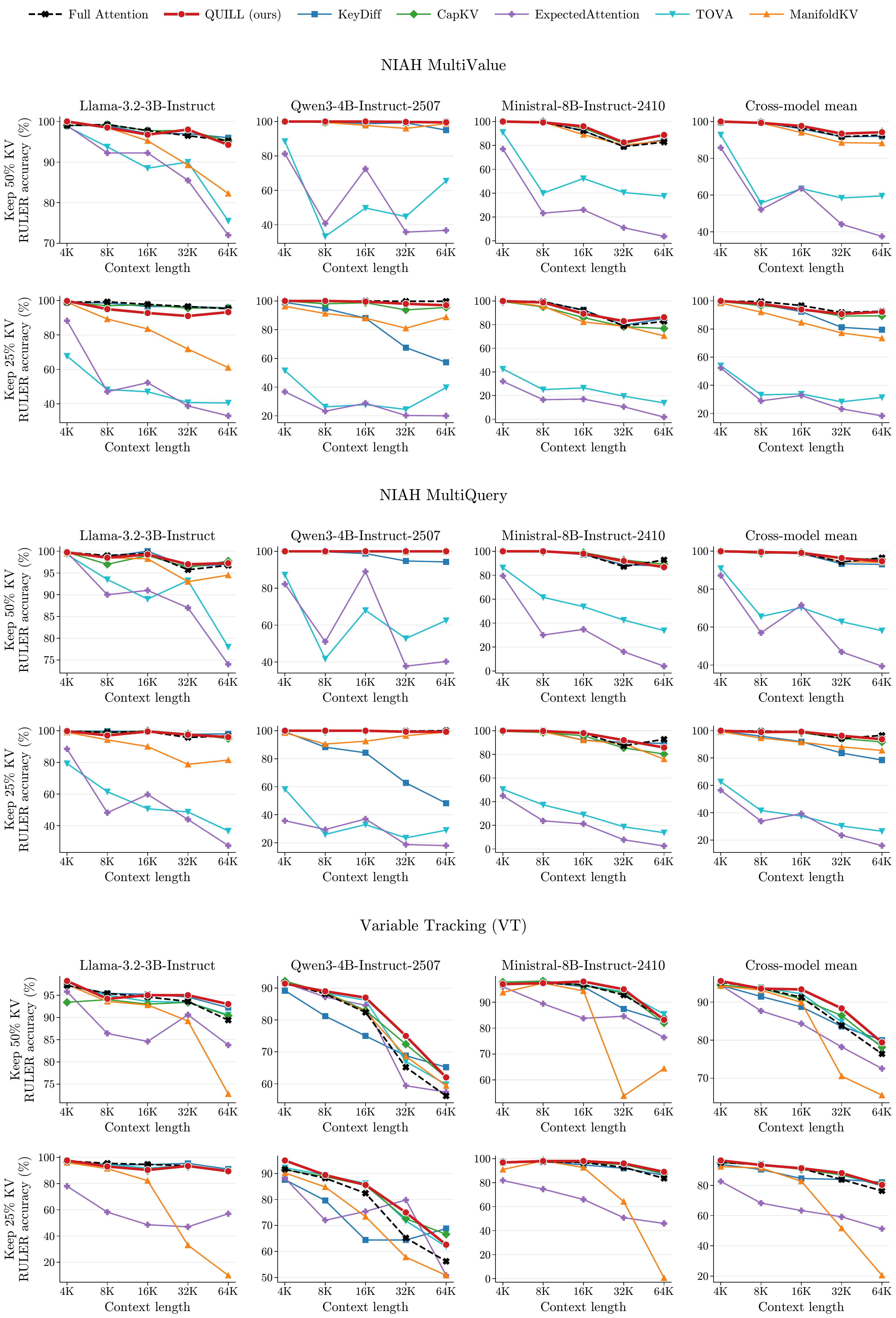}
  \caption{RULER per-subtask breakdown under a uniform per-head budget, on NIAH MultiValue, NIAH MultiQuery, and Variable Tracking.}
  \label{fig:ruler-tasks-mv-mq-vt}
\end{figure*}

\begin{figure*}[p]
  \centering
  \includegraphics[width=\textwidth,height=0.95\textheight,keepaspectratio]{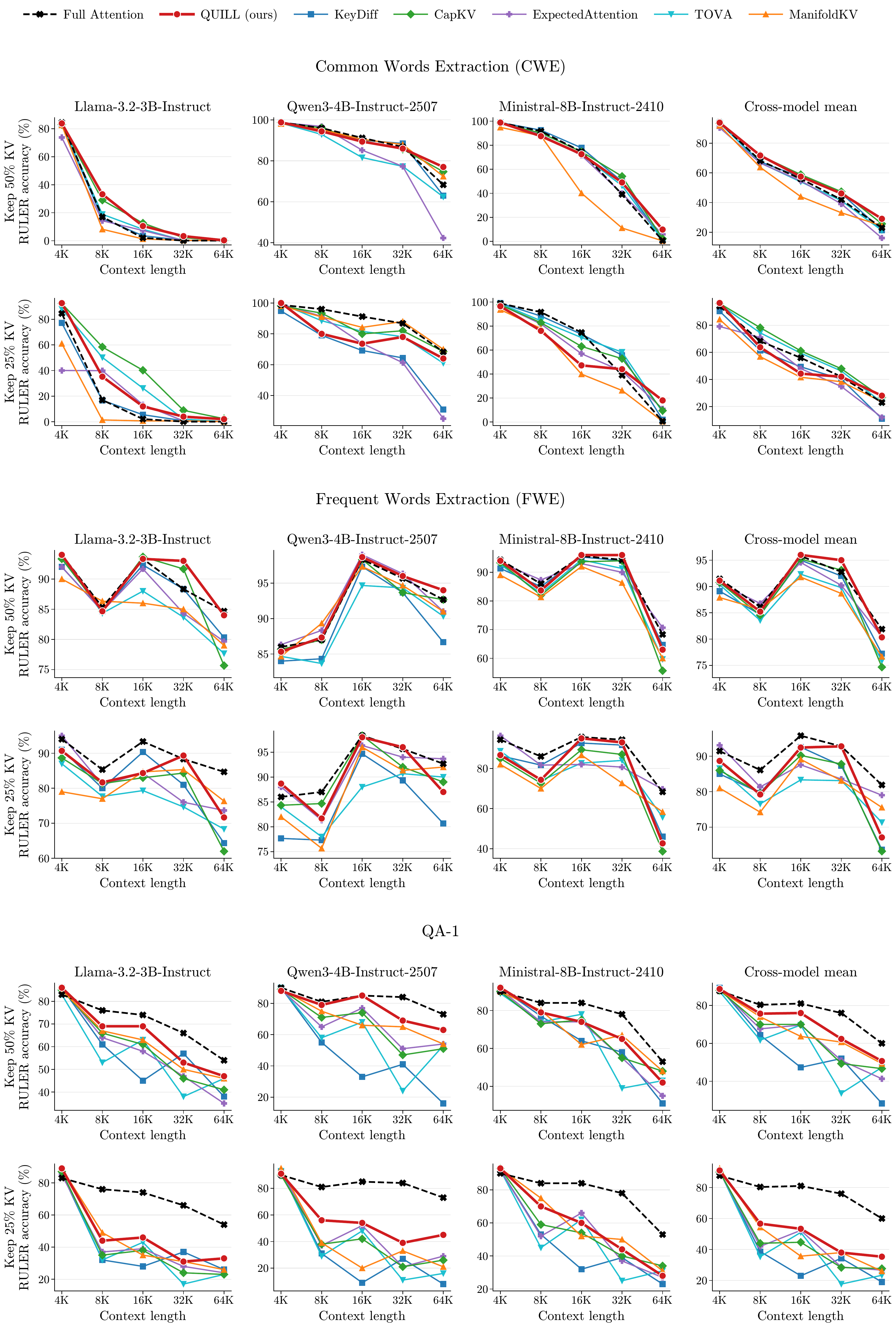}
  \caption{RULER per-subtask breakdown under a uniform per-head budget, on Common Words Extraction, Frequent Words Extraction, and QA-1.}
  \label{fig:ruler-tasks-cwe-fwe-qa1}
\end{figure*}

\begin{figure*}[t]
  \centering
  \includegraphics[width=\textwidth]{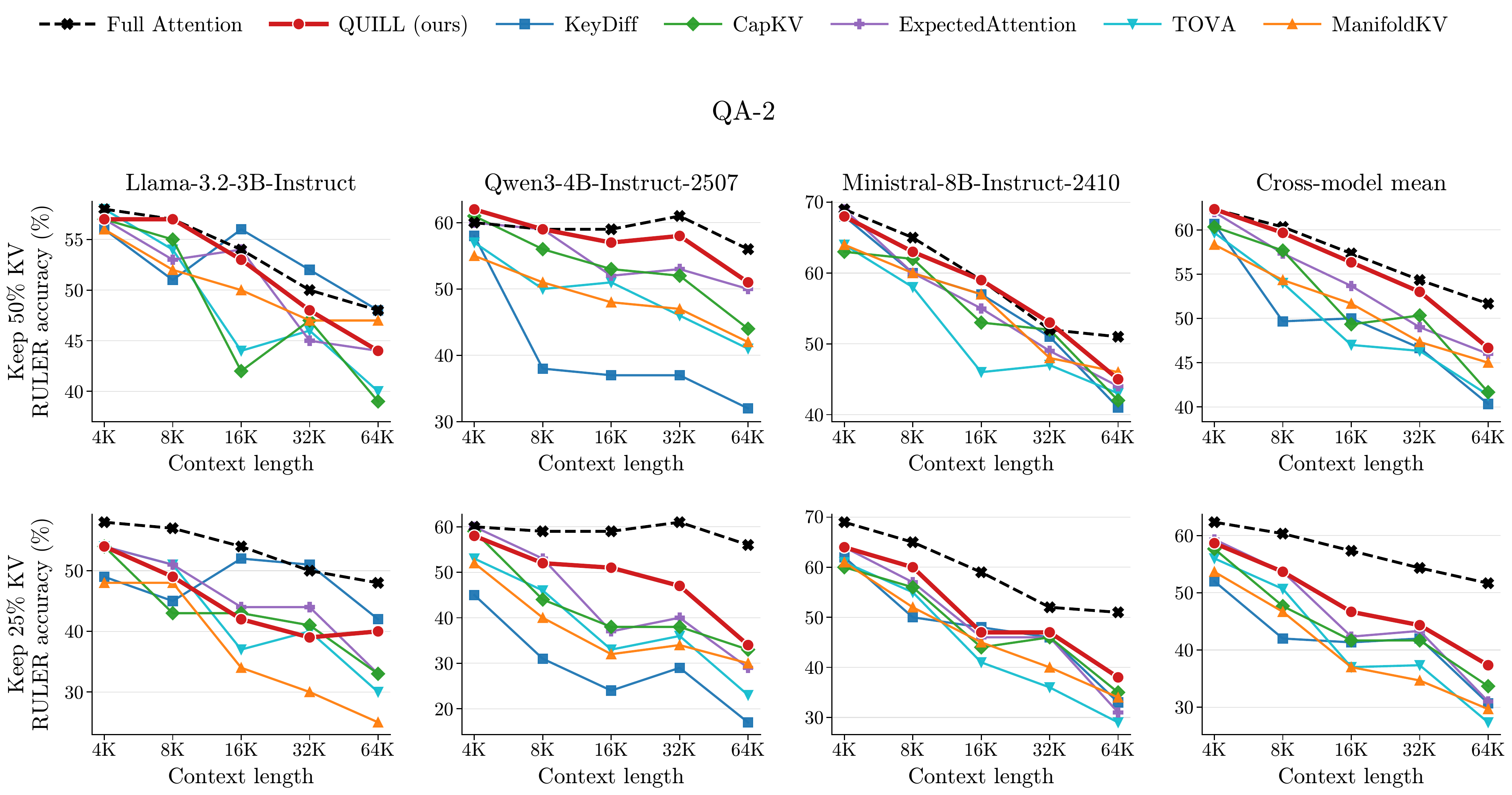}
  \caption{RULER per-subtask breakdown under a uniform per-head budget, on QA-2.}
  \label{fig:ruler-tasks-qa2}
\end{figure*}

\begin{figure*}[p]
  \centering
  \includegraphics[width=\textwidth,height=0.95\textheight,keepaspectratio]{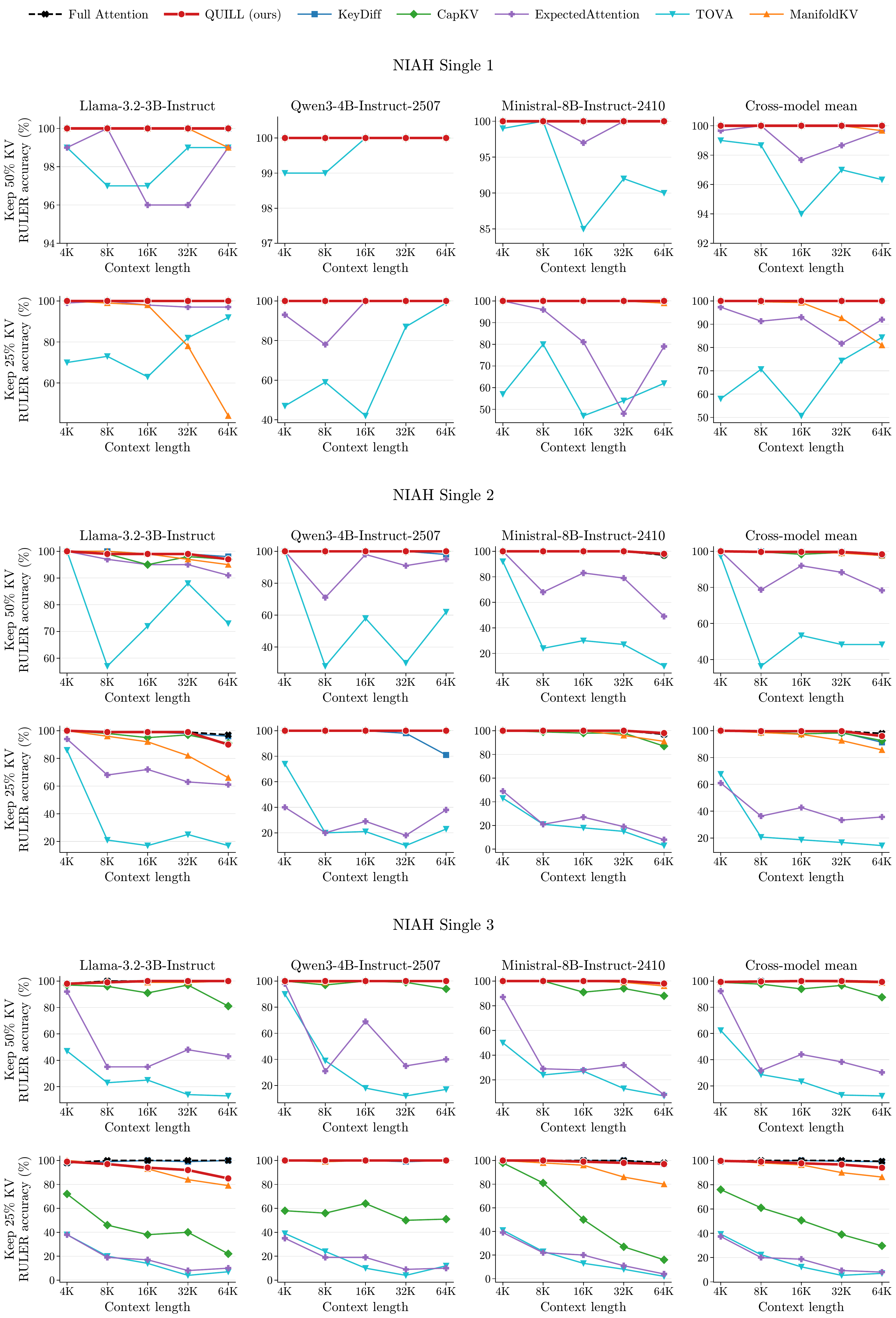}
  \caption{RULER per-subtask breakdown under adaptive head allocation, on NIAH Single 1, NIAH Single 2, and NIAH Single 3.}
  \label{fig:ruler-ada-tasks-niah-single}
\end{figure*}

\begin{figure*}[p]
  \centering
  \includegraphics[width=\textwidth,height=0.95\textheight,keepaspectratio]{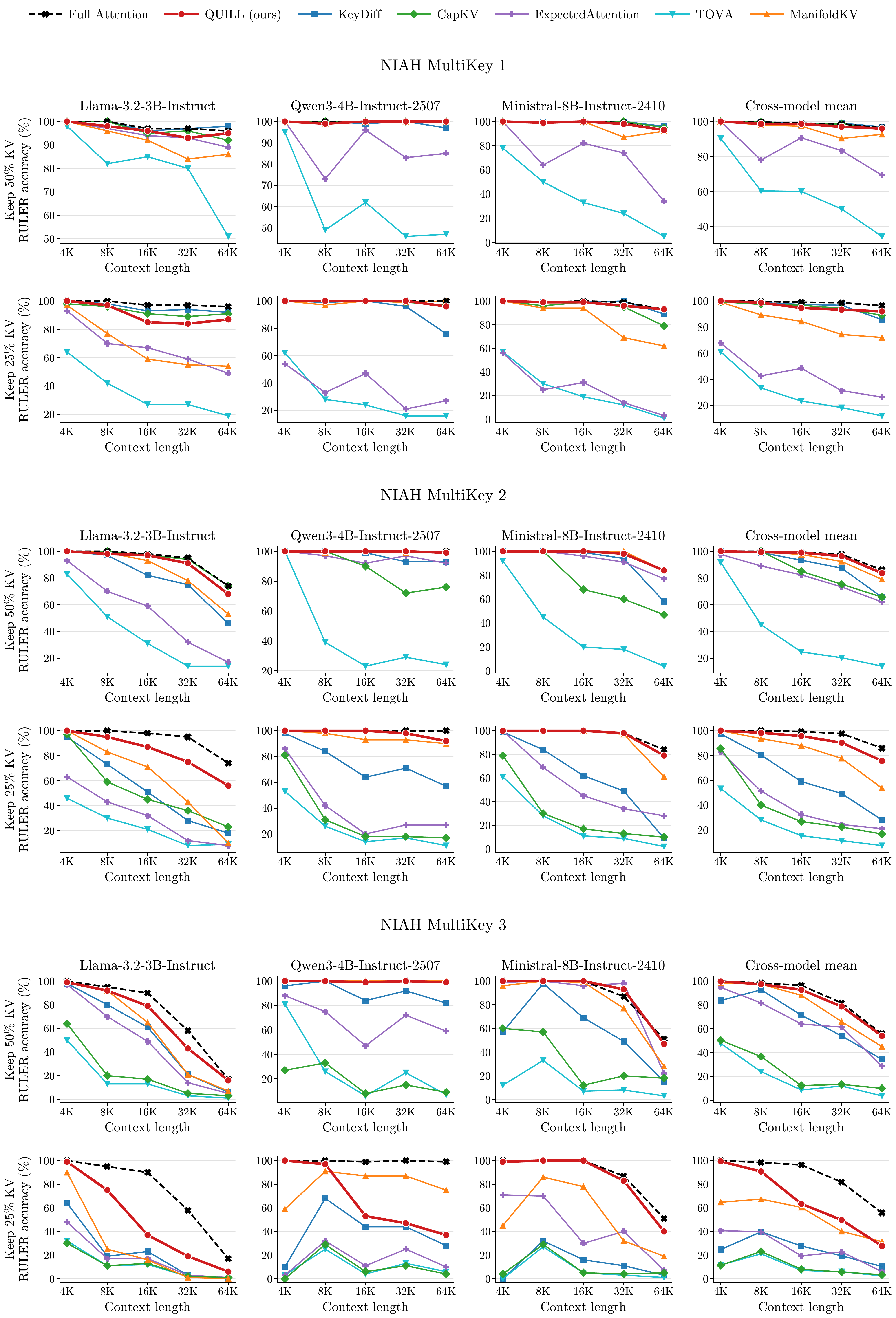}
  \caption{RULER per-subtask breakdown under adaptive head allocation, on NIAH MultiKey 1, NIAH MultiKey 2, and NIAH MultiKey 3.}
  \label{fig:ruler-ada-tasks-niah-multikey}
\end{figure*}

\begin{figure*}[p]
  \centering
  \includegraphics[width=\textwidth,height=0.95\textheight,keepaspectratio]{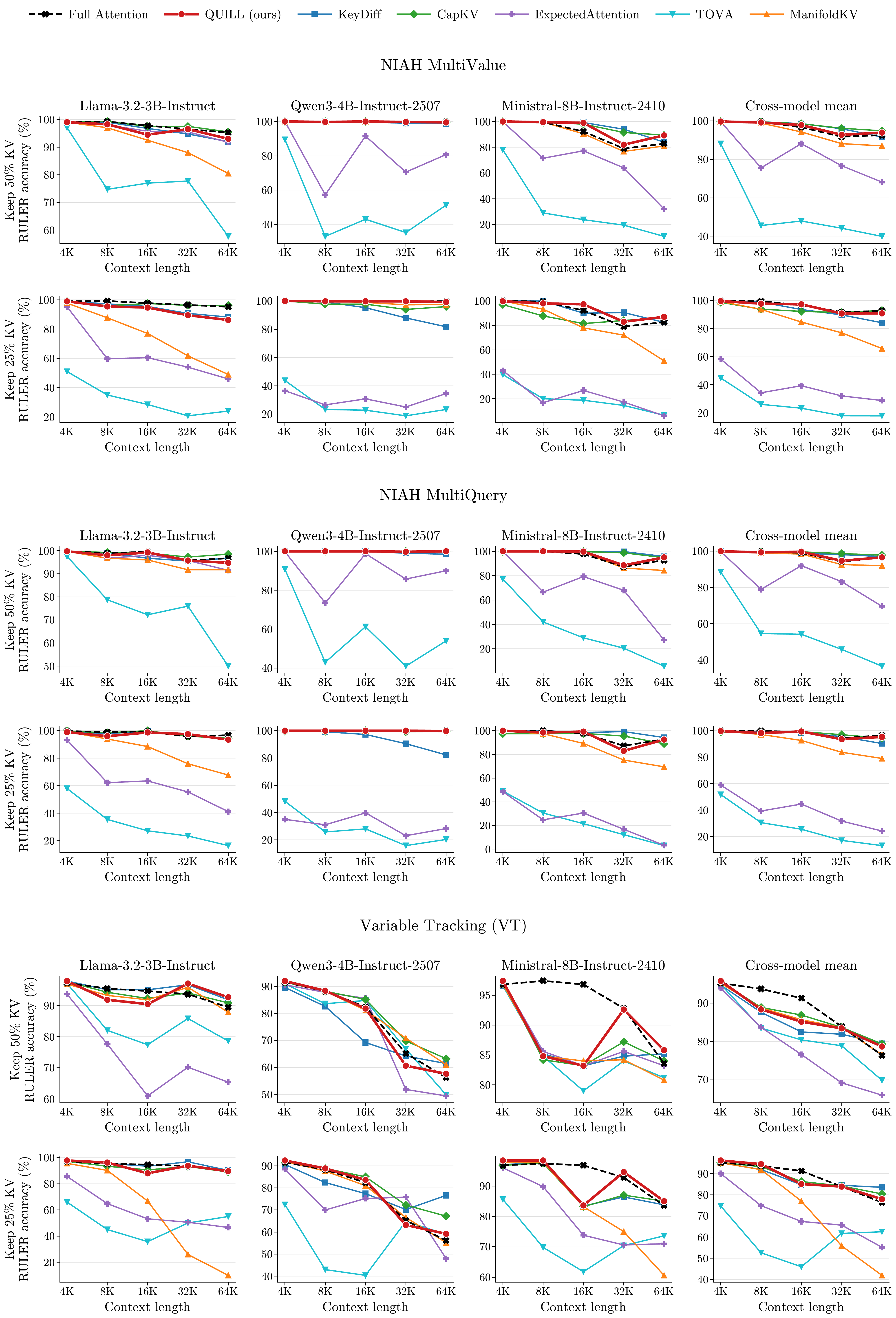}
  \caption{RULER per-subtask breakdown under adaptive head allocation, on NIAH MultiValue, NIAH MultiQuery, and Variable Tracking.}
  \label{fig:ruler-ada-tasks-mv-mq-vt}
\end{figure*}

\begin{figure*}[p]
  \centering
  \includegraphics[width=\textwidth,height=0.95\textheight,keepaspectratio]{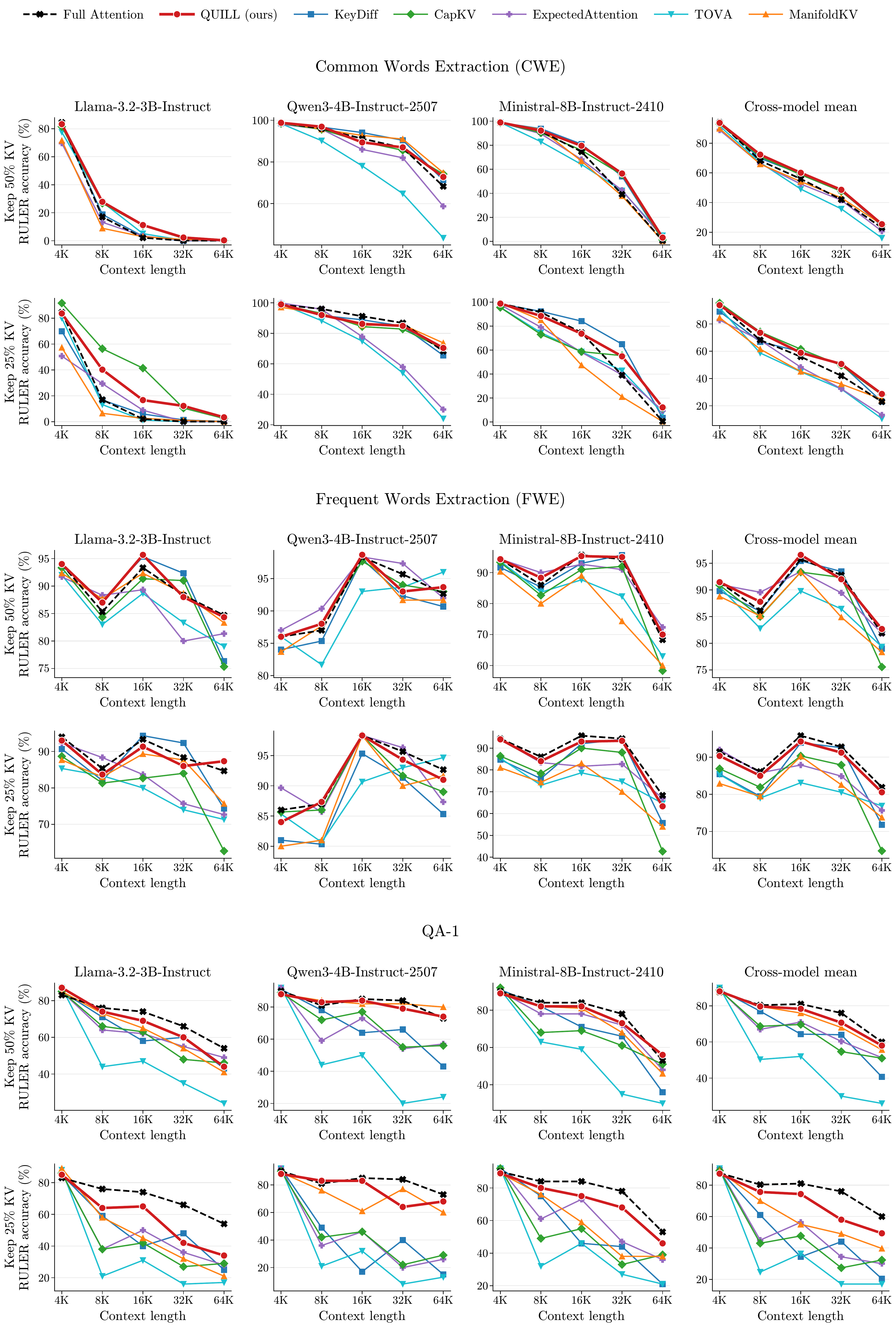}
  \caption{RULER per-subtask breakdown under adaptive head allocation, on Common Words Extraction, Frequent Words Extraction, and QA-1.}
  \label{fig:ruler-ada-tasks-cwe-fwe-qa1}
\end{figure*}

\begin{figure*}[t]
  \centering
  \includegraphics[width=\textwidth]{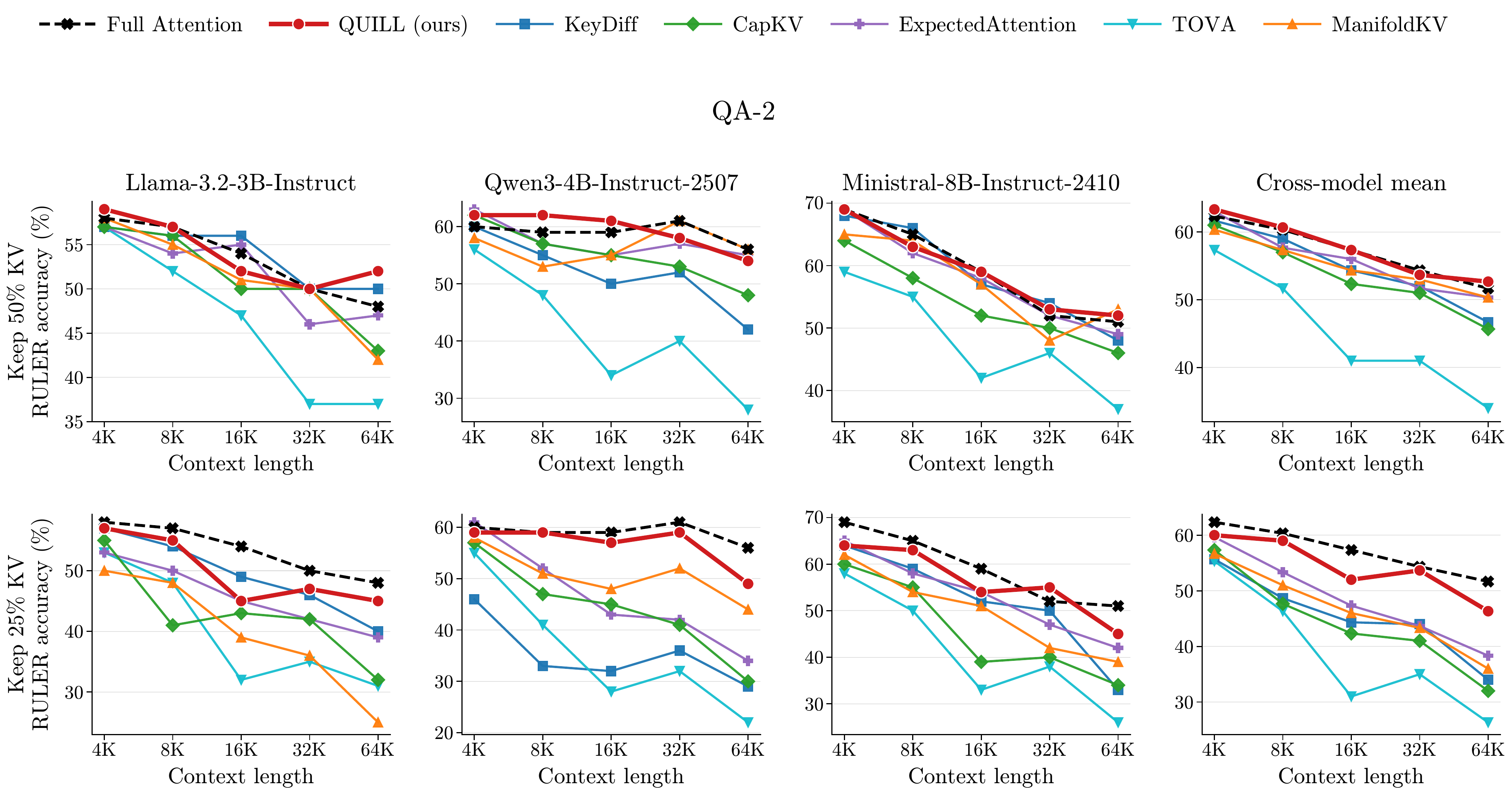}
  \caption{RULER per-subtask breakdown under adaptive head allocation, on QA-2.}
  \label{fig:ruler-ada-tasks-qa2}
\end{figure*}
\fi 
\end{document}